\documentclass[11pt,letterpaper]{article}
\usepackage[T1]{fontenc}
\usepackage{lmodern}
\usepackage[margin=1in]{geometry}
\usepackage{amsmath,amssymb,amsthm,mathtools}
\usepackage{graphicx,booktabs,tabularx,multirow,enumitem,microtype}
\usepackage{needspace,tikz}
\usepackage[authoryear,round]{natbib}
\usepackage[hidelinks]{hyperref}
\bibpunct{(}{)}{;}{a}{,}{,}
\newtheorem{theorem}{Theorem}[section]

\newtheorem{proposition}{Proposition}[section]
\newtheorem{lemma}{Lemma}[section]
\newtheorem{corollary}{Corollary}[section]
\theoremstyle{definition}

\theoremstyle{remark}
\newtheorem{remark}{Remark}[section]
\newenvironment{keywords}{\par\small\noindent\textbf{Keywords. }\ignorespaces}{\par}
\numberwithin{equation}{section}
\definecolor{inkblue}{HTML}{1B466B}
\definecolor{ochre}{HTML}{AD531C}
\setlist[itemize]{leftmargin=1.5em,topsep=4pt,itemsep=4pt,parsep=0pt}
\newcommand{\R}{\mathbb R}
\newcommand{\C}{\mathbb C}
\newcommand{\E}{\mathbb E}
\newcommand{\Prob}{\mathbb P}
\newcommand{\dd}{\,\mathrm d}
\newcommand{\ii}{\mathrm i}
\newcommand{\Zs}{\mathcal Z_\sigma}
\newcommand{\dist}{\operatorname{dist}}
\newcommand{\op}{\mathrm{op}}
\newcommand{\tr}{\operatorname{tr}}
\newcommand{\Cov}{\operatorname{Cov}}
\newcommand{\norm}[1]{\lVert #1\rVert}
\newcommand{\abs}[1]{\lvert #1\rvert}
\newcommand{\ind}{\mathbf 1}
\newcommand{\mc}{m^*}

\title{Distribution-Free Regularity Bounds for Diffusion Models}
\author{Yuan Gao\\[3pt]
  \small LPMC \& KLMDASR\\
  \small School of Statistics and Data Science\\
  \small Nankai University, Tianjin, China\\
  \small\href{mailto:yuangao@nankai.edu.cn}{\texttt{yuangao@nankai.edu.cn}}
  \and
  Yuling Jiao\\[3pt]
  \small School of Artificial Intelligence\\
  \small Wuhan University\\
  \small Wuhan, China\\
  \small\href{mailto:yulingjiaomath@whu.edu.cn}{\texttt{yulingjiaomath@whu.edu.cn}}}
\date{}
\hypersetup{pdfauthor={Yuan Gao, Yuling Jiao},
  pdftitle={Distribution-Free Regularity Bounds for Diffusion Models}}
\begin{document}
\maketitle
\thispagestyle{plain}

\begin{abstract}
Gaussian smoothing makes the optimal noise predictor in diffusion models infinitely differentiable for any target distribution. Yet small changes in the noisy observation can shift posterior mass between widely separated regions of data space. We investigate how posterior competition affects the regularity of the noise predictor and the local discretization error of diffusion samplers. By examining how competing Gaussian likelihoods cancel under complex perturbations, we characterize the sharp trade-off between the radii of analyticity in space and noise scale. In fixed dimension, we study the worst-case probability that the predictor fails to extend analytically to a prescribed complex neighborhood. We determine its exponential decay rate exactly and its polynomial prefactor up to constant factors. At a fixed noise level $\sigma$ and a fixed confidence level, the optimal radius in Euclidean space scales as $\sigma(\log d)/\sqrt{d}$ with the data dimension $d$, compared with $\sigma/\sqrt{d}$ for the noise scale. We then consider the exact reverse-time SDE and the probability flow ODE over a fixed interval of positive noise levels. For either process, the worst-case probability that analytic extension fails anywhere along the trajectory has the same exponential decay rate as at a single noise level. The logarithmic gain in the spatial radius, however, disappears when the bound must hold along the entire trajectory. We construct target distributions for which each process visits regions of strong posterior competition with probability tending to one as $d$ grows, even though the expected time spent there vanishes. For both processes, we bound the local Taylor approximation error of the noise predictor uniformly along the trajectory with high probability. We answer a question raised by Brosse and Dalalyan by establishing the sharp rate $d^{5/4}/\sigma$ for the worst-case root mean square acceleration of the probability flow ODE parametrized by the noise level $\sigma$. Although acceleration governs the leading local Euler error for infinitesimal steps, the worst-case root mean square local error scales as $\sigma\sqrt{d}$ when the step size is a fixed fraction of the noise level.
\end{abstract}


\section{Introduction}\label{sec:intro}

Gaussian smoothing makes the score function used in diffusion models well defined even for discrete data or data supported on a lower-dimensional manifold. Let $Y$ be a clean data sample from a target distribution $P$ on $\R^d$, and let $Z\sim N(0,I_d)$ be independent of $Y$. At any noise level $\sigma>0$, the noisy observation $X_\sigma=Y+\sigma Z$ has a strictly positive, infinitely differentiable density $q_\sigma$. The score function of this density and the optimal noise predictor under squared error are related by
$\mc(\sigma,x)=\E[Z\mid X_\sigma=x]=-\sigma\nabla\log q_\sigma(x)$ \citep{ho2020denoising,song2021score}.

Local polynomial approximations exploit Gaussian smoothing in both learning and sampling. \citet{gao2026local} use local polynomials in space and noise scale to construct neural network approximations of $\mc$. In concurrent work, \citet{wang2026query} fit polynomials in the log noise scale to reduce the number of evaluations of the score function during sampling. In both applications, the number of polynomials needed to cover a given region depends on how far each local approximation remains accurate. Infinite differentiability alone gives no uniform lower bound on that range.

Consider a one-dimensional target distribution that assigns equal probability to $-u$ and $u$, where $u>0$. The posterior mean of the clean data is $x-\sigma\mc(\sigma,x)=u\tanh(ux/\sigma^2)$ \citep[p.~1890]{dytso2023conditional}. At the midpoint $x=0$, the two support points have equal posterior probabilities, and the conditional variance of the noise attains its maximum $u^2/\sigma^2$ \citep[Example~4]{liang2026denoising}. The same posterior competition limits the range of a local Taylor approximation. The nearest poles of the noise predictor occur at $x=\pm\ii\pi\sigma^2/(2u)$, where the two Gaussian likelihoods cancel in the denominator of Bayes' formula \citep[Example~3.1]{gao2026local}. For the noise predictor, the normalized slope at the midpoint and the radius of convergence of its spatial Taylor series about a real center $x$ are
\[
 \sigma\partial_x\mc(\sigma,0)=1-\frac{u^2}{\sigma^2},
 \qquad
 \rho_{\sigma,2}(x)=\sqrt{x^2+\left(\frac{\pi\sigma^2}{2u}\right)^2}.
\]
As $u/\sigma\to\infty$, the normalized slope at the midpoint tends to $-\infty$, while $\rho_{\sigma,2}(0)/\sigma$ tends to zero. Yet $\rho_{\sigma,2}(X_\sigma)\le r\sigma$ requires $|X_\sigma|\le r\sigma$, an event whose probability decays exponentially in $(u/\sigma)^2$ for fixed $r>0$.

For general target distributions, posterior competition can arise at many locations and noise levels. We seek regularity bounds that hold for every target distribution $P$, both at a single noise level and along an entire reverse trajectory. We address three questions.

\medskip
\noindent\textbf{Q1.} \emph{Near a typical noisy observation, how far can we vary position and noise level while retaining an accurate Taylor approximation of the noise predictor?}

We perturb $x$ and $\sigma$ independently. Cauchy's estimates convert a bound on the holomorphic extension of $\mc$ into a Taylor error bound on a smaller neighborhood. The denominator in Bayes' formula, however, can be arbitrarily small even at the real center $(\sigma,x)$.

We divide each Gaussian likelihood by its value at the center and average the ratios under the posterior of $Y$ given $X_\sigma=x$. The new denominator equals one at the center and can vanish only if the phases of the complex weights span at least $\pi$. Under this posterior, the standardized residual $U=(x-Y)/\sigma$ has the conditional law of $Z$ given $X_\sigma=x$. To first order, spatial perturbations affect phase differences through a projection of $U$, whereas scale perturbations act through $\norm U^2$.

Let $e^{-L}$ be the prescribed failure probability. Averaging the conditional law of $U$ over the noisy observation $X_\sigma$ recovers the standard Gaussian law. In fixed dimension, the Gaussian mass outside the ball $\norm U\le C\sqrt L$ is exponentially small in $L$. On this ball, the first-order phase variation due to a perturbation of size $h$ is $O((h/\sigma)\sqrt L)$ in space and $O((h/\sigma)L)$ in the noise scale. These bounds suggest spatial and scale radii of orders $\sigma/\sqrt L$ and $\sigma/L$, respectively. For sufficiently small proportionality constants, the phases inside the ball span less than $\pi$ by a fixed margin. Cancellation then requires a substantial contribution from outside the ball.

A weighted posterior tail integral bounds this contribution uniformly over all admissible complex perturbations. Its expectation over $X_\sigma$ is a weighted Gaussian tail integral. Markov's inequality then bounds the probability of cancellation.

\medskip
\noindent\textbf{Q2.} \emph{How do these regularity bounds depend on dimension and confidence?}

For fixed $d$, the orders $\sigma/\sqrt L$ and $\sigma/L$ are sharp \citep[Theorem~3.1 and Proposition~3.1]{gao2026local}. In high dimensions, a typical residual has length of order $\sqrt d$, yet its fluctuations in a given direction can be much smaller. The posterior covariance of the noise, $\Sigma_\sigma(x)=\Cov(Z\mid X_\sigma=x)$, measures these directional fluctuations. Multiplying the spatial Jacobian of the score function by the noise variance gives
$J_\sigma(x):=\sigma^2\nabla^2\log q_\sigma(x)=\Sigma_\sigma(x)-I_d$.
A high-probability bound on the largest directional variance yields a sharper lower bound on the spatial radius and controls the normalized Jacobian $J_\sigma$ in sampling error estimates \citep{jiao2026optimal}.

Adding the same constant to all log likelihoods leaves the posterior distribution unchanged. The first-order effect of a change in noise level therefore depends on the centered energy $\norm U^2-d$. Its fluctuations of order $\sqrt d$ yield a scale radius of order $\sigma/\sqrt d$ at fixed confidence.

\medskip
\noindent\textbf{Q3.} \emph{How accurately can we approximate the noise predictor along exact reverse trajectories, and what controls the local Euler error for the probability flow ODE?}

We use the representation $X_\sigma=Y+\sigma Z$ to describe the noisy marginal at a single noise level. To study sampling trajectories, we consider the reverse-time stochastic differential equation (SDE) and the probability flow ODE (PF-ODE). Both use the exact score function and start from the noisy distribution at the largest noise level. They have the same marginal density $q_\sigma$ at each $\sigma$ but couple these marginals differently across noise levels.

Integrals of posterior covariance moments over noise levels enter discretization bounds \citep{benton2024nearly,wainwright2026denoising}. Yet a trajectory may visit a region of strong posterior competition with high probability and spend very little time there. If we choose expansion centers and step sizes adaptively along either exact trajectory, a bound at a prescribed noise level may no longer apply. We therefore seek a Taylor error bound for the noise predictor that holds with high probability at all points along the trajectory simultaneously.

For the PF-ODE, we study the dimension dependence of the root mean square local error for an Euler step of prescribed size starting on the exact trajectory. With the noise level $\sigma$ as the time variable, the velocity field is the noise predictor $\mc$. Its derivative along the trajectory is the acceleration, which determines the leading term in the local Euler error as the step size tends to zero.

At fixed $\sigma$, \citet[Theorem~2 and Appendix~C.6]{brosse2026universal} bound the root mean square acceleration by $O(d^{3/2})$, yet in their Gaussian example it grows only as $\sqrt d$. To understand this gap, we use the chain rule to isolate the spatial contribution to the acceleration, namely the spatial Jacobian of $\mc$ applied to the velocity. Since $\sigma D_x\mc(\sigma,x)=I_d-\Sigma_\sigma(x)$, the key issue is whether posterior competition can produce a large velocity component in a direction of large posterior variance.

\subsection{Main Contributions}

\noindent\textbf{Local analyticity and polynomial approximation.}
We first consider a fixed data dimension $d$. At noise level $\sigma>0$, let $\mathcal R_L$ consist of all real pairs $(\sigma',x')$ with $|\sigma'-\sigma|\le a\sigma/(2L)$ and $\norm{x'-X_\sigma}\le b\sigma/(2\sqrt L)$. We approximate the noise predictor $\mc$ by its Taylor polynomial $T_k$ of total degree $k$ about $(\sigma,X_\sigma)$. For sufficiently small $a,b>0$ and all large $L$, the following bound holds with probability at least $1-e^{-L}$ simultaneously for all $k\ge0$.
\[
 \sup_{(\sigma',x')\in\mathcal R_L}
 \norm{\mc(\sigma',x')-T_k(\sigma',x')}
 \le C\sqrt L\,2^{-k}.
\]
At fixed accuracy and confidence, $k$ need not depend on $\sigma$ (Corollary~\ref{cor:taylor}).

For fixed $a,b\ge0$ with $a+b>0$, the worst-case probability that $\mc$ fails to extend holomorphically to the complex neighborhood with twice these radii is of order $L^\gamma e^{-IL}$ as $L\to\infty$ (Theorem~\ref{thm:joint}). If $R_*$ is the least $R$ for which the leading phases can span $\pi$ on $\norm U\le R\sqrt L$, the Gaussian tail gives $I=R_*^2/2$. The power $\gamma$ reflects the probability of posterior balance and can differ between a spatial ball and a polydisc of the same maximum Euclidean radius.

The curve $I=1$ has a flat segment (Figure~\ref{fig:frontier}) where the extremal residuals have equal length, so scale perturbations shift their leading phases equally. On the curve, $\gamma<0$ suffices for extension with failure probability at most $e^{-L}$, but near cancellation can make the extension large. A uniform $C\sqrt L$ bound at this confidence holds for all large $L$ exactly when $I>1$ (Theorem~\ref{thm:bounded}).

For $d=1$ and $a=0$, we determine the exact leading constant in the worst-case failure probability. Among two-point distributions, equal weights and a spacing tuned to $\sigma$ and $L$ are asymptotically optimal and yield half this constant. Uniform distributions on growing grids with the same spacing approach the full constant (Theorem~\ref{thm:scalarTail}).

\medskip
\noindent\textbf{Dimension dependence and regularity of the score function.}
For $\delta\in(0,e^{-1}]$, let $L=\log(1/\delta)$. At a fixed noise level $\sigma$, Theorem~\ref{thm:dim} gives a joint holomorphic extension of $\mc$ with confidence $1-\delta$. The optimal radii in Euclidean space and in the noise scale have respective orders
\[
 \frac{\sigma\bigl[1+\max\{0,\log(\delta\sqrt d)\}\bigr]}{\sqrt{d+L}}
 \qquad\text{and}\qquad
 \frac{\sigma}{\sqrt{dL}+L}.
\]
Controlling directional posterior variances gives a spatial gain of order $\log d$ at fixed confidence. This gain disappears when $\delta\le d^{-1/2}$.
The same construction that limits the spatial radius yields the lower bound in
\mbox{$\sup_P\E_P\norm{\Sigma_\sigma(X_\sigma)}_F^2\asymp d^{3/2}$} (Proposition~\ref{cor:dimCov}). At noise variance $\sigma^2=1/2$, the worst-case probability that $\norm{J_\sigma(X_\sigma)}_{\op}\ge cd$ is of order $d^{-1/2}$ for some $c>0$. We attain this order with a sequence of target distributions having strictly positive real analytic densities and $\E_P\norm Y^2\le2d$. The lower bound refutes the polylogarithmic bound conjectured by \citet[p.~6]{jiao2026optimal} at failure probability $d^{-4}$ (Corollary~\ref{cor:scoreLip}).

\medskip
\noindent\textbf{From one noise level to an entire trajectory.}
Fix an interval $\mathcal I=[\sigma_-,\sigma_+]$ with $0<\sigma_-<\sigma_+<\infty$. For each target distribution $P$, we integrate $\E_P\norm{\Sigma_\sigma(X_\sigma)}_F^2$ over $\mathcal I$ with respect to $\log\sigma$. The supremum of this integral over $P$ is of order $d$, compared with $d^{3/2}$ for the worst-case moment at a single noise level (Section~\ref{sec:covAcross}). For $P$ with finite second moment, the integrand is the density of denoising growth complexity (DGC) with respect to $\log\sigma$ \citep{wainwright2026denoising}.

We follow the exact reverse-time SDE and the PF-ODE from $X_{\sigma_+}\sim q_{\sigma_+}$ down to noise level $\sigma_-$. For small fixed $c>0$, the probability that $\norm{J_\sigma(X_\sigma)}_{\op}\ge cd$ is $O_c(d^{-1/2})$ at every fixed noise level. For each $\mathcal I$, we construct symmetric codebooks and take the target distribution to be uniform over the codewords. The probability then attains this order throughout a deterministic window of width $\asymp d^{-1/2}$ in $\log\sigma$. For both processes, the expected time spent at or above this threshold, measured in $\log\sigma$, has the optimal order $d^{-1}$. Yet with probability tending to one, each trajectory reaches a noise level in $\mathcal I$ at which the Jacobian norm is at least $cd$ and the Euclidean spatial radius is $O(\sigma/\sqrt d)$ (Proposition~\ref{prop:pathHit}).

The logarithmic gain at fixed confidence thus disappears along the path. A maximal inequality for posterior exponential moments (Lemma~\ref{lem:pathMax}) gives the complementary lower bound. For large $d$, the optimal lower bound at confidence $1-\delta$ on the minimum normalized spatial radius $\inf_{\sigma\in\mathcal I}\rho_{\sigma,2}(X_\sigma)/\sigma$ has order $1/\sqrt{d+L}$ (Theorem~\ref{thm:pathRadii}).

For fixed $d$, the worst-case probability that joint analyticity fails somewhere along either path has the same exponential rate $I$ as at a single scale (Theorem~\ref{thm:pathJoint}). For $I>1$ and all sufficiently large $L$, Theorem~\ref{thm:pathBound} gives a uniform $C\sqrt L$ bound on the modulus of the holomorphic extension of $\mc$ throughout the prescribed complex neighborhoods along the trajectory. Under either path law, this event has probability at least $1-e^{-L}$. On this event, the degree-$k$ Taylor polynomial of the noise predictor at each $(\sigma,X_\sigma)$ has error at most $C\sqrt L\,2^{-k}$ at all real points of the corresponding box with both radii halved.

For the exact PF-ODE, the same modulus bound controls the local error in approximating the trajectory itself. With a Euclidean spatial ball and $a,b>0$, we bound the local Euler error for every step within $\mathcal I$ (Corollary~\ref{cor:trueEuler}). We also extend the solution $\sigma\mapsto X_\sigma$ holomorphically in the noise scale. For fixed $\theta\in(0,1)$ and steps satisfying $0<h/\sigma\le\theta c_{\rm ODE}/L$ and $\sigma-h\in\mathcal I$, the Taylor polynomial of the solution about $\sigma$ approximates $X_{\sigma-h}$ with an error that decays geometrically in the degree (Corollary~\ref{cor:flowTaylor}).

\medskip
\noindent\textbf{Acceleration and local Euler error.}
For a prescribed Euler step at noise level $\sigma$, we determine how the root mean square local error scales with dimension. Theorem~\ref{thm:acceleration} gives the sharp order $d^{5/4}/\sigma$ for the worst-case root mean square acceleration of the exact PF-ODE. As $h\downarrow0$ with $d$ and $\sigma$ fixed, the leading term in the worst-case local error is $h^2/2$ times this norm (Equation~\eqref{eq:eulerSharp}). The chain rule decomposes the acceleration into a term involving $\Sigma_\sigma(X_\sigma)$ applied to the velocity and a remainder. We center the Gaussian energy $\norm Z^2$ at its mean $d$ to bound the remainder by $O(d/\sigma)$ in root mean square, uniformly over target distributions. For the matching lower bound, we construct target distributions for which the velocity has a large component in a direction of large posterior variance. The theorem also gives matching bounds for every power parametrization $\eta=\sigma^\rho$, with comparison constants uniform in $\rho>0$.

When the relative step size $h/\sigma\in(0,1)$ is held fixed as $d$ grows, a speed bound and a Gaussian example yield the optimal order $\sigma\sqrt d$ for the worst-case root mean square local error (Section~\ref{sec:acceleration}).

\subsection{Related Work}

\noindent\textbf{Analyticity and approximation in Gaussian channels.}
At fixed noise covariance, \citet{herrmann2020deep} use holomorphic dependence on the observation to approximate posterior expectations. In the scalar Gaussian channel, \citet{alghamdi2021polynomial,alghamdi2024moments} study how well a single polynomial approximates the posterior mean of the channel input in mean square. For local Taylor approximation, the radius of convergence at each observation matters. \citet[Theorem~4]{dytso2023conditional} prove real analyticity of the scalar posterior mean and give the lower bound $\sigma^2/(2Ae)$ on this radius at every real center when $\abs Y\le A$ and $A>0$.

Our interest in these radii grew out of work on flow matching and diffusion models. The common idea is to reweight the posterior at a real center by complex likelihood ratios and keep the resulting denominator away from zero. Under their Gaussian-channel regularity assumptions, \citet[Theorem~4.1 and Appendix~F]{gao2026flow} perturb time at a fixed position and show that the population velocity is locally analytic in time before the terminal time. For diffusion models, \citet[Theorem~3.1 and Eq.~(14)]{gao2026local} establish joint analyticity of the noise predictor in the noisy observation and the noise scale for every target distribution. At each fixed noise level, a posterior exponential moment bound controls both radii and the modulus of the extension with high probability over $X_\sigma$.

For fixed $d$, \citet[Proposition~3.1]{gao2026local} establish the optimal orders in $L$ of both radii and the modulus bound using a family of two-point laws with spacing $\sigma\sqrt L$ and prior odds $e^{L/2}$. For any fixed $A>0$, this holds even if the exceptional set of probability at most $Ae^{-L}$ depends on the law. These optimal orders do not determine which pairs of radius constants are jointly admissible. We find the critical curve by studying when the phases permit cancellation and how often the posterior weights nearly balance. On parts of the curve, extension meets the probability budget but a uniform $C\sqrt L$ bound fails.

In flow matching, Runge--Kutta stages vary both time and position. For densities supported on the unit cube and bounded above and away from zero there, \citet[Lemma~B.2 and Eq.~(C.3)]{gao2026compact} use joint analyticity of the population velocity to bound the local truncation error. For Gaussian denoising with an arbitrary target distribution, the exceptional set can vary with the noise scale. A pathwise approximation guarantee requires simultaneous control of both radii along the reverse trajectory.

Sampling can also exploit analyticity across noise levels at a fixed position. For compactly supported data distributions, \citet[Appendices~C.1--C.2, Eqs.~(28), (31) and~(34)]{wang2026query} fit the normalized score function $\sigma\nabla\log q_\sigma$ by weighted least squares in $\log\sigma$. Their holomorphic extension holds with high probability over the noisy observation at the central noise level of each interval. The interval width is of order $(\sqrt{dL_{\rm WZ}}+L_{\rm WZ})^{-1}$, where $L_{\rm WZ}=\log(d/\delta_{\rm WZ})$ and $\delta_{\rm WZ}^2$ is the prescribed bound on the Kullback--Leibler divergence from the target to the output law. Their scale estimate and ours both use concentration of the centered Gaussian energy. For arbitrary target distributions, we combine this concentration with directional posterior variance bounds to allow independent perturbations in space and noise scale. Appendix~\ref{sec:dimLower} shows that both radii in Theorem~\ref{thm:dim} have optimal dependence on dimension and confidence up to absolute constants.

For target distributions obtained by adding Gaussian noise to data supported on a cube, \citet[Theorem~2.1]{xun2026query} show that achieving small total variation error requires $\Omega(\sqrt{d/\log d})$ distinct noise levels in the worst case. This bound holds for fixed cube side length and smoothing variance, a polynomial budget of adaptive queries, and inverse-polynomial accuracy in $L^p(q_\sigma)$ for the normalized score function. Their Proposition~C.2 fixes the noise level and varies the log codebook size to study oracle distinguishability. We fix the target distribution and vary the noise level. The posterior competition window in Proposition~\ref{prop:pathHit} has width of order $d^{-1/2}$ in $\log\sigma$, the same order as the relative scale radius at fixed confidence in Theorem~\ref{thm:dim}. Both quantities concern the exact posterior.

\medskip
\noindent\textbf{Complex zeros and posterior competition.}
A related question is how complex zeros affect the analyticity of the minimum mean-square error (MMSE) as a function of the signal-to-noise ratio (SNR). At positive SNR, \citet[Proposition~8]{guo2011estimation} give sufficient conditions for analyticity that include lower bounds on the modulus of a complex denominator. For a sub-Gaussian scalar input, \citet[Eq.~(25), Corollary~7.2 and Proposition~7.3]{zhang2026zerosnr} shows that if the input moment generating function has a complex zero, then the Borel transform of the zero-SNR MMSE expansion has at least one nonremovable singularity at a finite point. For equiprobable signs, the nearest zeros $z_0=\pm\ii\pi/2$ of $\cosh z$ give the singularity $z_0^2/2=-\pi^2/8$ \citep[Example~5.3]{zhang2026zerosnr}.

Our spatial analyticity results concern the map $x\mapsto\mc(\sigma,x)$ at fixed $\sigma>0$. In the notation of \citet[Eq.~(19)]{zhang2026zerosnr}, the zero-SNR expansion involves the moment generating function $Q(0,w)$ of the input law $P$, whereas our scalar partition function satisfies $\Zs(z)=Q(\sigma^{-2},z/\sigma^2)$. Thus the spatial radius is determined by the zeros of $Q(\sigma^{-2},w)/Q(\sigma^{-2},0)$, the moment generating function of the Gaussian tilt of $P$ (Section~\ref{sec:spatialRadius}).

For equiprobable inputs $\pm u$, the Gaussian tilt preserves the weights. The nearest zeros of $\cosh(uw)$ are $z_0/u$, so the corresponding poles of the noise predictor are $\sigma^2z_0/u$. At the critical spacing $2u=\pi\sigma/r$, these poles lie at distance $r\sigma$ from the midpoint. Since $u/\sigma=\abs{z_0}/r$, the Gaussian factor in the midpoint density is $e^{-\abs{z_0}^2/(2r^2)}=e^{-\pi^2/(8r^2)}$. The event $\rho_{\sigma,2}(X_\sigma)\le r\sigma$ has probability zero at this spacing. Section~\ref{sec:spatialQuantiles} derives its probability for spacings just above this threshold.

For fixed scalar constellations, \citet[Table~I and Theorems~2 and~3]{alvarado2014high} relate high-SNR MMSE and symbol error probability to nearest-neighbor pairs. For $M$ equiprobable, equally spaced inputs, both formulas contain the nearest-neighbor weight $2(1-1/M)$. Our lower bound contains its normalized value $1-1/M$. Our upper bound controls how much prior mass competing regions can share even when the input law varies with $r$ (Equation~\eqref{eq:scalarSharing}).

In the binary example, the two Gaussian likelihoods cancel at complex observations. A similar mechanism arises in statistical mechanics. In regions of two-phase coexistence, \citet[Theorem~2.3]{biskup2004partition} locate partition function zeros near points where the two contributions have equal modulus and opposite phase. Posterior competition also shapes reverse diffusion as the noise level decreases. For the exact empirical score function, \citet{biroli2024dynamical} distinguish class selection (speciation) from subsequent localization near a single training example (collapse). \citet{paul2026zeros} studies these transitions through zeros in complex diffusion time for two-class Gaussian mixtures. At a fixed noise level $\sigma$, we quantify the probability that $X_\sigma$ lies within $r\sigma$ of a complex spatial zero of $q_\sigma$.

\medskip
\noindent\textbf{Posterior covariance and regularity of the score function.}
\citet[Theorem~1.1]{brigati2025heat} construct one-dimensional distributions with arbitrarily light tails for which $(\log q_\sigma)''$ is unbounded above for every $\sigma>0$. For strongly log-concave densities subject to a H\"older perturbation of the log density, \citet[Corollary~3]{stephanovitch2026lipschitz} bounds the time integral of the one-sided Lipschitz constant of the PF-ODE velocity independently of dimension. For arbitrary target distributions, we quantify the probability that the normalized Jacobian $J_\sigma(X_\sigma)$ of the score function has large operator norm.

Section~\ref{sec:posteriorCov} sharpens the $O(d^2)$ bound of \citet{dytso2018disturbance} on $\E_P\norm{\Sigma_\sigma(X_\sigma)}_F^2$ to the optimal order $d^{3/2}$. \citet[Definitions~4--5]{liang2026denoising} study $\norm{\Cov(rY\mid rY+Z)}_{\op}$, which equals $\norm{\Sigma_\sigma(X_\sigma)}_{\op}$ for $r=1/\sigma$. For the Ornstein--Uhlenbeck process, they assume that the log density at time $t$ has a bounded Hessian. They use the integrated upper tail of the covariance norm to bound the local expansion rate of backward transport in squared Wasserstein distance for a prescribed class of perturbations (Definition~6 and Theorem~4). Proposition~\ref{cor:dimCov} gives matching bounds on the worst-case probability that $\norm{\Sigma_\sigma(X_\sigma)}_{\op}$ is at least $c_0d$ for some absolute $c_0>0$.

For denoising diffusion probabilistic models, \citet[Theorem~1]{li2025convergence} obtain a discretization term linear in $d$ in their total variation bound relative to the first noisy marginal under their schedule. They allow the first absolute moment of the data distribution to grow polynomially in the number of steps. \citet[Theorem~3.4]{jiao2026optimal} improve the dependence on $d$ when the non-uniform Lipschitz constant controlling $\norm{J_\sigma(X_\sigma)}_{\op}$ at each noise level is below $\sqrt d$. For high-accuracy sampling, \citet[Assumption~4.5]{chen2026high} control the spatial Jacobian of $x\mapsto\E[Y\mid X_\sigma=x]$, the posterior mean of the clean data. Section~\ref{sec:scoreLimits} constructs target distributions with smooth densities for which the required bounds on both Jacobians grow at least linearly in $d$ even at the single noise variance $\sigma^2=1/2$.

We disprove the conjecture of Jiao et al. by smoothing our mixture of a Gaussian and point masses (Appendices~\mbox{\ref{sec:dimSpace}--\ref{sec:covLower}}). The probability that $\norm{J_\sigma(X_\sigma)}_{\op}\ge cd$ is then of optimal order $d^{-1/2}$ (Corollary~\ref{cor:scoreLip}). Rescaling and smoothing the discrete distribution constructed by \citet[Proposition~A.1]{wang2026query} yields another counterexample with a lower bound of order $d^{-1}$ on the same probability (Section~\ref{sec:scoreLimits}).

Using stochastic localization, \citet[Theorem~1 and Lemmas~1, 5--7]{benton2024nearly} integrate covariance bounds over noise levels. Under their assumptions on the data moments and the accuracy of the estimated score function, the discretization term in their Kullback--Leibler (KL) bound is linear in $d$ for a fixed admissible grid.

With exact posterior means of the clean data, the pathwise KL divergence in \citet[Lemma~2, extended version]{reeves2025sampling} equals half the area between the signal MMSE curve and its step approximation using left endpoints. \citet[Theorem~1 and Proposition~2]{wainwright2026denoising} bounds the sum of these errors by weighting increments of the DGC by the relative step sizes. For a fixed target distribution with finite second moment, the DGC is $O(d)$ on a fixed interval of positive noise levels. Section~\ref{sec:covAcross} relates its density to the local discretization error and shows how briefly this density can remain of order $d^{3/2}$.

\medskip
\noindent\textbf{Regularity along sampling trajectories.}
For data drawn from a compactly supported distribution and perturbed by Gaussian noise, \citet{gatmiry2026accuracy} express higher time derivatives of the PF-ODE velocity along the flow in terms of conditionally independent posterior draws. The resulting moment bounds justify local polynomial approximation in their collocation method. For compactly supported distributions satisfying a dimension-uniform doubling condition on the masses of supporting caps, \citet[Theorems~3.2 and~3.13]{wang2026priori} bound moments of the inner product of the noisy observation with the centered posterior signal uniformly in the observation. This yields pointwise bounds on material derivatives of all orders and their spatial Jacobians with dimension-independent constants.

For compactly supported data distributions, \citet[Theorem~E.1]{wang2026query} extend the posterior mean of the clean data along Picard iterates to complex time for suitable starting points and step sizes. For arbitrary target distributions, we obtain simultaneous lower bounds on the radii of analyticity in space and noise scale along the entire exact trajectory. To control the maximum of a posterior exponential moment, we use a reverse martingale for the SDE and differentiate the moment along the flow for the PF-ODE.

\medskip
\noindent\textbf{Concurrent work on diffusion sampling.}
Trajectory regularity guides step size selection in two samplers for Gaussian-smoothed targets. Both achieve near-optimal $\widetilde O(\sqrt d)$ query complexity with sufficiently accurate estimates of the score function. For compactly supported data distributions, \citet{wang2026query} control forward KL via the weighted $L^2$ error in estimating the score function on a grid. Under a second moment bound, \citet{chen2026settling} control Hellinger and total variation distances via a uniform $L^2$ bound on the estimation error of the normalized score function across scales.

\citet[Proposition~A.1]{wang2026query} construct a discrete data distribution for which the spatial Jacobian of the posterior mean of the clean data has operator norm at least $cd$ with probability at least $c'/d$ at one scale. From their proof on $[1/2,512]$ we deduce an expected occupation time of at least $c_2/d$ in $\log\sigma$ above the threshold $c_1d$ for $\norm{J_\sigma(X_\sigma)}_{\op}$. Their endpoint estimates and path continuity also imply that the largest posterior mass crosses $1/2$ with probability tending to one along either exact process. At a crossing, a projection estimate and our complex-zero argument give the simultaneous bounds in~\eqref{eq:simultaneousHit} (Appendix~\ref{sec:wzCrossing}).

These occupation and hitting bounds do not determine how likely $\norm{J_\sigma(X_\sigma)}_{\op}$ is to be large at a given noise level. On any fixed $\mathcal I$, our symmetric codebooks attain both bounds. Gaussian isoperimetry gives the optimal probability lower bound of order $d^{-1/2}$ at every scale in the deterministic window $\lvert\log(\sigma/\sigma_c)\rvert\le a_*/\sqrt d$ centered at $\sigma_c=\sqrt{\sigma_-\sigma_+}$ (Proposition~\ref{prop:pathHit}).

Chen et al. adapt the step size at state $x$ and scale $\sigma$ by estimating $\norm{\Sigma_\sigma(x)}_F$. Their query complexity analysis uses the covariance evolution identity~\eqref{eq:covEvolution} and Jensen's inequality to bound the expected integral of $\norm{\Sigma_\sigma(X_\sigma)}_F$ (Section~7.1). Their Figure~2 illustrates spikes for the random codebook of \citet{xun2026query}. We use the integrated identity~\eqref{eq:covScaleIntegral} and Markov's inequality to bound the expected occupation time above $cd$ in $\log\sigma$ by $O_{\mathcal I,c}(d^{-1})$. Our codebooks attain this order for small fixed $c>0$, since $\norm{\Sigma_\sigma(x)}_F\ge\sigma^2\norm{\nabla^2\log q_\sigma(x)}_{\op}-1$ transfers the hitting and occupation lower bounds of Proposition~\ref{prop:pathHit} to this norm.

In the full version of their paper, Chen et al. define the PF-ODE velocity relative to the Euler line in Section~4.2 and establish its complex-time regularity in Section~4.3 and Appendix~D. The derivative of this relative velocity at the start of a step is their vector $a$ in~(H.1). With $u=-\log\sigma$ and $\bar X_u=X_\sigma/\sigma$, we have $a=\ddot{\bar X}_u-\dot{\bar X}_u=\sigma X_\sigma''$, where dots and primes denote $u$- and $\sigma$-derivatives, respectively. Theorem~\ref{thm:acceleration} gives the sharp worst-case root mean square bound $\sup_P\norm{a}_{L^2}\asymp d^{5/4}$ over all target distributions, uniformly in $\sigma>0$.

\begin{figure}[!htbp]
\centering
\begin{tikzpicture}[
  x=1pt,y=1pt,
  result/.style={draw=black!48,line width=.45pt,rounded corners=4pt,
    minimum height=40pt,minimum width=105pt,inner sep=1.6pt,
    align=center,font=\fontsize{10}{11}\selectfont},
  key/.style={result,draw=inkblue!62,fill=inkblue!8},
  question/.style={draw=inkblue,line width=.65pt,rounded corners=4pt,
    align=center,minimum width=76pt,minimum height=40pt,inner sep=1.6pt,
    font=\fontsize{9}{10.5}\selectfont},
  uses/.style={->,>=stealth,line width=.62pt,draw=black!78,shorten >=.65pt}
]
\newcommand{\mapref}[1]{{\color{black!72}\fontsize{9}{10}\selectfont #1}}
\newcommand{\mapquestion}[1]{{\color{inkblue}\normalsize\bfseries #1}}
\node[question] at (38,0) {\mapquestion{Q1}\\[1pt]Local\\approximation};
\node[question] at (38,-58) {\mapquestion{Q2}\\[1pt]Dimension and\\confidence};
\node[question,minimum height=96pt] at (38,-144) {\mapquestion{Q3}\\[2pt]Regularity along\\trajectories};
\node[result] (failure) at (137.5,0) {Failure of joint\\analyticity\\\mapref{Theorem~\ref{thm:joint}}};
\node[key] (phase) at (257.5,0) {Phase oscillation\\\mapref{Lemma~\ref{lem:osc}}};
\node[result] (taylor) at (377.5,0) {Modulus bound and\\Taylor error for $\mc$\\\mapref{Thm.~\ref{thm:bounded}, Cor.~\ref{cor:taylor}}};
\draw[uses] (phase) -- (failure);
\draw[uses] (phase) -- (taylor);
\node[result] (radii) at (137.5,-58) {Optimal spatial\\and scale radii\\\mapref{Theorem~\ref{thm:dim}}};
\node[key] (cov) at (257.5,-58) {Posterior covariance\\moment bound\\\mapref{Proposition~\ref{cor:dimCov}}};
\node[result] (jac) at (377.5,-58) {Tail bounds for\\$\norm{J_\sigma(X_\sigma)}_{\op}$\\\mapref{Corollary~\ref{cor:scoreLip}}};
\draw[uses] (cov) -- (radii);
\draw[uses] (cov) -- (jac);
\node[result] (hit) at (137.5,-116) {Occupation time\\and hitting probability\\\mapref{Sec.~\ref{sec:covAcross}, Prop.~\ref{prop:pathHit}}};
\node[result] (acc) at (257.5,-116) {RMS acceleration\\of the PF-ODE\\\mapref{Theorem~\ref{thm:acceleration}}};
\node[result] (steps) at (377.5,-116) {Euler and Taylor\\errors for the PF-ODE\\\mapref{Corollaries~\ref{cor:trueEuler}--\ref{cor:flowTaylor}}};
\node[result] (minradius) at (137.5,-172) {Optimal pathwise\\spatial radii\\\mapref{Theorem~\ref{thm:pathRadii}}};
\node[key] (maximal) at (257.5,-172) {Maximal inequality\\for posterior moments\\\mapref{Lemma~\ref{lem:pathMax}}};
\node[result] (jointpath) at (377.5,-172) {Failure exponent\\and modulus bound\\\mapref{Thms.~\ref{thm:pathJoint} and~\ref{thm:pathBound}}};
\draw[uses] (cov) -- (acc);
\draw[uses] (hit) -- (minradius);
\draw[uses] (maximal) -- (minradius);
\draw[uses] (maximal) -- (jointpath);
\draw[uses] (jointpath) -- (steps);
\end{tikzpicture}
\caption{Arrows show selected proof dependencies. Shaded boxes mark shared estimates. The modulus bound in Theorem~\ref{thm:pathBound} controls the Taylor error for $\mc$ along either process and the pathwise local errors of the PF-ODE in Corollaries~\mbox{\ref{cor:trueEuler}--\ref{cor:flowTaylor}}.}
\label{fig:roadmap}
\end{figure}
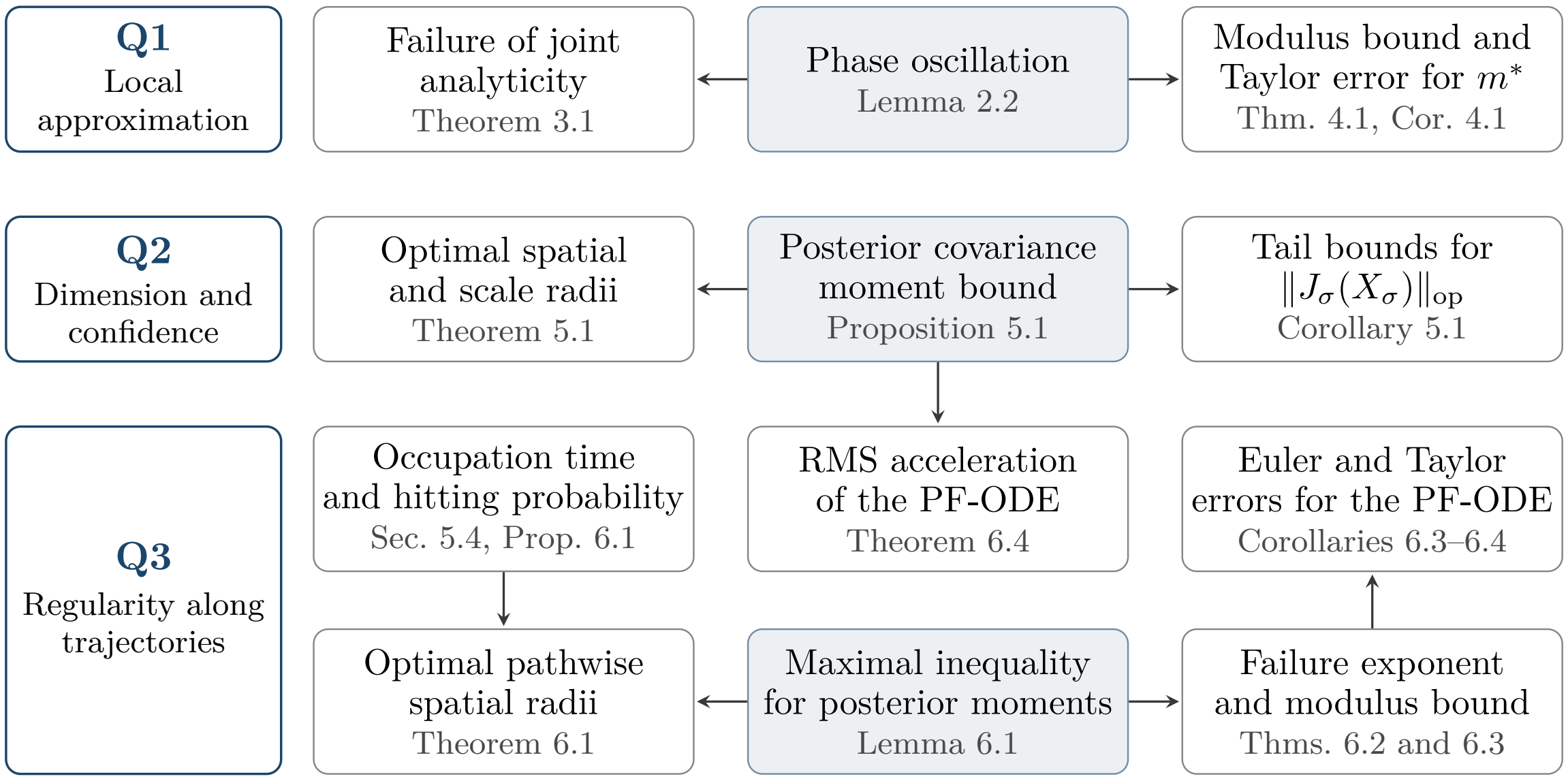

\medskip
\noindent\textbf{Organization of the main results.}
Figure~\ref{fig:roadmap} links the single-scale results in Q1 and Q2 to the trajectory bounds in Q3.
For fixed $d$, Theorems~\ref{thm:pathJoint} and~\ref{thm:pathBound} extend the failure exponent and the uniform modulus criterion to both exact reverse processes.
The upper bounds combine the phase estimates of Section~\ref{sec:model} and Appendix~\ref{sec:upper} with the maximal inequality in Lemma~\ref{lem:pathMax}. The single-scale lower bound in Theorem~\ref{thm:joint} fixes the exponent, and the two-point construction in Theorem~\ref{thm:bounded} proves necessity of the modulus criterion.

In Theorem~\ref{thm:dim}, Gaussian energy fluctuations control the radius in the noise scale, while the covariance bound in Proposition~\ref{cor:dimCov} yields the logarithmic gain in the spatial radius at fixed confidence. At a prescribed scale, the same bound controls the root mean square (RMS) acceleration of the PF-ODE and hence the leading local Euler error.

The covariance integral in Section~\ref{sec:covAcross} gives the upper bound on expected occupation time in Proposition~\ref{prop:pathHit}. The symmetric codebooks in that proposition give the matching lower bound. For $L\le d$, the hitting probability estimate for these codebooks yields the upper bounds on the pathwise Euclidean and polydisc radii in Theorem~\ref{thm:pathRadii}. For $L>d$, the single-scale binary construction from the proof of Theorem~\ref{thm:dim} suffices. Lemma~\ref{lem:pathMax} yields the matching lower bounds in both regimes.
Section~\ref{sec:discussion} discusses implications for sampling. Appendices~\mbox{\ref{sec:upper}--\ref{sec:pathCode}} give the technical proofs.

\section{Gaussian Denoising and Complex Perturbations}\label{sec:model}
In the binary example, the nearest complex zero of the noisy marginal density $q_\sigma$ determines the radius of convergence of the predictor's spatial Taylor series. For a general input law, we bound the probability of a nearby zero by studying when the complex Gaussian likelihoods can cancel.

At a fixed scale, $\Prob_P$ and $\E_P$ refer to the Gaussian channel $X_\sigma=Y+\sigma Z$ with input law $P$. For path probabilities and expectations we use the law of the specified reverse process in Section~\ref{sec:path}.

We write $\norm{\cdot}$ for the Euclidean norm on $\R^d$ or $\C^d$, $\norm{\cdot}_{\op}$ for the induced operator norm and $\norm{\cdot}_F$ for the Frobenius norm. The transpose $z^\top$ involves no conjugation, and $z^\ast$ denotes the conjugate transpose. For real $t$, write $[t]_+=\max\{t,0\}$ and set $\operatorname{sgn}(t)=1$ for $t\ge0$ and $-1$ otherwise. On vectors, $\operatorname{sgn}$ acts coordinatewise.

Unless stated otherwise, $d$ is fixed and constants may depend on $d$ and the prescribed radius parameters, but not on $P$ or $\sigma$. For positive $f,g$, we write $f\lesssim g$ or $g\gtrsim f$ if $f\le Cg$ for some constant $C>0$, and $f\asymp g$ if both $f\lesssim g$ and $g\lesssim f$. Subscripts indicate which parameters the constants may depend on.

\subsection{The Posterior and the Spatial Radius}\label{sec:spatialRadius}
Fix $\sigma>0$. Given $X_\sigma=x$, the posterior distribution of $Y$ is
\[
  \mu_{\sigma,x}(\dd y)=
  \frac{\exp(-\norm{x-y}^2/(2\sigma^2))P(\dd y)}
       {\int\exp(-\norm{x-y'}^2/(2\sigma^2))P(\dd y')}.
\]
Write $\E_{\sigma,x}$ and $\Cov_{\sigma,x}$ for expectation and covariance under $\mu_{\sigma,x}$, and let $M_\sigma(x)=\E_{\sigma,x}Y$ denote the posterior mean of the clean data. Under this posterior, the standardized residual $U=(x-Y)/\sigma$ has the conditional law of $Z$ given $X_\sigma=x$. The conditional mean and covariance of the noise are therefore
\[
 \mc(\sigma,x)=\E_{\sigma,x}U=\frac{x-M_\sigma(x)}{\sigma},
 \qquad \Sigma_\sigma(x)=\Cov_{\sigma,x}(U).
\]
Differentiating the Gaussian kernel in $x$ gives Tweedie's formula
$M_\sigma(x)=x+\sigma^2\nabla\log q_\sigma(x)$, or equivalently the identity relating the noise predictor to the score function in Section~\ref{sec:intro} (see \citealp[Eq.~(2.8)]{efron2011tweedie} for the scalar case).

Although the posterior law of $U$ depends on $P$ and $x$, averaging over the noisy observation recovers the standard Gaussian law. For every nonnegative Borel function $f$, the law of total expectation gives
\begin{equation}\label{eq:posteriorAverage}
 \E_P\!\left[\E_{\sigma,X_\sigma} f(U)\right]=\E f(Z).
\end{equation}
We will use this identity to turn a lower bound on a weighted posterior tail integral into an upper bound on the probability of a nearby complex zero.

To see where the posterior mean can become singular as we vary the observation, consider the denominator in Bayes' formula. It is proportional to $q_\sigma(x)$, which is positive for real $x$ but may vanish at complex arguments. Factoring out the nonvanishing Gaussian term leaves the partition function
\begin{equation}\label{eq:partition}
 \Zs(z)=\int_{\R^d}\exp\!\left(\frac{z^\top y-\norm{y}^2/2}{\sigma^2}\right)P(\dd y),
 \qquad z\in\C^d.
\end{equation}
On every compact subset of $\C^d$, the Gaussian decay in $y$ dominates the exponential of $\operatorname{Re}(z^\top y)/\sigma^2$ times any polynomial in $y$. Thus $\Zs$ and $q_\sigma$ are entire without any moment assumptions on $P$. Differentiating under the integral gives the holomorphic extensions of the posterior mean $M_\sigma$ of the clean data and the noise predictor $\mc$ away from the zeros of $\Zs$.
\begin{equation}\label{eq:denoise}
 q_\sigma(z)=(2\pi\sigma^2)^{-d/2}e^{-z^\top z/(2\sigma^2)}\Zs(z),\;
 M_\sigma(z)=\sigma^2\frac{\nabla\Zs(z)}{\Zs(z)},\;
 \mc(\sigma,z)=\frac{z-M_\sigma(z)}{\sigma}.
\end{equation}

Even a multiple zero of $\Zs$ obstructs extension of $\mc$.

\begin{lemma}[Radius of spatial holomorphic extension]\label{lem:radius}
Let $\mathcal V_\sigma=\{z\in\C^d:\Zs(z)=0\}$, with $\dist(x,\varnothing)=\infty$. For $x\in\R^d$, the distance $\rho_{\sigma,2}(x):=\dist(x,\mathcal V_\sigma)$ is the supremum of the radii of open Euclidean balls centered at $x$ to which $\mc(\sigma,\cdot)$ extends holomorphically. The distance in the maximum norm $\norm{\cdot}_\infty$ gives the corresponding radius $\rho_{\sigma,\infty}(x)$ for open polydiscs.
\end{lemma}
\begin{proof}
For either norm, \eqref{eq:denoise} gives the extension on any open ball disjoint from $\mathcal V_\sigma$. Suppose the ball contains $z_*\in\mathcal V_\sigma$ and $\mc(\sigma,\cdot)$ extends holomorphically to the ball. Then so does $M_\sigma$. By~\eqref{eq:denoise}, the identity $\Zs M_\sigma=\sigma^2\nabla\Zs$ holds near $x$ and hence throughout the ball by the identity theorem.

Set $g(t)=\Zs(x+t(z_*-x))$. For $t$ near $1$, the chain rule gives
\[
 \sigma^2 g'(t)=g(t)(z_*-x)^\top M_\sigma(x+t(z_*-x)).
\]
This would extend $g'/g$ holomorphically across $t=1$. Yet $g(0)>0$, so the zero at $t=1$ has finite order $k\ge1$ and $g'(t)/g(t)=k/(t-1)+O(1)$ as $t\to1$, a contradiction.
\end{proof}

At $x=0$, the posterior is the Gaussian tilt
$\mu_{\sigma,0}(\dd y)=e^{-\norm y^2/(2\sigma^2)}P(\dd y)/\Zs(0)$.
Its moment generating function $\E_{\sigma,0}e^{w^\top Y}=\Zs(\sigma^2w)/\Zs(0)$ is entire and has zero set $\sigma^{-2}\mathcal V_\sigma$. Lemma~\ref{lem:radius} now gives
\[
 \rho_{\sigma,2}(x)=\sigma^2\dist\!\left(\frac{x}{\sigma^2},
      \{w\in\C^d:\E_{\sigma,0}e^{w^\top Y}=0\}\right).
\]

\subsection{Joint Neighborhoods and Failure Events}\label{sec:failureEvents}
Lemma~\ref{lem:radius} characterizes the spatial radius of analyticity at a fixed noise level. In diffusion sampling, both the observation and the noise level change from one step to the next. To use a single Taylor polynomial at nearby noise levels, we consider neighborhoods in which space and noise scale can vary independently.

Fix a real center $(\sigma,x)\in(0,\infty)\times\R^d$. The parameters $a,b\ge0$ control the perturbations in noise scale and space, respectively, and $e^{-L}$ is the target failure probability. We assume $a+b>0$ and $L>2a$. For the spatial perturbation, take $\mathcal B=\mathcal B_2$ or $\mathcal B=\mathcal B_\infty$, where
\[
 \mathcal B_2=\{\eta\in\C^d:\norm{\eta}\le 1\},\qquad
 \mathcal B_\infty=\{\eta\in\C^d:\max_{1\le i\le d}\abs{\eta_i}\le 1/\sqrt{d}\}.
\]
We normalize the ball and the polydisc to allow the same maximum Euclidean displacement. With $\omega\in\C$ and $\eta\in\C^d$, define the closed joint box
\begin{equation}\label{eq:box}
 K_L(\sigma,x)=\left\{(\zeta,z)=\left(\sigma(1+\omega/L),\,x+\sigma\eta/\sqrt{L}\right):
 \abs{\omega}\le a,\ \eta\in b\mathcal B\right\}.
\end{equation}
Variables with positive radii are active. The others stay fixed at their real centers.

Since $\abs{\zeta-\sigma}\le a\sigma/L<\sigma/2$, we have $\operatorname{Re}(\zeta^{-2})>0$ on a neighborhood of the box. On each compact subset of this neighborhood, Gaussian decay in $y$ gives a uniform $P$-integrable bound on the kernel. Hence the integral
\[
 q_\zeta(z)=(2\pi)^{-d/2}\zeta^{-d}
 \int_{\R^d}\exp\!\left(-\frac{(z-y)^\top(z-y)}{2\zeta^2}\right)P(\dd y)
\]
is jointly holomorphic in $(\zeta,z)$. Wherever $q_\zeta(z)\ne0$, the noise predictor extends as $\mc(\zeta,z)=-\zeta\nabla_z q_\zeta(z)/q_\zeta(z)$.

We suppress the dependence of the exceptional sets on the input law $P$. Let $E_L(\sigma)$ consist of the centers $x$ for which $\mc$ fails to extend holomorphically in the active variables to an open neighborhood of $K_L(\sigma,x)$. Let $E_L^0(\sigma)$ consist of those $x$ for which $q_\zeta(z)$ vanishes somewhere on this box. The preceding formula gives $E_L(\sigma)\subseteq E_L^0(\sigma)$. The corresponding worst-case probabilities are
\[
 p_L=\sup_P\Prob_P\{X_\sigma\in E_L(\sigma)\},\qquad
 p_L^0=\sup_P\Prob_P\{X_\sigma\in E_L^0(\sigma)\},
\]
where the suprema range over all Borel laws $P$ on $\R^d$, which may vary with $L$. Thus $p_L\le p_L^0$. Dividing $Y$ and $X_\sigma$ by $\sigma$ reduces the noise level to one and maps $K_L(\sigma,x)$ to $K_L(1,x/\sigma)$. Since the law of $Y/\sigma$ still ranges over all Borel laws, both suprema are independent of $\sigma$.

For $b>0$, the argument of Lemma~\ref{lem:radius} extends to complex scales, giving $E_L(\sigma)=E_L^0(\sigma)$. By the identity theorem, a holomorphic extension would satisfy $q_\zeta(z)\mc(\zeta,z)=-\zeta\nabla_z q_\zeta(z)$ throughout a connected neighborhood of the box. Fix a zero $(\zeta_*,z_*)$ in the box. By Fubini's theorem and analytic continuation from positive scales, $\int_{\R^d}q_{\zeta_*}(z)\,\dd z=1$. Thus $q_{\zeta_*}$ is not identically zero. Choose $v$ so that $g(t)=q_{\zeta_*}(z_*+tv)$ is not identically zero. For small $t\ne0$, the extension would satisfy $v^\top\mc(\zeta_*,z_*+tv)=-\zeta_*g'(t)/g(t)$. Since $g(0)=0$, the right-hand side has a pole at $t=0$, contradicting holomorphy.

For spatial perturbations alone ($a=0$), the zero set $\mathcal V_\sigma$ is closed, so Lemma~\ref{lem:radius} and the normalization in~\eqref{eq:box} give
\[
 E_L(\sigma)=
 \begin{cases}
  \{x\in\R^d:\rho_{\sigma,2}(x)\le b\sigma/\sqrt L\}, & \mathcal B=\mathcal B_2,\\
  \{x\in\R^d:\rho_{\sigma,\infty}(x)\le b\sigma/\sqrt{dL}\}, & \mathcal B=\mathcal B_\infty.
 \end{cases}
\]

For scale perturbations alone ($b=0$), a zero of the density may correspond to a removable singularity. Take $d=\sigma=1$ and assign masses proportional to $e^{-B^2/2},1/2,1/2$ to $0,B,-B$, respectively. At $x=0$, symmetry makes the numerator in Bayes' formula identically zero. The denominator is proportional to $e^{-B^2/2}+e^{-B^2/(2\zeta^2)}$, which vanishes at $\zeta=(1-2\pi\ii/B^2)^{-1/2}$ on the branch near $1$. For fixed $L$ and large $B$, this zero lies in the scale disc, yet $\mc(\zeta,0)$ extends as the zero function. Appendix~\ref{sec:threePoint} uses the same family of priors to obtain poles at nearby observations where the numerator no longer vanishes.

For Taylor error bounds we also need to control the size of the extension. Let $\mathcal M_L(\sigma,x)$ be the supremum of $\norm{\mc}$ on $K_L(\sigma,x)$, with value $+\infty$ if extension fails. For $C>0$, define
$E_L(\sigma;C)=\{x\in\R^d:\mathcal M_L(\sigma,x)>C\sqrt L\}$.

Each of the three exceptional sets defines a Borel subset of $(0,\infty)\times\R^d$ in the variables $(\sigma,x)$, as shown in Appendix~\ref{sec:upper}.

\subsection{From Phase Cancellation to a Gaussian Tail Bound}
We obtain an upper bound on $p_L$ by controlling $p_L^0$. Since $q_\sigma(x)$ can be arbitrarily small, we study the relative change in the density under complex perturbations of $(\sigma,x)$.

Following \citet[Appendix~F, Eq.~(F.2)]{gao2026flow} in their analysis of time analyticity for flow matching, we average the Gaussian likelihood ratio at $(\zeta,z)$ relative to $(\sigma,x)$ under $\mu_{\sigma,x}$. By Bayes' formula, this average is $q_\zeta(z)/q_\sigma(x)$, which equals one at the center.

In fixed dimension, Gaussian tail probabilities of order $e^{-L}$ correspond to residual lengths of order $\sqrt L$. We therefore set $u=U/\sqrt L$. For a perturbation $(\omega,\eta)$ in~\eqref{eq:box}, we substitute $z-Y=\sigma\sqrt L\,(u+\eta/L)$ into the difference of the two Gaussian exponents. Collecting the terms that depend on $u$ gives
\begin{equation}\label{eq:jointD}
 F_L(u)=\frac{L}{2}\bigl[1-(1+\omega/L)^{-2}\bigr]\norm{u}^2-(1+\omega/L)^{-2}\eta^\top u,\qquad
 D_L=\E_{\sigma,x} e^{F_L(u)}.
\end{equation}
Here $F_L$ and $D_L$ both depend on $(\omega,\eta)$. Factoring out the terms independent of $Y$, we obtain
\[
 \frac{q_\zeta(z)}{q_\sigma(x)}
 =(1+\omega/L)^{-d}
 \exp\!\left(-\frac{\eta^\top\eta}{2L(1+\omega/L)^2}\right)D_L.
\]
The prefactor never vanishes, so $x\in E_L^0(\sigma)$ exactly when $D_L=0$ for some admissible perturbation. For $D_L\ne0$, the same prefactor cancels in Bayes' formula, giving
\begin{equation}\label{eq:jointN}
 \mc(\zeta,z)=\frac{\sqrt{L}}{1+\omega/L}\left(\frac{\E_{\sigma,x}[u e^{F_L(u)}]}{D_L}+\frac{\eta}{L}\right).
\end{equation}
To analyze cancellation in $D_L$, we expand $(1+\omega/L)^{-2}$ in~\eqref{eq:jointD}. Uniformly over admissible perturbations,
\begin{equation}\label{eq:expansion}
 \abs{F_L(u)-(\omega\norm{u}^2-\eta^\top u)}\le C L^{-1}(\norm{u}^2+\norm{u}).
\end{equation}

The leading contribution of the noise scale perturbation $\omega$ is quadratic in $u$, while that of the spatial perturbation $\eta$ is linear. For residuals of equal length, only the spatial perturbation contributes to the leading phase difference.

If the phases $\operatorname{Im}F_L(u)$ span less than $\pi$ on $\norm u\le R$, a common rotation gives all weights there positive real parts. Cancellation in $D_L$ then requires a contribution from $\norm U>R\sqrt L$. By~\eqref{eq:posteriorAverage}, averaging the weighted posterior tail integral over $X_\sigma$ gives a Gaussian tail integral that decreases with $R$. To see how large $R$ can be, we maximize the oscillation of the leading phase over all admissible perturbations.

\begin{lemma}[Maximal phase oscillation]\label{lem:osc}
For $R>0$, let $\mathcal D_R(a,b)$ be the largest oscillation of $\operatorname{Im}(\omega\norm{u}^2-\eta^\top u)$ on the real ball $\norm u\le R$ over all $\abs{\omega}\le a$ and $\eta\in b\mathcal B$. Then
\begin{equation}\label{eq:D}
 \mathcal D_R(a,b)=\max_{0\le t\le R}\{a(R^2-t^2)+b(R+t)\}
 =\begin{cases}
 aR^2+bR+b^2/(4a),& a>0,\ b<2aR,\\
 2bR,& b\ge 2aR.
 \end{cases}
\end{equation}
The maximizing value of $t$ is $s_R=\min\{R,b/(2a)\}$ if $a>0$ and $s_R=R$ if $a=0$. For a suitable real unit vector $e$, the residuals $Re$ and $-s_R e$ attain this oscillation.
\end{lemma}
\begin{proof}
For any two vectors $u_1,u_2$ with $\norm{u_1}=r\ge t=\norm{u_2}$ and $r\le R$, the phase difference has magnitude at most $a(r^2-t^2)+b(r+t)$, which is nondecreasing in $r$. Equality at $r=R$ is achieved by taking $u_1=Re$, $u_2=-te$, $\omega=\ii a$, and $\eta=-\ii be$, where $e$ is any real unit vector for $\mathcal B_2$ and $e=(1,\dots,1)^\top/\sqrt{d}$ for $\mathcal B_\infty$. The derivative with respect to $t$ is $b-2at$, so the maximum on $[0,R]$ occurs at $s_R$. Substitution gives~\eqref{eq:D}.
\end{proof}

The maximal oscillation $\mathcal D_R(a,b)$ of the leading phase increases strictly from $0$ to $\infty$. Define $R_*>0$, $I$ and $s_*$ by
\begin{equation}\label{eq:criticalR}
 \mathcal D_{R_*}(a,b)=\pi,\qquad I:=\frac{R_*^2}{2},\qquad s_*:=s_{R_*}.
\end{equation}
Here $I$ is the exponential decay rate of $\Prob\{\norm Z>R_*\sqrt L\}$ as $L\to\infty$.

Fix $0<R<R_*$. By~\eqref{eq:expansion}, the actual phase satisfies
\[
 \operatorname*{osc}_{\norm u\le R}\operatorname{Im}F_L(u)
 \le \mathcal D_R(a,b)+O_R(L^{-1})
\]
uniformly over admissible perturbations. Since $\mathcal D_R(a,b)<\pi$, the phase span stays below $\pi$ by a fixed margin for all large $L$. For each perturbation, we rotate the weights to center the phase interval at zero. The phases then stay a fixed distance from $\pm\pi/2$, so the uniform bound on $\operatorname{Re}F_L$ gives a common lower bound $c_R>0$ on the rotated real parts.

For $x\in E_L^0(\sigma)$, choose a perturbation with $D_L=0$. By~\eqref{eq:expansion}, the weights outside the ball satisfy $\abs{e^{F_L(u)}}\le e^{C(1+\norm u^2)}$. Taking real parts after rotation and using \mbox{$\ind_{\{\norm u\le R\}}=1-\ind_{\{\norm u>R\}}$}, we obtain
\[
 c_R\le \E_{\sigma,x}\!\left[(c_R+e^{C(1+\norm u^2)})\ind_{\{\norm u>R\}}\right].
\]
This weighted posterior tail integral is independent of the chosen perturbation. Applying Markov's inequality at $x=X_\sigma$ and evaluating the expectation by~\eqref{eq:posteriorAverage} gives
\[
 \begin{aligned}
 c_R\Prob_P\{X_\sigma\in E_L^0(\sigma)\}
 &\le \E\!\left[(c_R+e^{C(1+\norm Z^2/L)})\ind_{\{\norm Z>R\sqrt L\}}\right]\\
 &=\exp\{-LR^2/2+o(L)\}.
 \end{aligned}
\]
Indeed, the exponential weight changes the coefficient of $\norm Z^2$ in the Gaussian decay from $1/2$ to $1/2-C/L$, leaving the leading rate unchanged in fixed dimension. The bound is independent of $P$, so $\limsup_{L\to\infty}L^{-1}\log p_L^0\le -R^2/2$. Letting $R\uparrow R_*$ yields the upper bound $-I$.

At $R=R_*$, rotation no longer guarantees uniformly positive real parts. It remains to determine whether $I$ is sharp and to identify the polynomial prefactor of $e^{-IL}$.

\section{Sharp Probability Bounds for Joint Analyticity}\label{sec:joint}
At $R_*$ the leading phases can span a half-circle. Two terms in $D_L$ with phases $\pi$ apart cancel only if their magnitudes agree. The polynomial prefactor reflects how closely the posterior weights must balance and how many regions of near balance can occur. At $I=1$, the exponential rate alone cannot determine whether the budget $e^{-L}$ is met.

\begin{theorem}[Probability of failure of joint analyticity]\label{thm:joint}
Fix $d\ge 1$ and $a,b\ge 0$ with $a+b>0$. Set $R=R_*$, $I=R_*^2/2$, $h=(d-1)/2$, and $\theta_*=\frac{1}{2}+\frac{aR}{b}$ when $b>2aR$. For all sufficiently large $L$,
\begin{equation}\label{eq:jointPower}
 c L^\gamma e^{-IL}\ \le\ p_L\ \le\ p_L^0\ \le\ C L^\gamma e^{-IL},
\end{equation}
where $c,C>0$ depend only on $d,a,b$, and the exponent $\gamma$ is given by Table~\ref{tab:joint-gamma}. In particular, $\lim_{L\to\infty}L^{-1}\log p_L=\lim_{L\to\infty}L^{-1}\log p_L^0=-I$ under both spatial norms.
\end{theorem}

\begin{table}[!htbp]
\caption{Polynomial exponent in Theorem~\ref{thm:joint}}
\label{tab:joint-gamma}
\centering
\small
\renewcommand{\arraystretch}{1.18}
\begin{tabular}{@{}lc@{}}
\toprule
Complex neighborhood regime & Polynomial exponent $\gamma$ \\
\midrule
Spatial polydisc ($\mathcal B=\mathcal B_\infty$, $b>0$) & $-1$ \\
Spatial Euclidean ball ($\mathcal B=\mathcal B_2$, $0<b\le 2aR_*$) & $h-1=(d-3)/2$ \\
Spatial Euclidean ball ($\mathcal B=\mathcal B_2$, $b>2aR_*$) & $h\theta_*-1$ \\
Pure scale slice ($b=0$, $d\ge 2$) & $(d-3)/2$ \\
Pure scale slice ($b=0$, $d=1$) & $-3/4$ \\
\bottomrule
\end{tabular}
\end{table}

Theorem~\ref{thm:joint} concerns the existence of a holomorphic extension. Section~\ref{sec:modulus} controls its size to bound the Taylor truncation error.

Both spatial geometries admit an extremal direction in Lemma~\ref{lem:osc} and hence have the same exponential rate. For $b>0$, Section~\ref{sec:prefactor} explains how the number of nearly extremal directions and the cost of sharing prior mass among them affect the polynomial prefactor.

\begin{figure}[!htbp]
\centering
\begin{tikzpicture}[x=8.2cm,y=3.8cm,font=\small]
\fill[inkblue!8] (0,0) -- (0,1) -- (.25,1) --
  plot[domain=.25:1,samples=85] (\x,{4*(sqrt(\x)-\x)}) -- cycle;
\draw[inkblue!55,densely dashed] (.25,0) -- (.25,1);
\draw[inkblue!55,densely dashed] (.25,1) -- (1,1) -- (1,0);
\draw[->] (0,0) -- (1.12,0) node[right] {$2a/\pi$};
\draw[->] (0,0) -- (0,1.16) node[above] {$2\sqrt{2}\,b/\pi$};
\draw[inkblue,very thick] (0,1) -- (.25,1) --
  plot[domain=.25:1,samples=85] (\x,{4*(sqrt(\x)-\x)});
\fill[inkblue] (.25,1) circle (1.6pt);
\node[below left] at (0,0) {$0$};
\node[left] at (0,1) {$1$};
\node[below] at (.25,0) {$1/4$};
\node[below] at (1,0) {$1$};
\node[inkblue] at (.495,.40) {Uniform bound $C\sqrt{L}$};
\node at (.83,.82) {$I<1$};
\end{tikzpicture}
\caption{The curve $I=1$. In the shaded region below the curve, a uniform bound of order $\sqrt L$ holds outside an event of probability at most $e^{-L}$. On the horizontal segment the two extremal residuals have the same length.}
\label{fig:frontier}
\end{figure}
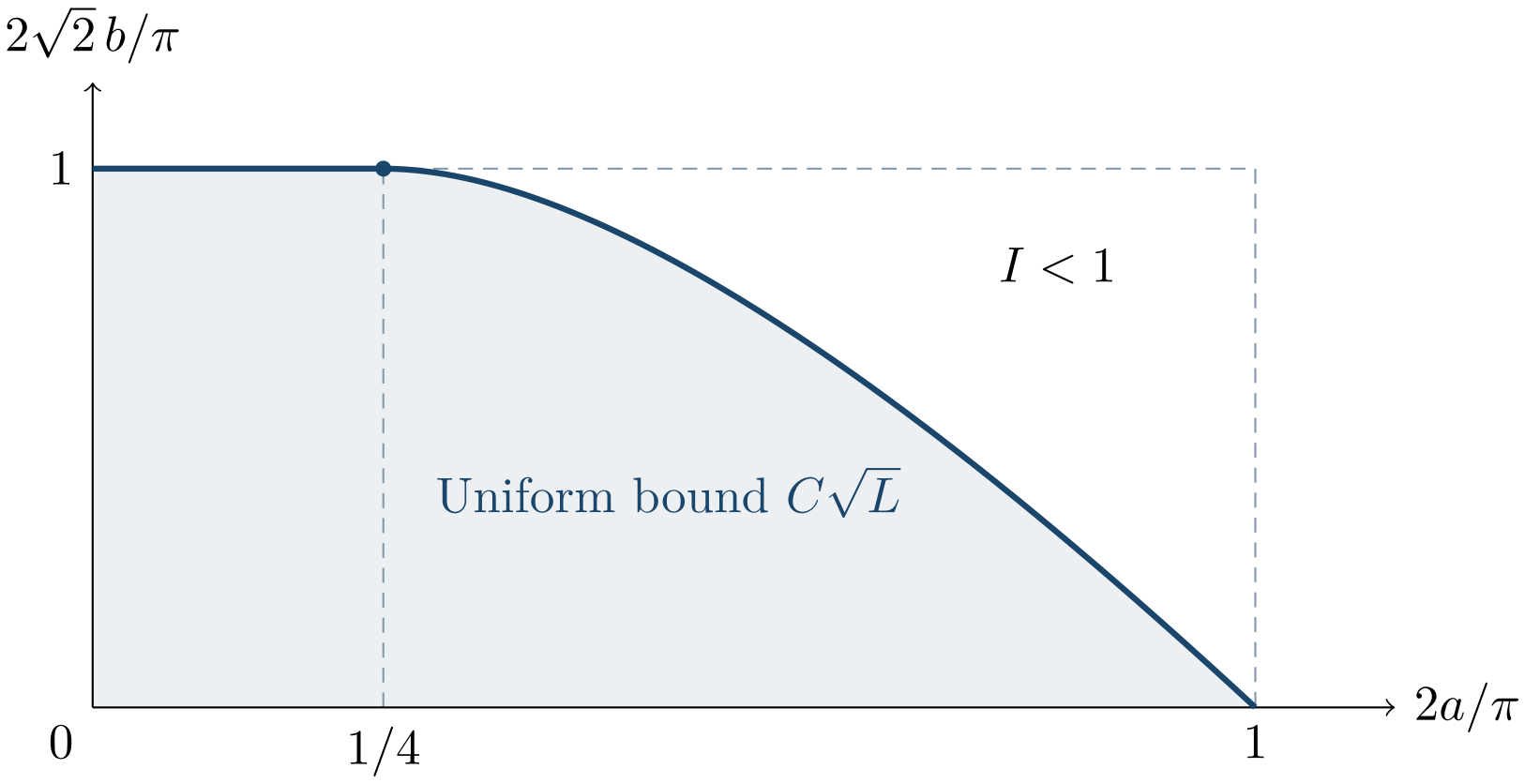

Solving $\mathcal D_{R_*}(a,b)=\pi$ in~\eqref{eq:D} gives
\[
 R_*=\begin{cases}
 \pi/(2b),& b^2\ge \pi a,\\
 \sqrt{\pi/a}-b/(2a),& b^2<\pi a.
 \end{cases}
\]
Thus $I=\pi/(2a)$ for scale perturbations alone and $I=\pi^2/(8b^2)$ for spatial perturbations alone. For a failure budget $e^{-L}$, the critical curve $I=1$ corresponds to $R_*=\sqrt{2}$. Solving for $b$ gives
\begin{equation}\label{eq:frontier}
 b_{\mathrm{crit}}(a)=
 \begin{cases}
 \pi/(2\sqrt{2}),& 0\le a\le \pi/8,\\
 2\sqrt{\pi a}-2\sqrt{2}\,a,& \pi/8\le a\le \pi/2.
 \end{cases}
\end{equation}
In particular, allowing the scale to vary up to $a=\pi/8$ leaves the critical spatial radius unchanged (Figure~\ref{fig:frontier}). Throughout this range the extremal residuals have the same length $R_*$, so the scale term $\omega\norm u^2$ shifts their phases equally. Beyond the junction the shorter residual has length $b/(2a)<R_*$, and a scale perturbation helps separate the phases. For $a>\pi/2$, we have $I<1$ even at $b=0$.

\begin{remark}[Behavior on the critical curve $I=1$]\label{rem:boundary}
For all large $L$, both probabilities in~\eqref{eq:jointPower} lie below $e^{-L}$ if $\gamma<0$ and above it if $\gamma>0$. At $a=0$ and $b=\pi/(2\sqrt{2})$, the factors are $L^{-1}$ for the polydisc and $L^{(d-5)/4}$ for the Euclidean ball. Thus for $d>5$ only the polydisc meets the budget for analytic extension.

In dimension five the ball gives $\gamma=0$, so the order bound is inconclusive. Theorem~\ref{thm:bounded} addresses the stronger requirement of a uniform bound on the modulus.
\end{remark}

\subsection{Spatial Analyticity Tails and High-Probability Quantiles}\label{sec:spatialQuantiles}
At a fixed noise scale, we seek a lower bound on the radius of analyticity at a prescribed confidence level. Lemma~\ref{lem:radius} allows us to apply Theorem~\ref{thm:joint} to the worst-case tail probability
\[
 \mathcal P_{d,p}(r)=\sup_P\Prob_P\{\rho_{\sigma,p}(X_\sigma)\le r\sigma\},
 \qquad p\in\{2,\infty\},
\]
where $p$ specifies the spatial norm. The largest guaranteed radius in units of $\sigma$ is described by the quantile $r_{d,p}(\delta)=\sup\{r>0:\mathcal P_{d,p}(r)\le\delta\}$.

\begin{corollary}[Sharp spatial analyticity tails and quantiles]\label{cor:spatial}
Fix $d\ge1$.
\begin{enumerate}[label=(\alph*)]
\item For all $0<r\le 1/2$, $\mathcal P_{d,2}(r)\asymp_d r^{(5-d)/2}e^{-\pi^2/(8r^2)}$. For all $0<r\le 1/(2\sqrt{d})$, $\mathcal P_{d,\infty}(r)\asymp_d r^2 e^{-\pi^2/(8dr^2)}$.
\item As $\delta\downarrow 0$, the normalized radii $r_{d,p}(\delta)$ satisfy
\[
 r_{d,2}(\delta)=\frac{\pi(1+o(1))}{2\sqrt{2\log(1/\delta)}},\qquad
 r_{d,\infty}(\delta)=\frac{\pi(1+o(1))}{2\sqrt{2d\log(1/\delta)}}.
\]
\end{enumerate}
\end{corollary}
\begin{proof}
Set $a=0$ and $b=1$. To obtain radius $r\sigma$, take $L=r^{-2}$ for $p=2$ and $L=1/(dr^2)$ for $p=\infty$. The event identities in Section~\ref{sec:failureEvents} then give $p_L=p_L^0=\mathcal P_{d,p}(r)$. Both choices give $R_*=\pi/2$ and $I=\pi^2/8$. For the ball, $\theta_*=1/2$ gives $L^{h\theta_*-1}=r^{(5-d)/2}$, while the factor for the polydisc is $L^{-1}=dr^2$. Theorem~\ref{thm:joint} now gives part~(a) for small $r$, and monotonicity and positivity extend the bounds to the stated ranges.

For part~(b), $r^2\log\mathcal P_{d,p}(r)\to -K_p$, where $K_2=\pi^2/8$ and $K_\infty=\pi^2/(8d)$. Fix $\epsilon\in(0,1)$ and set $r_\pm=(1\pm\epsilon)\sqrt{K_p/\log(1/\delta)}$. For sufficiently small $\delta$, we have $\mathcal P_{d,p}(r_-)<\delta<\mathcal P_{d,p}(r_+)$. Thus $r_-$ and $r_+$ bracket the quantile. Letting $\epsilon\downarrow0$ proves the claim.
\end{proof}

A binary input gives a lower bound of order $r^2 e^{-\pi^2/(8r^2)}$ in every dimension. Place both atoms on the first coordinate axis. The density of the noisy observation factors into a scalar mixture and a Gaussian density in the remaining coordinates. The Gaussian factor has no complex zeros, so by Lemma~\ref{lem:radius} the Euclidean radius depends only on the first coordinate. For $d>1$, competition in multiple directions increases the worst-case Euclidean tail by a factor of order $r^{-(d-1)/2}$. In one dimension, multiple competing pairs can increase the leading constant even though the order of the tail probability stays the same.

Consider two equally weighted atoms on the line with midpoint $x_0$ and separation $\Delta$. The nearest poles are $x_0\pm\ii\pi\sigma^2/\Delta$. At the critical spacing $\Delta=\pi\sigma/r$, only $x_0$ satisfies $\rho_{\sigma,2}(x)\le r\sigma$, so the event has probability zero. Set $A=\pi/(2r)$ and increase the spacing to $\Delta=2\sigma B$, where $B=\sqrt{A^2+D}$ for fixed $D>0$. The interval about $x_0$ now has half-width
$\sqrt{(r\sigma)^2-(\pi\sigma/(2B))^2}=r\sigma\sqrt D/B$,
while the midpoint density falls by a factor $e^{-D/2}$.

Throughout this interval, $x=x_0+\sigma t$ satisfies $B\abs t\le r\sqrt D$, so
\[
 \frac{q_\sigma(x_0+\sigma t)}{q_\sigma(x_0)}
 =e^{-t^2/2}\cosh(Bt)=1+O_D(r^2).
\]
Multiplying the interval length by $q_\sigma(x_0)=e^{-B^2/2}/(\sigma\sqrt{2\pi})$ and using $A/B=1+O_D(r^2)$ gives, as $r\downarrow0$,
\[
 \begin{aligned}
 \Prob_P\{\rho_{\sigma,2}(X_\sigma)\le r\sigma\}
 &=\frac{2r\sqrt D}{B\sqrt{2\pi}}\,e^{-B^2/2}\bigl(1+O_D(r^2)\bigr)\\
 &=\frac{4\sqrt D\,e^{-D/2}}{\pi\sqrt{2\pi}}\,r^2
 \exp\left(-\frac{\pi^2}{8r^2}\right)\bigl(1+O_D(r^2)\bigr).
 \end{aligned}
\]
For equal weights and fixed $D>0$, the gain in width and the loss in density enter through $\sqrt D\,e^{-D/2}$. This factor is largest at $D=1$, giving the leading constant $4/(\pi\sqrt{2\pi e})$. The corresponding spacing exceeds the critical spacing by
\[
 \Delta-\frac{\pi\sigma}{r}
 =2\sigma\bigl(\sqrt{A^2+1}-A\bigr)
 =\frac{2\sigma r}{\pi}+O(\sigma r^3).
\]
The uniform upper bound in Theorem~\ref{thm:scalarTail} shows that no binary input can improve this leading constant, even if both weights and spacing vary with $r$. Equally weighted grids with the same spacing approach twice this constant as the number of atoms grows.

\begin{theorem}[Exact leading constant for the scalar spatial tail]\label{thm:scalarTail}
As $r\downarrow0$, uniformly in $\sigma>0$,
\[
 \mathcal P_{1,2}(r)=\frac{8}{\pi\sqrt{2\pi e}}\,r^2
 \exp\left(-\frac{\pi^2}{8r^2}\right)\bigl(1+O(r^2)\bigr).
\]
Let $P$ be uniform on $M\ge2$ points spaced $2\sigma\sqrt{(\pi/(2r))^2+1}$ apart. Then
\[
 \frac{\Prob_P\{\rho_{\sigma,2}(X_\sigma)\le r\sigma\}}{\mathcal P_{1,2}(r)}
 =(1-1/M)\bigl(1+O(r^2)\bigr)
\]
uniformly in $M$. For any binary input law, the ratio is at most $1/2+O(r^2)$.
\end{theorem}

Each adjacent pair contributes an interval near its midpoint. An interior atom contributes to two such intervals, whereas each endpoint contributes to only one. This accounts for the factor $1-1/M$. Appendix~\ref{sec:scalarTail} proves the matching upper bound for arbitrary input laws by showing that each input point carries appreciable weight for at most two retained intervals, one on either side.

\subsection{Origin of the Polynomial Factor}\label{sec:prefactor}

In the scalar example, the total probability depends on the widths of the balance intervals and on how many intervals share the same prior mass. In higher dimensions, the geometry of the complex neighborhood determines which directions attain the maximal phase difference in Lemma~\ref{lem:osc}. We set $\sigma=1$ by scale invariance and first consider $b>0$. Appendices~\ref{sec:upper} and~\ref{sec:lower} prove the upper and lower bounds, respectively.

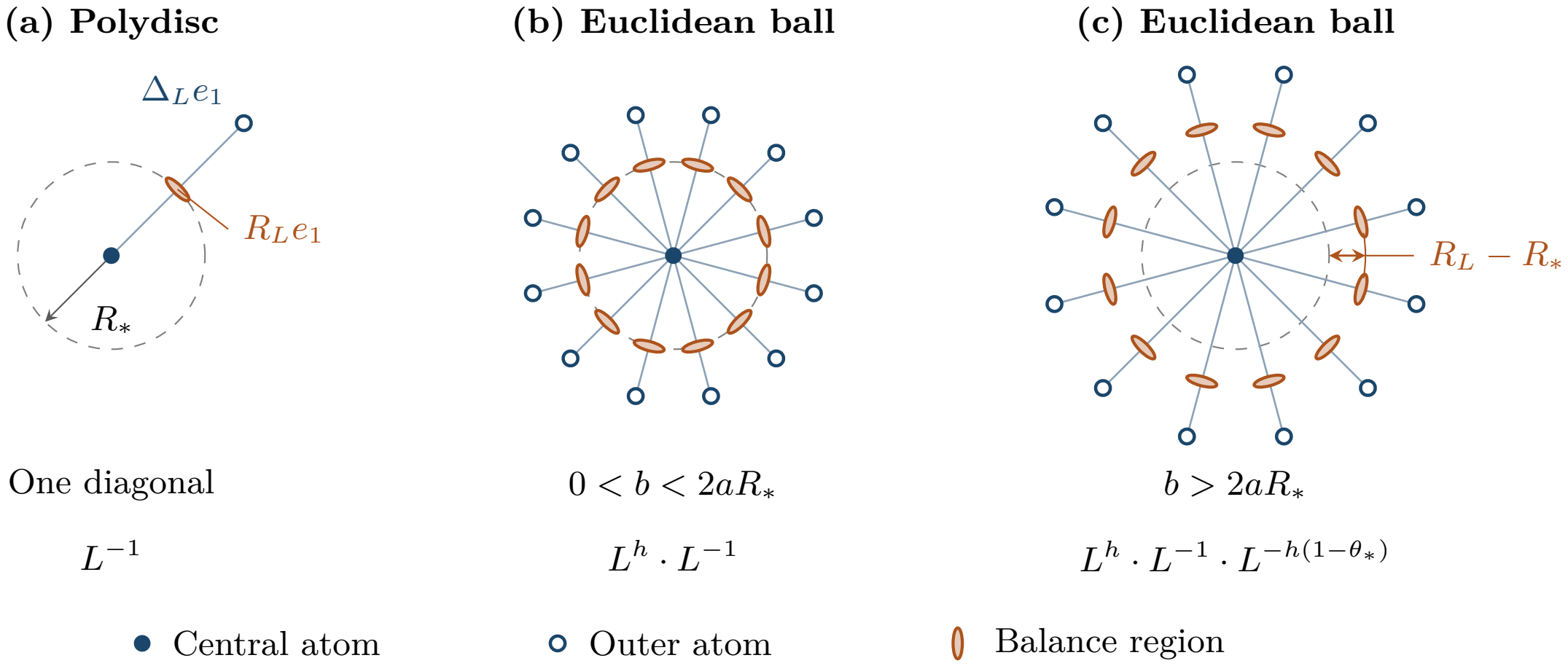
\begin{figure}[!tb]
\centering
\begin{tikzpicture}[font=\footnotesize,atom/.style={draw=inkblue,fill=white,line width=.85pt},
 band/.style={fill=ochre!30,draw=ochre,line width=.8pt},ray/.style={draw=inkblue!50,line width=.5pt}]
\foreach \offsetx/\letterid/\heading in
 {0/a/Polydisc,5.1/b/Euclidean ball,10.2/c/Euclidean ball}{
 \begin{scope}[shift={(\offsetx,0)}]
 \node at (0,2.10) {\textbf{(\letterid) \heading}};
 \draw[black!50,dashed,thin] (0,0) circle (.85);
 \end{scope}
}
\foreach \offsetx/\outerrad/\bandrad/\angleinc in {0/1.70/.85/360,5.1/1.32/.85/30,10.2/1.70/1.18/30}{
 \begin{scope}[shift={(\offsetx,0)}]
 \pgfmathtruncatemacro{\lastindex}{360/\angleinc-1}
 \foreach \j in {0,...,\lastindex}{
  \begin{scope}[rotate={45+\j*\angleinc}]
   \draw[ray] (0,0)--(\outerrad,0);
   \draw[band] (\bandrad,0) ellipse [x radius=.042cm,y radius=.14cm];
   \draw[atom] (\outerrad,0) circle (1.9pt);
  \end{scope}
 }
 \fill[inkblue] (0,0) circle (2.15pt);
 \end{scope}
}
\draw[black!65,thin,>=stealth,->] (-.05,-.05)--(-.601,-.601) node[midway,below right=0pt,text=black] {$R_*$};
\node[above left=1pt,inkblue] at (45:1.70) {$\Delta_L e_1$};
\draw[ochre,thin] (45:.85)--(1.06,.24) node[right=0pt] {$R_L e_1$};
\begin{scope}[shift={(10.2,0)}]
 \draw[ochre,thin] (-10:1.18) arc[start angle=-10,end angle=10,radius=1.18cm];
 \draw[ochre,>=stealth,<->,line width=.55pt] (.85,0)--(1.18,0);
 \draw[ochre,thin] (1.18,0)--(1.62,0) node[right=0pt] {$R_L-R_*$};
\end{scope}
\node at (0,-2.08) {One diagonal};
\node at (5.1,-2.08) {$0<b<2aR_*$};
\node at (10.2,-2.08) {$b>2aR_*$};
\node at (0,-2.72) {$L^{-1}$};
\node at (5.1,-2.72) {$L^h\cdot L^{-1}$};
\node at (10.2,-2.72) {$L^h\cdot L^{-1}\cdot L^{-h(1-\theta_*)}$};
\fill[inkblue] (.28,-3.52) circle (2.15pt) node[right=4pt,text=black] {Central atom};
\draw[atom] (4.05,-3.52) circle (1.9pt) node[right=4pt,text=black] {Outer atom};
\draw[band] (7.68,-3.52) ellipse [x radius=.042cm,y radius=.14cm];
\node[anchor=west] at (7.88,-3.52) {Balance region};
\end{tikzpicture}
\caption{Posterior balance in two dimensions, in units of $\sigma\sqrt L$. In the orange bands the outer atoms together nearly balance the central atom. Panel (a) shows $b\ge 2aR_*$, though one diagonal suffices for the polydisc for all $b>0$. The bands lie within $O(L^{-1})$ of the dashed circle of radius $R_*$ in (a) and (b) and shift outward by order $(\log L)/L$ in (c). At $b=2aR_*$, the reference radius for the ball satisfies $R_L-R_*=K_0/L$, so the polynomial factor is the same as in (b). Widths and shifts are exaggerated. The formulas give the factors multiplying $e^{-IL}$ in dimension $d$.}
\label{fig:directions}
\end{figure}

For a polydisc we use one diagonal direction, $e_1=(1,\dots,1)^\top/\sqrt d$. For a Euclidean ball every direction is extremal, so we take a maximal $L^{-1/2}$-separated set of unit vectors $e_1,\ldots,e_N$. This gives $N\asymp L^h$ directions, where $h=(d-1)/2$. Figure~\ref{fig:directions} shows how the resulting regions of posterior balance contribute to the lower bound.

\noindent\textbf{Posterior balance and the probability of a single band.}
At $x=\sqrt L R_*e_j$, atoms at $0$ and $\sqrt L(R_*+s_*)e_j$ give the extremal residuals $R_*e_j$ and $-s_*e_j$. We adjust the residual lengths to keep the central prior mass bounded below and place a pole strictly inside the complex neighborhood.

A shift of order $(\log L)/L$ in a scaled residual length can change the Gaussian likelihood $e^{-L\norm u^2/2}$ by a power of $L$ without changing its exponential rate. Write
\[
 R_L=R_*+\frac{\alpha\log L+K_0}{L},\qquad
 s_L=s_*-\frac{\nu\log L}{L},\qquad \Delta_L=R_L+s_L.
\]
We choose $\alpha,\nu$ below and fix a sufficiently large $K_0$. Place atoms at $0$ and $\sqrt L \Delta_L e_i$. At the reference point $\sqrt L R_L e_j$, the central and $j$th outer atoms have equal posterior mass for the prior odds in~\eqref{eq:weights},
\[
 \frac{P\{\sqrt L \Delta_L e_j\}}{P\{0\}}=\exp\{-L(R_L^2-s_L^2)/2\}.
\]

To locate a pole, we compare the \emph{combined} posterior mass of the outer atoms with that of the central atom. Denote their ratio by $S(t,w)$ at
\[
 x=(\sqrt L R_L+t/\sqrt L)e_j+w,\qquad w\perp e_j,
\]
where $t$ is bounded and $w$ ranges over a small fixed ball in $e_j^\perp$. The $j$th atom contributes $e^{\Delta_L t}$ to $S$. For $k_i=\sqrt L\norm{e_i-e_j}$, the $i$th contribution is at most $Ce^{-ck_i^2}$ times the $j$th. The logarithmic derivative of the $i$th contribution with respect to $t$ is $\Delta_L e_i^\top e_j=\Delta_L(1-k_i^2/(2L))$. Since separation gives $\sum_i(1+k_i^2)e^{-ck_i^2}\le C$, we obtain
\[
 S(t,w)\asymp e^{\Delta_L t},\qquad \partial_t\log S(t,w)=\Delta_L+O(L^{-1})
\]
uniformly in $N$ (Appendix~\ref{sec:balance}). For each $w$, balance occurs at $t=O(1)$. If $N>1$, then $S(0,w)>1$, so the local solution of $S(t,w)=1$ has $t<0$. For the Euclidean ball with $d\ge2$ and $b>2aR_*$ (Figure~\ref{fig:directions}(c)), the inward correction $t/L=O(L^{-1})$ is smaller in magnitude than the outward shift $R_L-R_*\asymp(\log L)/L$.

To find the tolerance for imbalance, set $(\omega,\eta)=(\ii a\lambda,-\ii b\lambda e_j)$ and divide $D_L$ in~\eqref{eq:jointD} by the central contribution. For $|\lambda|\le2$, the scaled residuals $u_i$ at the outer atoms and $u_0$ at the central atom satisfy $F_L(u_i)-F_L(u_0)=-\ii\lambda T_L+O((1+k_i^2)/L)$. Summing with the same posterior odds gives, uniformly in $N$,
\[
 B_L(\lambda)=1+S e^{-\ii\lambda T_L}+O(L^{-1}),\qquad
 T_L=a(R_L^2-s_L^2)+b\Delta_L.
\]
The leading term has a simple zero at
\[
 \lambda_0=\frac{\pi-\ii\log S}{T_L},\qquad
 |\lambda_0|=\frac{\sqrt{\pi^2+(\log S)^2}}{T_L}.
\]
For $|\log S|\le L^{-1/2}$, the numerator of $|\lambda_0|$ is $\pi+O(L^{-1})$. To leave a margin of the same order in $T_L$, we require $\alpha$ and $\nu$ to cancel the coefficient of $(\log L)/L$. Then~\eqref{eq:margin} gives $T_L-\pi=(2aR_*+b)K_0/L+o(L^{-1})$. Rouch\'e's theorem places a zero of $B_L$ within $C/L$ of $\lambda_0$, with $C$ independent of $K_0$ for all sufficiently large $L$. Choosing $K_0$ large enough puts this zero in $|\lambda|<1$, so the perturbation is admissible. Appendix~\ref{sec:balance} verifies that the numerator of~\eqref{eq:jointN} does not vanish there.

Since $\partial_t\log S\asymp1$, the band $|\log S|\le L^{-1/2}$ has width of order $L^{-1/2}$ in $t$. The rescaling $t/\sqrt L$ gives volume of order $L^{-1}$ in $x$. The reference points $\sqrt L R_L e_j$ are at least $R_L$ apart, so the bands are disjoint for a sufficiently small transverse ball.

\noindent\textbf{Multiple directions and the allocation of prior mass.}
Each band satisfies \mbox{$\norm x^2=LR_L^2+O(1)$}. If the central atom retains a fixed fraction of the prior mass, its contribution to the density is of order $e^{-LR_L^2/2}\asymp L^{-R_*\alpha}e^{-IL}$. Summing over the disjoint bands as in Lemma~\ref{lem:directionBands} gives
\[
 p_L\ \ge\ c\,e^{-IL}\,
 \underbrace{N}_{\text{directions}}\ \cdot\
 \underbrace{L^{-1}}_{\text{volume per band}}\ \cdot\
 \underbrace{L^{-R_*\alpha}}_{\text{cost of the shift}} .
\]

For a polydisc, we take $\alpha=\nu=0$ for any $b>0$. In Figure~\ref{fig:directions}(b), $s_*<R_*$ makes the prior odds exponentially small. Thus the same choice works even with $N\asymp L^h$ outer atoms.

For a Euclidean ball with $b\ge2aR_*$, we have $s_*=R_*$. To keep the combined prior mass of the outer atoms comparable to the central mass, we choose prior odds of order $1/N\asymp L^{-h}$ in~\eqref{eq:weights}. The coefficient of $\log L$ in $L(R_L^2-s_L^2)/2$ is then $h$. Together with the phase constraint on $T_L$, this gives
\[
 R_*(\alpha+\nu)=h,\qquad
 (2aR_*+b)\alpha+(2aR_*-b)\nu=0.
\]
At $b=2aR_*$, adjusting $s_L$ alone at this order suffices, so $\alpha=0$ and the factor remains $L^{h-1}$. For $b>2aR_*$, solving the two equations as in~\eqref{eq:abshift} gives
\[
 R_*\alpha=h\,\frac{b-2aR_*}{2b}=h(1-\theta_*).
\]
For $d\ge2$, the shift in Figure~\ref{fig:directions}(c) thus reduces $L^{h-1}$ to $L^{h\theta_*-1}$. When $a=0$, $\theta_*=1/2$ and the shift costs half the gain in the exponent from using multiple directions.

\noindent\textbf{Upper bounds from posterior concentration.}
For a general input law, the regions of posterior balance need not resemble the bands in Figure~\ref{fig:directions}. To recover the factors in the lower bound, we first estimate the volume of these regions and then account for the prior mass they share.

Even a small posterior tail can affect cancellation because $|e^{F_L(u)}|$ can grow with $r=\norm u$. For a polydisc with $b>0$, the linear term in the leading phase is at most $b\ell(u)$, where $\ell(u)=\norm u_1/\sqrt d$. The deficit $b(r-\ell(u))$ offsets part of the phase increase for $r>R_*$. For a Euclidean ball or $b=0$, set $\ell(u)=r$. For sufficiently small fixed $\kappa>0$, define
\[
 h_{\rm rad}(u)=r^2-R_*^2-\kappa(r-\ell(u)),\qquad
 K(x)=\E_{1,x}g(Lh_{\rm rad}(u)),
\]
where $g(q)=\exp\{\min(q,q/4)\}$. By Lemma~\ref{lem:cancel}, a zero requires $K(x)\ge c_*$.

Averaging the posterior law of $u$ over $X_1$ gives $u\sim N(0,L^{-1}I_d)$ by~\eqref{eq:posteriorAverage}. Since $g(q)e^{-q/2}\le e^{-|q|/4}$, the proof of Lemma~\ref{lem:weight} bounds the weighted density of $u$ by
\[
 C L^{d/2}e^{-IL}\exp\bigl\{-cL\bigl(|r^2-R_*^2|+\kappa(r-\ell(u))\bigr)\bigr\}.
\]
The radial width $O(L^{-1})$ gives $\E_P K(X_1)\lesssim L^{d/2-1}e^{-IL}$. For the polydisc, $\ell(u)=r\cos\varphi$, where $\varphi$ is the angle to the nearest diagonal. Near $R_*$, $r-\ell(u)\asymp\varphi^2$, so $e^{-cL\varphi^2}$ gives angular width $O(L^{-1/2})$ and a factor $L^{-(d-1)/2}=L^{-h}$.

We group the centers in $E_L^0(1)$ into layers defined by \mbox{$c_*e^j\le K(x)<c_*e^{j+1}$} for integers $j\ge0$. By~\eqref{eq:average}, the layers with $j>(d+5)\log L$ have negligible total probability.

For $b>0$, fix a center in a retained layer and a perturbation for which $D_L=0$. We conjugate the perturbation if necessary so that $A=\operatorname{Im}\omega\in[0,a]$ and rotate the weights to center the leading phase interval on $r\le R_*$ at zero. Since the negative real parts contribute little, cancellation of the real parts forces the posterior to concentrate near $R_*n$ and $-s_*n$ for some unit vector $n$. The rotated phases in these two regions are close to $\pi/2$ and $-\pi/2$, respectively. In both regions, $\operatorname{Re}F_L$ is close in posterior mean to a common value, so the complex weights have nearly equal mean moduli. Cancellation of the imaginary parts then gives each region posterior mass $1/2+O(\sqrt{(j+1)/L})$. By~\eqref{eq:mom}, the posterior mean $\bar u(x)$ and covariance $V(x)$ of $u$ satisfy
\[
 \left\|\bar u(x)-\frac{R_*-s_*}{2}n\right\|\lesssim\sqrt{\frac{j+1}{L}},
 \qquad n^\top V(x)n\ge c>0 .
\]

In a small cube of side proportional to $L^{-1/2}$, fix $n$ at one point $x$ of the layer. In local coordinates $y=x+t/\sqrt L$, the identity
\[
 D_t\bigl[\bar u(x+t/\sqrt L)\bigr]=L^{-1/2}(D_x\bar u)(y)=I_d/L-V(y)
\]
turns the variance lower bound into rapid variation along $n$. If $s_*<R_*$, we track $\norm{\bar u(y)}^2$, whose value on the layer is nearly constant even if the extremal direction changes. If $s_*=R_*$, the mean is near zero, so we use $n^\top\bar u(y)$ instead. In both cases the derivative along $n$ is bounded away from zero at $x$, and uniform second derivative bounds preserve this property on the small cube. The range on the layer has length $O(\sqrt{(j+1)/L})$, so slicing parallel to $n$ gives the same bound on the fraction of the cube occupied by the layer.

To convert this volume fraction into a probability bound, we use the larger weight $\widetilde K$ of Lemma~\ref{lem:weight}. Throughout the cube, $q_1(y)\asymp q_1(x)$ and~\eqref{eq:spread} gives $q_1(y)\widetilde K(y)\gtrsim e^j q_1(x)$. Summing over cubes and layers therefore yields
\[
 \Prob_P\{X_1\in E_L^0(1)\}\lesssim \E_P \widetilde K(X_1)\sum_{j\ge0}e^{-j}\sqrt{\frac{j+1}{L}}
 \lesssim L^{-1/2}\E_P \widetilde K(X_1)
\]
without a logarithmic loss (Appendix~\ref{sec:meanVolume}). By~\eqref{eq:average}, the powers $-1$ for the polydisc and $h-1$ for the ball are sharp except for the ball with $d\ge2$ and $b>2aR_*$.

\noindent\textbf{The cost of sharing prior mass across directions.}
In this remaining case, we recover the cost of the outward shift in Figure~\ref{fig:directions}(c) by localizing the inputs that can support posterior balance. Partition the observation space into cubes $\mathcal Q$ of side $\sqrt L$ and write $M_{\mathcal Q}=P(\mathcal Q^*)$ for the prior mass of a fixed enlargement. Let $A_\pm$ be the prior masses in $\mathcal Q^*$ weighted by Gaussian kernels centered at $x\mp\sqrt L R_*n$.

At opposite ends of the diameter, $R_*^2-\norm u^2$ enters the phase gaps with coefficients $c_\pm=b/(2R_*)\pm A$. Normalizing these coefficients gives $\theta_A=c_+/(c_++c_-)=1/2+AR_*/b$ and $1-\theta_A$.

At $A=a$, the phase constraint in the lower bound reads $c_+\alpha=c_-\nu$. The weight $1-\theta_*$ governing the cost of the shift in Figure~\ref{fig:directions}(c) is the minimum of $1-\theta_A$ over $A\in[0,a]$. For each retained center, Lemma~\ref{lem:localBalance} gives
\[
 e^{IL}q_1(x)\lesssim e^{-cL\norm{\bar u(x)}^2} A_+^{\theta_A}A_-^{1-\theta_A}.
\]
Since $1/2\le\theta_A\le\theta_*$, we can extract a power $1-\theta_*$ from each mass and bound the remaining powers using $A_\pm\le M_{\mathcal Q}$. Thus
\[
 A_+^{\theta_A}A_-^{1-\theta_A}
 \le M_{\mathcal Q}^{2\theta_*-1}(A_+A_-)^{1-\theta_*}.
\]
The two kernels in $A_+A_-$ have centers displaced equally and oppositely from $x$. For inputs $y,y'$, the parallelogram identity bounds the sum of the two squared distances below by $2\norm{x-(y+y')/2}^2$. A Gaussian kernel centered at the midpoint thus bounds the product uniformly in $n$.

We now regroup the retained centers by $k=\lfloor L\norm{\bar u(x)}^2\rfloor$, which controls the slice width. On each such layer in $\mathcal Q$, slicing along coordinates of large posterior variance gives length $O(\sqrt{k+1}/L)$ by Lemma~\ref{lem:balanceSlice}. Transverse integration contributes $L^h$ without the kernel and $O(1)$ with it, uniformly in the midpoint. H\"older's inequality combines these bounds with weights $\theta_*$ and $1-\theta_*$, giving
\[
 (L^{h-1})^{\theta_*}(L^{-1})^{1-\theta_*}=L^{h\theta_*-1}.
\]
The pair integral contributes $M_{\mathcal Q}^2$, so the final power of $M_{\mathcal Q}$ is $(2\theta_*-1)+2(1-\theta_*)=1$. Bounded overlap of the enlargements and summability of $e^{-ck}\sqrt{k+1}$ allow us to sum over cubes and layers without changing this power of $L$.

\noindent\textbf{Perturbations of the noise scale alone.}
When $b=0$, the phase depends only on $\norm u^2$. On each retained layer, cancellation places roughly half the posterior mass near the origin and half near the sphere of radius $R_*$. We therefore slice by the second moment $f(x)=\E_{1,x}\norm u^2$, which is then close to $R_*^2/2$. By~\eqref{eq:scaleDerivatives}, the gradient of $t\mapsto f(x+t/\sqrt L)$ at zero has leading term $-R_*^2\bar u(x)/2$. Where the mean residual is large enough for this term to dominate, the first derivative estimate gives a probability bound of order $L^{(d-3)/2}e^{-IL}$ (Appendix~\ref{sec:scaleSlice}).

Opposing residuals on the outer shell can make the gradient vanish. A positive second derivative in some direction still limits the fraction of each small cube occupied by balanced observations, but the gain falls from $L^{-1/2}$ to $L^{-1/4}$ after summing the layers. A small mean forces the outer mass to spread over separated directions. At each such center $x$, we weight separated pairs of independent posterior draws from the shell by their squared distance and normalize to obtain the law $\Pi_x$. Let $v$ be the variance of $u$ in the direction of the pair under the posterior restricted to $\mathcal Q^*$. Then $\E_{\Pi_x}[v^{-1}]\lesssim_{d,a}1$, so Cauchy--Schwarz brings $v$ into the bound on the squared density (Appendix~\ref{sec:outerPairs}).

Bounded density ratios on small cubes let us extract the occupied fraction before applying Cauchy--Schwarz over their union in $\mathcal Q$. At a balanced center with small mean, $f-\norm{\bar u}^2\gtrsim1$, and Lemma~\ref{lem:localCov} transfers this trace bound to the restricted covariance throughout the cube. Thus~\eqref{eq:lineVariance} bounds the union's volume by $O(L^{d/2-1})$ and the integral of $v$ along each slice of $\mathcal Q$ parallel to the pair by $O(L^{-1/2})$. The remaining transverse integral costs at most $L^{[d-3]_+/2}$ and is absent in dimension one (Appendix~\ref{sec:pairIntegration}). After summation the resulting prefactor is
\[
 L^{-1/4}\bigl(L^{d/2-1}\bigr)^{1/2}
 \bigl(L^{-1/2+[d-3]_+/2}\bigr)^{1/2}
 =L^{d/4-1+[d-3]_+/4}.
\]
Its exponent is at most $(d-3)/2$ for $d\ge2$, whereas in dimension one the second derivative estimate gives $-3/4$ in place of $-1$.

For $d\ge2$, the earlier construction extends to $b=0$ with $s_* = 0$ and $\alpha=\nu=0$. By Lemma~\ref{lem:directionBands}, each band contributes at least $cL^{-1}e^{-IL}$. Summing over the $N\asymp L^h$ disjoint bands yields the matching lower bound $p_L\gtrsim L^{(d-3)/2}e^{-IL}$.

To attain the larger probability in dimension one, take the symmetric prior of Section~\ref{sec:failureEvents} on $0,\pm A_L$ with $A_L^2=R_*^2L+K_0$. The log posterior odds of the outer pair against the central atom satisfy $\log\cosh(A_Lx)=A_L^2x^2/2+O(A_L^4x^4)$ as $A_Lx\to0$. An imbalance of order $L^{-1/2}$ thus permits $|x|\asymp L^{-3/4}$. At $x=0$, symmetry makes the corresponding singularity of the noise predictor removable. On $[c_1,c_2]L^{-3/4}$ with $0<c_1<c_2$, the numerator is nonzero at the root, and~\eqref{eq:threePointModulus} places the pole inside the scale disc for sufficiently large fixed $K_0$. Since $q_1(x)\ge c e^{-IL}$ throughout this interval, its probability is at least $c' L^{-3/4}e^{-IL}$. This proves~\eqref{eq:jointPower}.

\section{Uniform Bounds and Local Approximation}\label{sec:modulus}
On the critical curve $I=1$ with $\gamma<0$, Theorem~\ref{thm:joint} guarantees convergence of the Taylor series on the prescribed box with probability at least $1-e^{-L}$ for all large $L$. Yet two nearly canceling weights in~\eqref{eq:jointN} can make the denominator small while their contributions to the numerator reinforce each other. We determine when the same probability budget allows a uniform bound on the modulus throughout the box.

\begin{theorem}[Strict boundary for uniformly bounded extension]\label{thm:bounded}
Fix $d\ge 1$ and $a,b\ge 0$ with $a+b>0$. There exists a finite constant $C=C(d,a,b)$ such that
\begin{equation}\label{eq:bounded}
 \sup_P\Prob_P\{\mathcal M_L(\sigma,X_\sigma)>C\sqrt{L}\}\le e^{-L}
\end{equation}
for all sufficiently large $L$ if and only if $\mathcal D_{\sqrt{2}}(a,b)<\pi$ (equivalently, $I>1$). Replacing $e^{-L}$ by any constant multiple $Ae^{-L}$ ($A>0$) leaves this necessary and sufficient condition unchanged.
\end{theorem}
\begin{proof}
\emph{Sufficiency.} We need a residual ball large enough to make its Gaussian tail smaller than the budget, yet small enough to keep a fixed margin against cancellation. Since $I>1$, we can take $\sqrt{2}<R_0<R_*$, so $\mathcal D_{R_0}(a,b)<\pi$. By Lemma~\ref{lem:osc} and~\eqref{eq:expansion}, for large $L$ the phases on $\norm u\le R_0$ span an interval of length at most $\pi-\varepsilon$ for some fixed $\varepsilon>0$. We rotate the weights so that the phase interval is centered at zero. Since $\operatorname{Re}F_L$ is bounded on the ball, each rotated weight has real part at least $c>0$, uniformly over admissible perturbations. Define the posterior tail functional
\[
 T(\sigma,x)=\E_{\sigma,x}\Bigl[(1+\norm{u})e^{C_0(1+\norm{u}^2)}\ind_{\{\norm{u}>R_0\}}\Bigr],
\]
with $C_0$ large enough that the prefactor dominates both $\abs{e^{F_L(u)}}$ and $\norm{u e^{F_L(u)}}$. Whenever $T(\sigma,x)\le c/(2+2c)$, we have $\abs{D_L}\ge c(1-T(\sigma,x))-T(\sigma,x)\ge c/2$. The numerator $\E_{\sigma,x}[u e^{F_L(u)}]$ in~\eqref{eq:jointN} is also uniformly bounded, so $\mathcal M_L(\sigma,x)\le C\sqrt{L}$. After averaging over $X_\sigma\sim q_\sigma$, we have $u\sim N(0,L^{-1}I_d)$. Polar integration then gives
\[
 \E T(\sigma,X_\sigma)\le C L^{d/2}\int_{R_0}^\infty (1+t)t^{d-1}e^{-(L/2-C_0)t^2}\dd t
 \le C' L^{d/2-1}e^{-LR_0^2/2}=o(e^{-L}).
\]
Markov's inequality yields~\eqref{eq:bounded}.

\emph{Necessity.} Suppose $\mathcal D_{\sqrt{2}}(a,b)\ge\pi$, so $R_*=R\le\sqrt{2}$. We construct a binary input just below the cancellation threshold. On a set of observations of probability greater than $e^{-L}$, the box will be free of zeros but the norm bound will fail. Given $C>0$, set $s_1=s_{R_1}$, $D=R_1+s_1$ and $T_1=\mathcal D_{R_1}(a,b)$ for $0<R_1<R$. Choose $R_1$ so close to $R$ that $\abs{(R_1-s_1 e^{-\ii T_1})/(1+e^{-\ii T_1})}>2C$ (the numerator tends to $R+s_*>0$ while the denominator tends to $0$ as $R_1\uparrow R$).

Set $\sigma=1$ and $e=(1,\dots,1)^\top/\sqrt{d}$. Place two atoms at $0$ and $\sqrt{L}De$ with
\[
 \frac{P\{\sqrt{L}De\}}{P\{0\}}=\exp\{-L(R_1^2-s_1^2)/2\}.
\]
In the slab $e^\top x=\sqrt{L}R_1+t/\sqrt{L}$ ($\abs{t}\le 1$), the posterior mass ratio of $\sqrt{L}De$ to $0$ equals $e^{Dt}$, and the scaled residuals $u_0=x/\sqrt{L}$, $u_1=u_0-De$ satisfy $\abs{\operatorname{Im}(F_L(u_1)-F_L(u_0))}\le T_1+O(L^{-1})<\pi$ for large $L$. The transverse coordinate cancels from both $\norm{u_1}^2-\norm{u_0}^2$ and $u_1-u_0$, making this phase bound uniform even on the unbounded slab. 

The two terms have phase difference strictly below $\pi$, so $K_L(1,x)$ is zero-free there. Evaluating~\eqref{eq:jointN} at $\omega=\ii a$, $\eta=-\ii be$ gives
\[
 \frac{e^\top\mc(\zeta,z)}{\sqrt{L}}\ \longrightarrow\ \frac{R_1-s_1 e^{Dt-\ii T_1}}{1+e^{Dt-\ii T_1}}
\]
uniformly on $\abs{t}\le 1$. By continuity at $t=0$, there exists $c_C\in(0,1)$ such that the left-hand side has modulus exceeding $C$ for $\abs{t}\le c_C$ and large $L$. Since the atom at $0$ carries prior mass at least $1/2$, integrating along $e^\top x$ shows that~\eqref{eq:bounded} is violated with probability at least $c'_C L^{-1/2}e^{-LR_1^2/2}$, whose ratio to $e^{-L}$ diverges because $R_1<\sqrt{2}$.
\end{proof}

\begin{remark}[Pointwise posterior-moment sets versus distribution-free budgets]\label{rem:pointwise}
\citet[Theorem~3.1 and Eq.~(14)]{gao2026local} give lower bounds on the radii of analyticity at \emph{every} center satisfying $\E_{\sigma,x}\exp(\norm U^2/16)\le e^L$. The complement of this level set has probability $O_d(e^{-L})$ under $q_\sigma$. The radii allowed by a probability budget need not work at every point of this level set. For example, when $d=1$, $a=\pi/16$, $b=1<b_{\mathrm{crit}}(a)=\pi/(2\sqrt{2})$, and $P=\frac{1}{2}(\delta_{-2\sigma\sqrt{L}}+\delta_{2\sigma\sqrt{L}})$, the posterior exponential moment at the origin is $e^{L/4}<e^L$ yet $\rho_{\sigma,2}(0)=\frac{\pi\sigma}{4\sqrt{L}}<\frac{b\sigma}{\sqrt{L}}$.
\end{remark}

A bound on the full box gives a Taylor error estimate on every smaller box by Cauchy's formula.

\begin{corollary}[Taylor approximation on a smaller box]\label{cor:taylor}
Suppose $I>1$. For all sufficiently large $L$, with probability at least $1-e^{-L}$, the Taylor polynomials $T_k$ of $\mc$ at $(\sigma,X_\sigma)$ in the active variables satisfy, for all total degrees $k\ge0$ and all $\theta\in(0,1)$,
\[
 \sup_{(\zeta,z)\in K_L^\theta(\sigma,X_\sigma)}
 \norm{\mc(\zeta,z)-T_k(\zeta,z)}
 \le C\sqrt L\,\frac{\theta^{k+1}}{1-\theta},
\]
where $K_L^\theta(\sigma,X_\sigma)$ is the box in \eqref{eq:box} with both radii multiplied by $\theta$.
\end{corollary}
\begin{proof}
To bound the total-degree remainder without counting multi-indices, restrict the extension to a complex line through the center. On the event of Theorem~\ref{thm:bounded}, the function of $t$ obtained by evaluating $\mc$ at
$(\sigma,X_\sigma)+t(\sigma\omega/L,\sigma\eta/\sqrt L)$ has norm at most $C\sqrt L$ for $|t|\le1$ and every admissible pair $(\omega,\eta)$. Its coefficient of $t^j$ collects exactly the terms of total degree $j$ in the Taylor expansion and has norm at most $C\sqrt L$ by Cauchy's formula. Summing the geometric tail for $j>k$ at $t=\theta$ gives the bound throughout the smaller box.
\end{proof}
For fixed $\theta$ and $L$, the cell shrinks in proportion to $\sigma$, but the degree sufficient to approximate $\mc$ to a given accuracy is independent of $\sigma$. At a real point $(\zeta,z)\in K_L^\theta(\sigma,X_\sigma)$, the corresponding approximation to the score function is $-T_k(\zeta,z)/\zeta$. Since $L>2a$ gives $\zeta\ge\sigma/2$, the same event yields
\[
 \left\|\nabla\log q_\zeta(z)+\frac{T_k(\zeta,z)}{\zeta}\right\|
 =\frac{\norm{\mc(\zeta,z)-T_k(\zeta,z)}}{\zeta}
 \le \frac{2C\sqrt L}{\sigma}\,\frac{\theta^{k+1}}{1-\theta}.
\]
Thus the absolute error bound for the score function carries an additional factor of $1/\sigma$.

\noindent\textbf{Taylor approximation on the critical curve.}
The strict condition $I>1$ is necessary for the uniform modulus bound on the full box. At $I=1$, one can still bound the Taylor error on any fixed contraction. Indeed, fix $0<\theta<\rho<1$. By~\eqref{eq:D}, $\mathcal D_{\sqrt{2}}(\rho a,\rho b)=\rho\pi<\pi$. Apply Corollary~\ref{cor:taylor} to the intermediate box $K_L^\rho$ with contraction factor $\theta/\rho$. For all sufficiently large $L$, with probability at least $1-e^{-L}$ we have, simultaneously for all $k\ge0$,
\[
 \sup_{(\zeta,z)\in K_L^\theta(\sigma,X_\sigma)}
 \norm{\mc(\zeta,z)-T_k(\zeta,z)}
 \le C_\rho\sqrt L\,\frac{(\theta/\rho)^{k+1}}{1-\theta/\rho}.
\]

\section{Optimal Dependence on Dimension and Confidence}\label{sec:dim}
Corollary~\ref{cor:spatial} treats vanishing failure probabilities at fixed dimension. We now allow the dimension and the failure probability to vary jointly. All constants in this section and Appendices~\ref{sec:dimUpper} and~\ref{sec:dimLower} are absolute unless otherwise stated.

\subsection{Joint Extension and Optimal Radii}\label{sec:jointRadii}
In addition to $r_{d,2}$ and $r_{d,\infty}$ in Section~\ref{sec:joint}, define
\[
 r_{d,\mathrm{sc}}(\delta)=
 \sup\bigl\{r>0:\sup_P\Prob_P\{\rho_{\sigma,\mathrm{sc}}(X_\sigma)\le r\sigma\}\le\delta\bigr\},
\]
where $\rho_{\sigma,\mathrm{sc}}(x)$ is the radius of convergence of $\zeta\mapsto\mc(\zeta,x)$ at $\sigma$. It is measurable by the Cauchy--Hadamard formula and continuity of the Taylor coefficients in $x$. Rescaling $Y$ and $x$ by $1/\sigma$ shows that all three quantiles are independent of $\sigma$.

For $\delta\in(0,e^{-1}]$, set $L=\log(1/\delta)$, $D=d+L$ and
\begin{equation}\label{eq:dimRadii}
 H=1+\max\{0,\log(\delta\sqrt d)\},\qquad
 \ell_\sigma(d,L)=\frac{1}{\sqrt{dL}+L},\qquad \ell_x(d,L)=\frac{H}{\sqrt D}.
\end{equation}

\begin{theorem}[Joint extension and optimal orders of the radii]\label{thm:dim}
Fix $d\ge1$, a target distribution $P$ on $\R^d$, $\sigma>0$ and $\delta\in(0,e^{-1}]$. There exists a Borel set $\Omega\subseteq\R^d$ with $\Prob_P(X_\sigma\in\Omega)\ge1-\delta$ such that for every $x\in\Omega$ the noise predictor $\mc$ extends holomorphically to a neighborhood of
\begin{equation}\label{eq:dimBox}
 |\zeta-\sigma|\le c\sigma \ell_\sigma(d,L),\qquad \norm{z-x}\le c\sigma \ell_x(d,L)
\end{equation}
with $\norm{\mc(\zeta,z)}\le C\sqrt D$ on this set. Moreover,
\begin{equation}\label{eq:dimQuantiles}
 r_{d,\mathrm{sc}}(\delta)\asymp \ell_\sigma(d,L),\qquad
 r_{d,2}(\delta)\asymp \ell_x(d,L),\qquad
 r_{d,\infty}(\delta)\asymp \ell_x(d,L)/\sqrt d .
\end{equation}
\end{theorem}

At fixed confidence and large $d$, the Euclidean spatial radius exceeds the radius of analyticity in the noise scale by a factor of order $\log d$. For $L\ge d$, we recover the respective orders $\sigma/\sqrt L$ and $\sigma/L$ from Sections~\ref{sec:joint} and~\ref{sec:modulus} with absolute constants. Binary inputs give matching upper bounds in this regime (Appendix~\ref{sec:dimLower}).

The joint extension in~\eqref{eq:dimBox} gives all three lower bounds in~\eqref{eq:dimQuantiles}, since the spatial ball contains a polydisc of coordinate radius $c\sigma\ell_x(d,L)/\sqrt d$. If we shrink both radii by a factor $\theta\in(0,1)$, the proof of Corollary~\ref{cor:taylor} gives a Taylor error at most $C\sqrt D\,\theta^{k+1}/(1-\theta)$.

\noindent\textbf{Step sizes for local Taylor approximation.}
Consider the exact PF-ODE~\eqref{eq:truePF} starting at $X_\sigma=x\in\Omega$. Let $r_\sigma,r_x$ be the scale and spatial radii in~\eqref{eq:dimBox}. Up to a first exit, the speed is bounded by $C\sqrt D$. Thus no exit can occur if the scale change $h\in(0,\sigma)$ and the displacement bound $C\sqrt D\,h$ are at most half their respective radii, or equivalently, if
\[
 h\le\frac12\min\left\{r_\sigma,\frac{r_x}{C\sqrt D}\right\}.
\]
Substituting the radii from~\eqref{eq:dimBox} gives the following sufficient condition for using the same Taylor expansion throughout the step.
\[
 0<\frac h\sigma\le c_*\min\left\{\frac{1}{\sqrt{dL}+L},\frac{H}{d+L}\right\},
 \qquad c_*=\min\{1/2,c/2,c/(2C)\}.
\]
For $L\ge d$, both terms in the minimum have order $1/L$. At fixed confidence and large $d$, the spatial displacement bound gives a sufficient relative step size $h/\sigma$ of order $(\log d)/d$, whereas the scale radius alone permits relative steps of order $1/\sqrt d$. Section~\ref{sec:path} treats expansions centered at successive points of the exact trajectory.

\noindent\textbf{Why centering matters.}
At fixed confidence, a direct bound on the scale term in~\eqref{eq:expansion} uses $\norm U^2$ of order $d$ and suggests a radius of only $\sigma/d$. A common shift in the log likelihoods cancels in Bayes' formula. Writing $\zeta=\sigma e^w$ and $z=x+\sigma v$, we can therefore work with the centered first-order terms
\[
 w(\norm U^2-d)\qquad\text{and}\qquad -v^\top(U-\mc(\sigma,x)).
\]
Lemma~\ref{lem:energy} controls the fluctuations of $\norm U^2$ on the scale $\sqrt{dL}+L$. For $|w|\le\ell_\sigma(d,L)=(\sqrt{dL}+L)^{-1}$, fluctuations of this size contribute at most a constant to the centered scale term. The spatial term depends on directional posterior variances (Section~\ref{sec:posteriorCov}). Appendix~\ref{sec:dimUpper} treats both perturbations simultaneously.

\noindent\textbf{A matching example for the scale radius.}
For $1\le L\le d$, we seek a mixture whose posterior odds change rapidly with scale, yet remain close to one at $\sigma=1$ on a set of probability greater than $e^{-L}$. 

Fix a sufficiently small absolute constant $\epsilon>0$ and take $d$ sufficiently large. Set $\sigma=1$ and $\tau=\epsilon\sqrt{L/d}$. Choose the weights of an atom at the origin and a Gaussian component $N(0,\tau I_d)$ so that their posterior masses agree at $\norm x^2=d$ (Appendix~\ref{sec:dimScale}). This requires log prior odds of order $d\tau^2=\epsilon^2 L$ for the Gaussian component.

For this choice of $\epsilon$, the shell $|\norm x^2-d|\le 1/\tau$ has probability greater than $e^{-L}$. Here the log posterior odds $F$ in~\eqref{eq:F} satisfy $|F(1)|\le 1/2$ and $|F'(1)|\asymp d\tau\asymp\sqrt{dL}$. Rouch\'e's theorem applied to the linear approximation locates a point within $O(1/\sqrt{dL})$ of $\zeta=1$ where the log odds equal $\ii\pi$. The two components cancel in the denominator, but their conditional means differ on the shell, giving a pole.

\subsection{Sharp Bounds on Posterior Covariance}\label{sec:posteriorCov}
A spatial displacement changes the posterior weights through projections of the noise onto the direction of displacement. The largest posterior variance over unit directions is $\norm{\Sigma_\sigma(x)}_{\op}$. Both upper bounds below follow from a second moment estimate for $\norm{\Sigma_\sigma(X_\sigma)}_F$, proved by Gaussian integration by parts in Lemma~\ref{lem:cov}. Appendix~\ref{sec:jointPerturbations} uses the resulting high-probability bound on all directional variances to obtain the factor $H$ in the spatial radius of Theorem~\ref{thm:dim}. The mixture that limits this radius also gives the matching covariance lower bounds (Appendices~\ref{sec:dimSpace}--\ref{sec:covLower}).

\begin{proposition}[Sharp dimension dependence of posterior covariance]\label{cor:dimCov}
For all $d\ge1$ and $\sigma>0$,
\begin{align}
 \sup_P \E_P\norm{\Sigma_\sigma(X_\sigma)}_F^2
 &\asymp d^{3/2},\label{eq:dimCovMoment}\\
 \sup_P\Prob_P\{\norm{\Sigma_\sigma(X_\sigma)}_{\op}\ge c_0d\}
 &\asymp d^{-1/2}\label{eq:dimCovTail}
\end{align}
for some absolute constant $c_0>0$.
\end{proposition}

The exponent $3/2$ comes from centering the Gaussian energy. For each input law $P$, the identity~\eqref{eq:ibp} in Lemma~\ref{lem:cov} expresses $2\E_P\norm{\Sigma_\sigma(X_\sigma)}_F^2$ as the expectation of
$(\norm Z^2-d)\norm{Z-\mc(\sigma,X_\sigma)}^2$.
The two factors have $L^2$ norms bounded by constants times $\sqrt d$ and $d$, respectively, uniformly in $P$. Applying Cauchy--Schwarz and then taking the supremum over $P$ gives the upper bound in~\eqref{eq:dimCovMoment}. For the unit-noise channel with input $Y/\sigma$, \citet{dytso2018disturbance} bound the expected squared Frobenius norm of the posterior covariance per dimension by $d+2$. The covariance is $\Sigma_\sigma(X_\sigma)$, so in our notation their bound is $\E_P\norm{\Sigma_\sigma(X_\sigma)}_F^2\le d(d+2)$.

Equation~\eqref{eq:dimCovTail} also bounds the probability that the posterior mean $M_\sigma$ of the clean data has a large directional derivative. Indeed, by the Hatsell--Nolte identity \citep{dytso2023conditional},
\[
 D_x M_\sigma(x)=\sigma^{-2}\Cov(Y\mid X_\sigma=x)=\Sigma_\sigma(x).
\]

\noindent\textbf{From covariance to a larger spatial radius.}
The residual length alone gives a radius of order $\sigma/\sqrt D$. Markov's inequality applied to~\eqref{eq:dimCovMoment} and the energy estimate in Lemma~\ref{lem:energy} each cost a failure probability of at most $\delta/2$. Combining them as in~\eqref{eq:covgood} gives, with probability at least $1-\delta$,
\[
 \frac{\norm{\Sigma_\sigma(X_\sigma)}_{\op}^{1/2}}{\sqrt D}
 \le C\min\{1,(\delta\sqrt d)^{-1/4}\}=Ce^{-(H-1)/4}.
\]
The bound on the posterior second moment of the noise controls this ratio when $\delta\sqrt d\le1$. For $\delta\sqrt d>1$, the decay in $H$ offsets the growth of the exponential weight on a larger ball. Indeed, at spatial radius $c\sigma H/\sqrt D$, the centered spatial term in the log likelihood ratio has posterior $L^2$ norm at most $CcH e^{-(H-1)/4}$ by~\eqref{eq:B2}. The exponential moment in~\eqref{eq:exp} is at most $Ce^{CcH}$. By Cauchy--Schwarz, the spatial contribution to the change in the normalized denominator is at most $CcH e^{-(H-1)/4+CcH}$, which is $O(c)$ uniformly in $H$ for sufficiently small $c$.

\noindent\textbf{Why the logarithmic gain is optimal.}
A short displacement can offset small posterior odds if the log odds vary rapidly. By choosing a direction with equal coordinate magnitudes, we obtain matching upper bounds on both spatial radii from the same pole.

For large $d$ and $1\le L\le d$, we mix a standard Gaussian and the empirical law of $N=\lceil 2^{d/2}\rceil$ independent standard Gaussian vectors $Y_i$ in proportions $9:1$. At $\sigma=1$, fix $x$ in a typical shell of $N(0,2I_d)$. Let $W_i$ denote the likelihood ratio of atom $i$ to the Gaussian component. The corresponding posterior odds are $W_i/(9N)$ by~\eqref{eq:mix}. Under the change of measure with density $W_i$ (Appendix~\ref{sec:dimSpace}), $\log W_i$ fluctuates on the scale $\sqrt d$ around $(d/2)\log 2$. The choice of $N$ thus cancels the leading term of $\log W_i$ in the log posterior odds.

For small absolute constants $\epsilon,c_1>0$, set $\alpha=\epsilon/(1+\delta\sqrt d)$. A candidate satisfies $W_i\in[N\alpha,2N\alpha]$ and $\norm{Y_i-x/2}_1\ge c_1d$, where $x/2$ is the posterior mean within the Gaussian component. By~\eqref{eq:candidate}, the expected count is of order $1/(\alpha\sqrt d)=(\delta+d^{-1/2})/\epsilon$.

The direction $u_i=d^{-1/2}\operatorname{sgn}(Y_i-x/2)$ maximizes the directional derivative of the log odds subject to $\norm u_\infty\le1/\sqrt d$, giving $\norm{Y_i-x/2}_1/\sqrt d\asymp\sqrt d$. As shown in~\eqref{eq:randomF}, dividing the density of the noisy observation along $x+t u_i$ by a nonvanishing factor leaves a single exponential from atom $i$ and a background $B_i(t)$ from the remaining components.

For fixed $x$, independence gives the probability that at least one atom qualifies as a candidate. To bound the probability that some candidate has an uncontrolled background, we condition on each $Y_i$, apply~\eqref{eq:failbackground} and sum over $i$. With probability greater than $2\delta$, some candidate has a bounded, nearly constant background.

For a realization $\mathcal Y$ of the atoms, let $E_{\mathcal Y}$ be the set of observations in the shell for which some candidate has such a background. For every realization, the noisy marginal dominates $0.9\,N(0,2I_d)$. The shell has probability at least $0.92$ under $N(0,2I_d)$ by Chebyshev's inequality (Appendix~\ref{sec:dimSpace}). By Tonelli's theorem, the probability of $X_1\in E_{\mathcal Y}$, averaged over the random atoms, is at least $0.9\cdot0.92\cdot2\delta>\delta$. For each $d$ and $\delta$ in this regime, we fix a realization for which this probability exceeds $\delta$.

For $x\in E_{\mathcal Y}$, select a candidate $i$ with controlled background. If we hold $B_i$ constant, a real displacement of order $\log(1/\alpha)/\sqrt d$ offsets the atom's small weight and an imaginary displacement of order $1/\sqrt d$ supplies a phase shift of $\pi$. The small variation of $B_i$ allows us to apply Rouch\'e's theorem to locate a nearby zero and hence a pole. Since $\norm{u_i}_2=1$ and $\norm{u_i}_\infty=d^{-1/2}$, this pole yields both bounds in~\eqref{eq:dimSpaceEvent} throughout $E_{\mathcal Y}$. At noise level $\sigma$, the corresponding upper bounds are of order $\sigma(1+\log(1/\alpha))/\sqrt d\asymp\sigma H/\sqrt d$ in Euclidean norm and $\sigma H/d$ in maximum norm.

For the covariance lower bounds take $\sigma=1$ and $\delta=d^{-1/2}$, so $\alpha=\epsilon/2$.
For each $x\in E_{\mathcal Y}$, the selected atom and the Gaussian component both have posterior probabilities bounded away from zero.
Their conditional means differ by order $\sqrt d$ along $u_i$.
By the law of total variance, this separation contributes a term of order $d$ to the posterior variance in that direction (Appendix~\ref{sec:covLower}).

Thus $\norm{\Sigma_1(x)}_{\op}\ge c_0d$ on an event of probability at least $d^{-1/2}$. Since $\norm{\Sigma_1(x)}_F\ge\norm{\Sigma_1(x)}_{\op}$, the same event contributes at least $c_0^2d^{3/2}$ to the second moment in~\eqref{eq:dimCovMoment}. Markov's inequality gives the matching upper bound in~\eqref{eq:dimCovTail}.

\subsection{Limits on the Regularity of the Score Function}\label{sec:scoreLimits}
Since $J_\sigma(x)=\sigma^2\nabla^2\log q_\sigma(x)=\Sigma_\sigma(x)-I_d$, the large posterior variance in Section~\ref{sec:posteriorCov} forces the normalized Jacobian of the score function to have large operator norm. To compare this example with the general upper bound, we apply Cauchy's estimate along spatial unit directions in~\eqref{eq:dimBox}. For $x\in\Omega$, we obtain
\[
 \sigma^2\norm{\nabla^2\log q_\sigma(x)}_{\op}
 =\sigma\norm{D_x\mc(\sigma,x)}_{\op}
 \le \frac{C D}{cH}.
\]
At failure probability $\delta=d^{-4}$, this bound is linear in $d$. The example attains this order at $\sigma=1$ with probability at least $d^{-1/2}$. It has atoms, however, and the conjecture below concerns absolutely continuous inputs. We first put the two Gaussian channels in the same units, then smooth the atoms while retaining the large Jacobian.

For $v\in(0,1)$, let $p_v$ denote the density of
$X^{(v)}=\sqrt{1-v}\,Y+\sqrt v\,Z$.
\citet[Definition~3.2]{jiao2026optimal}
define the non-uniform Lipschitz constant $K_d(P)$ of the variance-scaled score function $v\nabla\log p_v$
as the least $K\ge1$ such that
\[
 \Prob_P\bigl\{v\norm{\nabla^2\log p_v(X^{(v)})}_{\op}>K\bigr\}
 \le d^{-4}\qquad\text{for every }v\in(0,1).
\]
They conjecture \citep[p.~6, after Example~3]{jiao2026optimal} that
a single polynomial in $\log(dT)$ bounds $K_d(P)$ uniformly over
all absolutely continuous input laws, where $T$ is the number of
sampling steps.

\Needspace{11\baselineskip}
\begin{corollary}[Sharp non-uniform Lipschitz bounds for score functions under Gaussian smoothing]\label{cor:scoreLip}
Let $\mathcal C_d$ consist of laws on $\R^d$ with a strictly positive
real analytic density and $\E_P\norm Y^2\le 2d$. As $d\to\infty$,
\[
 \sup_{P\in\mathcal C_d}K_d(P)\asymp d.
\]
More precisely, for $v=1/3$ and some absolute $c>0$,
\[
 \sup_{P\in\mathcal C_d}
 \Prob_P\bigl\{v\norm{\nabla^2\log p_v(X^{(v)})}_{\op}\ge cd\bigr\}
 \asymp d^{-1/2}.
\]
\end{corollary}

\begin{proof}
Since $X^{(v)}=\sqrt{1-v}\,X_\sigma$ for $\sigma^2=v/(1-v)$,
differentiating the rescaled log density gives
\[
 v\nabla^2\log p_v(X^{(v)})
 =\sigma^2\nabla^2\log q_\sigma(X_\sigma)
 =\Sigma_\sigma(X_\sigma)-I_d.
\]
For the last equality, differentiate $M_\sigma(x)=x+\sigma^2\nabla\log q_\sigma(x)$ and use $D_x M_\sigma(x)=\Sigma_\sigma(x)$.

The two conclusions require tail bounds at different probability levels. For fixed $c>0$ and large $d$, the event in the corollary requires
$\norm{\Sigma_\sigma(X_\sigma)}_F\ge cd-1\ge cd/2$.
By~\eqref{eq:dimCovMoment} and Markov's inequality, its probability is
$O_c(d^{-1/2})$.

To reach failure probability $d^{-4}$, we use the exponential moment of the trace. Since $\tr\Sigma_\sigma(X_\sigma)\le\E[\norm Z^2\mid X_\sigma]$, conditional Jensen's inequality gives
\[
 \E\exp\bigl(\tr\Sigma_\sigma(X_\sigma)/4\bigr)
 \le\E e^{\norm Z^2/4}=2^{d/2}.
\]
By the exponential Markov inequality, for every $\sigma>0$ and $L>0$,
\[
 \Prob_P\bigl\{\tr\Sigma_\sigma(X_\sigma)>2d\log 2+4L\bigr\}
 \le 2^{d/2}e^{-(2d\log 2+4L)/4}=e^{-L}.
\]
Taking $L=4\log d$ and using $\norm{\Sigma_\sigma(X_\sigma)}_{\op}\le\tr\Sigma_\sigma(X_\sigma)$ gives
$K_d(P)\le 1+2d\log 2+16\log d$ for every input law.

For the lower bounds, choose the input $Y$ in Appendix~\ref{sec:covLower}
with $\E\norm Y^2\le 1.1d$ and
$\Prob\{\norm{\Sigma_1(X_1)}_{\op}\ge c_0d\}\ge d^{-1/2}$.
To smooth the atoms in $Y$ while preserving the observation law up to
rescaling, we split the noise into two independent components of equal
variance. Let $Z_1,Z_2$ be independent standard Gaussian vectors,
jointly independent of $Y$, and set $\widetilde Y=Y+Z_1/\sqrt2$.
Its law $\widetilde P$ is a finite mixture of nondegenerate Gaussians
and hence has a strictly positive real analytic density. Moreover,
$\E\norm{\widetilde Y}^2=\E\norm Y^2+d/2\le 1.6d$.
At $v=1/3$ the new observation is
\[
 \widetilde X^{(1/3)}
 =\sqrt{2/3}\,\widetilde Y+Z_2/\sqrt3
 =\sqrt{2/3}\,X_1,\qquad Z=(Z_1+Z_2)/\sqrt2.
\]
Writing $\widetilde p_{1/3}$ for its density, we obtain
\[
 \tfrac13\nabla^2\log\widetilde p_{1/3}(\widetilde X^{(1/3)})
 =\tfrac12\nabla^2\log q_1(X_1)
 =\tfrac12\bigl(\Sigma_1(X_1)-I_d\bigr).
\]
When $\norm{\Sigma_1(X_1)}_{\op}\ge c_0d$, the operator norm is at least
$(c_0d-1)/2\ge c_0d/4$ for large $d$. This proves the probability
lower bound with $c=c_0/4$ and forces $K_d(\widetilde P)\ge cd$
since $d^{-1/2}>d^{-4}$.
\end{proof}

The example satisfies the moment condition in \citet[Assumption~3.1]{jiao2026optimal}
since $2d\le d^{c_R}$ for any fixed $c_R>1$ and all sufficiently large $d$.
Taking $T=d^2$ meets the step requirement in \citet[Theorem~3.4]{jiao2026optimal}.
Every fixed polynomial in $\log(dT)=3\log d$ is then $o(d)$, contradicting
the conjectured bound. The smoothed input has one Gaussian component
with covariance $3I_d/2$ and $N=\lceil 2^{d/2}\rceil$ components with covariance $I_d/2$.
Since $\log(N+1)\asymp d$, the upper bound in \citet[Example~2]{jiao2026optimal}
gives $K_d(\widetilde P)=O(d\log d)$, consistent with the linear lower bound.

For sufficiently large $k\le d$, \citet[Proposition~A.1]{wang2026query} construct
a random sign vector $W$ for which the Jacobian of the posterior mean has operator norm
at least $ck$ with probability at least $c'/k$ at noise variance $v_\star\ge1/4$.
Dividing the input and observation by $\sqrt{v_\star}$ gives unit noise
variance and preserves this Jacobian. Embed $W/\sqrt{v_\star}$ in $\R^d$
by padding with zeros and add independent $N(0,I_d/2)$ noise as above.
The second moment is $k/v_\star+d/2\le4k+d/2$. For $k=d$ this gives
$4.5d$, within the bound in \citet[Assumption~3.1]{jiao2026optimal}.

For $k=\lfloor d/3\rfloor$, the resulting smoothed law $P$ belongs to $\mathcal C_d$.
Independence of the two coordinate blocks lets us apply the calculation
at $v=1/3$ to the first $k$ coordinates alone. The corresponding block
of $v\nabla^2\log p_v(X^{(v)})$ has operator norm at least $(ck-1)/2$
with probability at least $c'/k$. Thus $K_d(P)\gtrsim d$ since
$k\asymp d$ and $c'/k>d^{-4}$ for large $d$.

\noindent\textbf{The Jacobian of the posterior mean in high-accuracy sampling.}
\citet[Assumption~4.5]{chen2026high} parametrize the Gaussian channel by its noise variance $\sigma^2$. For each $\delta\in(0,1)$, they require a threshold $L_{\op,\delta}$ such that
\[
 \Prob_P\{\norm{D_xM_\sigma(X_\sigma)}_{\op}>L_{\op,\delta}\}
 \le \delta/d_\star^5
 \qquad\text{for every }\sigma^2\ge\sigma_0^2.
\]
Here $D_xM_\sigma(x)=\Sigma_\sigma(x)$, and $d_\star$ is their intrinsic dimension (Definition~4.1). For the Gaussian mixture $\widetilde P$ obtained by smoothing the atoms in the proof of Corollary~\ref{cor:scoreLip}, $d_\star=d$ because its support $\R^d$ has infinite covering number at every finite radius.

Suppose $\sigma_0^2\in(0,1/2]$. At $\sigma^2=1/2$, this mixture satisfies $\norm{\Sigma_\sigma(X_\sigma)-I_d}_{\op}\ge cd$ with probability at least $d^{-1/2}$. On this event $\norm{\Sigma_\sigma(X_\sigma)}_{\op}\ge cd-1$. Since $d^{-1/2}>\delta/d^5$, the least admissible $L_{\op,\delta}$ is at least $cd-1$. The trace bound above with $L=\log(d^5/\delta)$ gives an upper bound of $2d\log 2+4\log(d^5/\delta)$, consistent with their Corollary~E.4. Thus the least threshold has order $d$ whenever $\log(1/\delta)=O(d)$.

The same linear lower bound holds under the early-stopping interpretation of \citet[Footnote~4]{chen2026high}. Take the input law $P_{\mathcal Y}$ selected in Appendix~\ref{sec:covLower} as the data distribution, with $\alpha_0=1$ and $\sigma_0^2=1/2$. The resulting target is $\widetilde P=P_{\mathcal Y}*N(0,I_d/2)$. The Gaussian component of $P_{\mathcal Y}$ gives $d_\star=d$. At noise variance $\sigma^2=1\ge\sigma_0^2$, this input satisfies $\Prob_{P_{\mathcal Y}}\{\norm{D_xM_1(X_1)}_{\op}\ge c_0d\}\ge d^{-1/2}$.

Their Proposition~4.10 allows $L_{\op,\delta}\le L_{\op}\operatorname{polylog}(M/\delta)$. If the auxiliary parameter $M$ grows at most polynomially in $d$, taking $\delta=1/2$ forces $L_{\op}\gtrsim d/\operatorname{polylog}(d)$. Thus neither branch of $\min\{\sqrt{dL_{\op}},\,d_\star^{2/3}L_{\op}^{1/3}\}$ in their query upper bound yields a polynomial improvement over linear dependence on $d$ for these inputs.

\subsection{Posterior Covariance Across Noise Levels}\label{sec:covAcross}
The same target distribution $P$ determines the noisy marginals at all noise levels. For each fixed $P$, we integrate the expected squared Frobenius norm of the posterior covariance of the noise with respect to $\log\sigma$. The resulting bound controls the expected time spent above the Jacobian threshold in Corollary~\ref{cor:scoreLip} and enters the analysis of discretization error.

\subsubsection*{Covariance evolution and occupation time}
For a fixed target distribution $P$, define
\[
 V_{P,1}(\sigma)=\E_P\tr\Sigma_\sigma(X_\sigma),\qquad
 V_{P,2}(\sigma)=\E_P\norm{\Sigma_\sigma(X_\sigma)}_F^2.
\]

\Needspace{6\baselineskip}
The first is the mean squared error of the optimal noise predictor, so $0\le V_{P,1}\le d$ by total variance. Where $V_{P,2}\asymp d^{3/2}$ for large $d$, the prediction risk increases with $\log\sigma$ at a rate of order $d^{3/2}$. Indeed, for every $P$ and $\sigma>0$,
\begin{equation}\label{eq:covEvolution}
 V_{P,2}(\sigma)=V_{P,1}(\sigma)+\frac12\frac{\dd V_{P,1}(\sigma)}{\dd\log\sigma}.
\end{equation}
Since the prediction risk $V_{P,1}(\sigma)$ is at most $d$, it cannot increase at this rate over a long interval in $\log\sigma$. For $\mathcal I=[\sigma_-,\sigma_+]$ with $0<\sigma_-<\sigma_+<\infty$, write $\ell_{\mathcal I}=\log(\sigma_+/\sigma_-)$. Integrating~\eqref{eq:covEvolution} gives
\begin{align}
 \int_{\sigma_-}^{\sigma_+}V_{P,2}(\sigma)\frac{\dd\sigma}{\sigma}
 &=\int_{\sigma_-}^{\sigma_+}V_{P,1}(\sigma)\frac{\dd\sigma}{\sigma}
   +\frac{V_{P,1}(\sigma_+)-V_{P,1}(\sigma_-)}2 \notag\\
 &\le d\left(\ell_{\mathcal I}+\frac12\right).
 \label{eq:covScaleIntegral}
\end{align}

For the Gaussian target distribution $P_R=N(0,R^2 I_d)$, we have $\Sigma_\sigma(x)=R^2 I_d/(R^2+\sigma^2)$. Thus $V_{P_R,2}(\sigma)=d(R^2/(R^2+\sigma^2))^2$ converges uniformly to $d$ on $\mathcal I$ as $R\to\infty$. Taking the limit of the integrals and using~\eqref{eq:covScaleIntegral} yields
\[
 d\ell_{\mathcal I}
 \le \sup_P\int_{\sigma_-}^{\sigma_+} V_{P,2}(\sigma)\frac{\dd\sigma}{\sigma}
 \le d\left(\ell_{\mathcal I}+\frac12\right).
\]
Allowing $P$ to vary with $\sigma$ increases the order from $d$ to $d^{3/2}$ for fixed $\ell_{\mathcal I}>0$. Indeed, by~\eqref{eq:dimCovMoment},
\[
 \int_{\sigma_-}^{\sigma_+}\sup_P V_{P,2}(\sigma)\frac{\dd\sigma}{\sigma}
 \asymp d^{3/2}\ell_{\mathcal I}.
\]

\noindent\textbf{Large Jacobians across noise levels.}
At any prescribed $\sigma$, rescaling the construction at noise level one in Proposition~\ref{cor:dimCov} by $\sigma$ gives a law $P$ with $V_{P,2}(\sigma)\gtrsim d^{3/2}$. For fixed $P$ and any $u>0$, however, \eqref{eq:covScaleIntegral} gives
\[
 \bigl|\{w\in[\log\sigma_-,\log\sigma_+]:V_{P,2}(e^w)\ge u d^{3/2}\}\bigr|
 \le \frac{\ell_{\mathcal I}+1/2}{u\sqrt d}.
\]
Since $J_\sigma(x)=\Sigma_\sigma(x)-I_d$, for $cd\ge2$ the triangle inequality and Markov's inequality give
\[
 p_{P,c}(\sigma):=\Prob_P\{\norm{J_\sigma(X_\sigma)}_{\op}\ge cd\}
 \le \Prob_P\{\norm{\Sigma_\sigma(X_\sigma)}_F\ge cd/2\}
 \le \frac{4V_{P,2}(\sigma)}{c^2d^2}.
\]
By~\eqref{eq:dimCovMoment}, $p_{P,c}(\sigma)\lesssim_c d^{-1/2}$ uniformly in $P$ and $\sigma$. For sufficiently small fixed $c>0$, Corollary~\ref{cor:scoreLip} gives a matching lower bound at $\sigma=1/\sqrt2$.

To quantify the range of scales on which this probability is large, fix $P$ and $\eta>0$. Then $p_{P,c}(\sigma)\ge\eta/\sqrt d$ implies $V_{P,2}(\sigma)\ge(\eta c^2/4)d^{3/2}$. Taking $u=\eta c^2/4$ in the level set bound above gives
\[
 S_{P,c,\eta}:=\{w\in[\log\sigma_-,\log\sigma_+]:p_{P,c}(e^w)\ge\eta/\sqrt d\},
 \qquad |S_{P,c,\eta}|\le\frac{4(\ell_{\mathcal I}+1/2)}{\eta c^2\sqrt d}.
\]

The set $S_{P,c,\eta}$ is deterministic for fixed $P$. For either exact reverse process in Section~\ref{sec:path}, let $X_\sigma$ denote its state at scale $\sigma$. The time in $\log\sigma$ for which the Jacobian norm is at least $cd$ is the random variable
\begin{equation}\label{eq:occupation}
 T_{c,d}=\int_{\mathcal I}\ind_{\{\norm{J_\sigma(X_\sigma)}_{\op}\ge cd\}}\frac{\dd\sigma}{\sigma}.
\end{equation}
Both processes have marginal density $q_\sigma$ at scale $\sigma$. For $cd\ge2$, Tonelli's theorem, the bound on $p_{P,c}$ and~\eqref{eq:covScaleIntegral} give
\begin{equation}\label{eq:occupationUpper}
 \begin{aligned}
 \E_P T_{c,d}
 &=\int_{\mathcal I}p_{P,c}(\sigma)\frac{\dd\sigma}{\sigma}\\
 &\le\frac{4}{c^2d^2}\int_{\mathcal I}V_{P,2}(\sigma)\frac{\dd\sigma}{\sigma}
 \le\frac{4(\ell_{\mathcal I}+1/2)}{c^2d}.
 \end{aligned}
\end{equation}
Thus the marginal laws determine the expected occupation time. For sufficiently small fixed $c,\eta>0$, Proposition~\ref{prop:pathHit} gives a single sequence of target distributions for which $|S_{P,c,\eta}|\asymp d^{-1/2}$ and $\E_PT_{c,d}\asymp d^{-1}$ on the fixed interval $\mathcal I$. Despite this short occupation time, each exact process hits the threshold somewhere in $\mathcal I$ with probability tending to one.

\noindent\textbf{Derivation of the evolution identity.}
Stochastic localization \citep{eldan2013thin} tracks the posterior as the signal-to-noise ratio increases. Rescaling the observation connects this process to denoising diffusion \citep{montanari2023sampling}.
For bounded $Y$, consider $sY+B_s$ as in \citet[Eq.~(5)]{benton2024nearly}, where $B$ is a standard Brownian motion independent of $Y$. At each fixed $s=\sigma^{-2}>0$, take $Z=B_s/\sqrt s$. Then $X_\sigma=(sY+B_s)/s$, so both observations yield the same posterior. Since $Y=X_\sigma-\sigma Z$, we have
$A_s=\Cov(Y\mid sY+B_s)=\Cov(Y\mid X_\sigma)=\sigma^2\Sigma_\sigma(X_\sigma)$.
By the covariance identity of \citet{eldan2020taming} (see \citealp[Proposition~2]{benton2024nearly}),
\[
 \frac{\dd}{\dd s}\E A_s=-\E A_s^2.
\]

Taking traces gives the vector Gaussian MMSE derivative identity \citep{payaro2009hessian}. We use the total signal MMSE $\operatorname{mmse}_P(s)=\E\tr A_s$, which is $d$ times the per-coordinate MMSE in \citet{reeves2021phase}. Thus
\[
 \operatorname{mmse}_P(s)=s^{-1}V_{P,1}(s^{-1/2}),\qquad
 \operatorname{mmse}_P'(s)=-\E\norm{A_s}_F^2=-s^{-2}V_{P,2}(s^{-1/2}).
\]
Differentiating the first equality and using $\dd s/\dd\log\sigma=-2s$ gives~\eqref{eq:covEvolution}. The second equality also follows by summing the entries of the mutual information Hessian in \citet{nguyen2024derivatives} at equal coordinate SNRs. This sum is the second derivative along the common SNR direction, hence $\operatorname{mmse}_P'(s)/2$ by the I--MMSE identity \citep{guo2005mutual}.

For an arbitrary input law, we pass to the limit in the integrated identity before differentiating. Let $P_n$ be the law of $Y_n=Y\ind_{\{\norm Y\le n\}}$ and apply~\eqref{eq:covScaleIntegral} to $P_n$. 

Whenever $(\sigma_n,x_n)\to(\sigma,x)$ with $\sigma>0$, the first two posterior moments of the noise under $P_n$ at $(\sigma_n,x_n)$ converge to those under $P$ at $(\sigma,x)$. Indeed, the Gaussian kernel times any polynomial of degree at most two in the standardized residual is uniformly bounded along this sequence, and the limiting denominator is positive. Dominated convergence thus applies to the posterior ratios. Taking $x_n=Y_n+\sigma_n Z$ gives almost sure convergence of the posterior covariances.

For every input law and scale, $\tr\Sigma_\sigma(X_\sigma)\le \E_P[\norm Z^2\mid X_\sigma]$. Positive semidefiniteness and conditional Jensen's inequality for the fourth power give
\[
 \E_P\norm{\Sigma_\sigma(X_\sigma)}_F^4
 \le \E_P\bigl[(\tr\Sigma_\sigma(X_\sigma))^4\bigr]
 \le \E\norm Z^8.
\]
The random variables defining $V_{P_n,2}$ and $V_{P_n,1}$ are therefore uniformly integrable. Both functions converge pointwise and are bounded uniformly in $n$ and $\sigma$ for fixed $d$. Dominated convergence gives the integral identity in~\eqref{eq:covScaleIntegral} for $P$ on every compact interval of positive noise levels. The same argument with $P$ fixed shows that $V_{P,2}$ and $V_{P,1}$ are continuous. Solving the identity for $V_{P,1}(\sigma_+)$ and differentiating with respect to $\log\sigma_+$ now gives~\eqref{eq:covEvolution}.

\subsubsection*{Applications to sampling error}
The evolution identity~\eqref{eq:covEvolution} and the integral bound~\eqref{eq:covScaleIntegral} hold for every Borel input law. For reverse diffusion, the identity relates the covariance moment to the squared Hessian norm in discretization bounds (Appendix~\ref{sec:ouHessian}). For inputs with finite second moment, the integral enters a bound on the discretization term in the terminal KL error of the stochastic innovations sampler. The integrand $V_{P,2}(\sigma)$ determines the quadratic term in the averaged one-step conditional KL error.

\noindent\textbf{Fisher information along the heat flow.}
For $t=\sigma^2>0$, write $\mathcal J_P(t)$ for the Fisher information $\E_P\norm{\nabla\log q_{\sqrt t}(X_{\sqrt t})}^2$.
Total variance and Tweedie's formula give \mbox{$V_{P,1}(\sqrt t)=d-t\mathcal J_P(t)$}.
Expanding the squared Frobenius norm of $\Sigma_{\sqrt t}(X_{\sqrt t})-I_d$ and using~\eqref{eq:covEvolution} with $\dd t/\dd\log\sigma=2t$ gives
\[
 t^2\E_P\norm{\nabla^2\log q_{\sqrt t}(X_{\sqrt t})}_F^2
 =V_{P,2}(\sqrt t)-2V_{P,1}(\sqrt t)+d
 =-t^2\mathcal J_P'(t).
\]
Thus the covariance identity recovers the classical Fisher information dissipation formula \citep{villani2000short} for every Borel input law at positive times. For reverse Ornstein--Uhlenbeck sampling, \citet{conforti2025kl} assume finite Fisher information of $P$ relative to the standard Gaussian. Under their assumption on the error in estimating the score function, the discretization term in their terminal KL bound for the exponential integrator is proportional to this relative information times the constant step size.

\noindent\textbf{Connection with denoising growth complexity.}
For bounded inputs, \citet[Eq.~(8)]{wang2026query} integrate $\E\norm{A_s}_F^2$ with respect to the SNR $s$ in the channel $\sqrt s\,Y+Z$. In~\eqref{eq:covScaleIntegral}, the identities $\Sigma_\sigma(X_\sigma)=sA_s$ and $\dd\log\sigma=-\dd s/(2s)$ give the corresponding integral with weight $s/2$
\[
 \int_{\sigma_-}^{\sigma_+} V_{P,2}(\sigma)\frac{\dd\sigma}{\sigma}
 =\frac12\int_{\sigma_+^{-2}}^{\sigma_-^{-2}}s\,\E\norm{A_s}_F^2\dd s.
\]

For inputs with finite second moments, substituting $-\operatorname{mmse}_P'(s)$ for $\E\norm{A_s}_F^2$ identifies the integral with the DGC in the precision parametrization of \citet[Eq.~(52c)]{wainwright2026denoising}.
At~noise~variance $t=1/s=\sigma^2$, the signal MMSE is $h_P(t)=\operatorname{mmse}_P(1/t)=tV_{P,1}(\sqrt t)$.
By~\eqref{eq:covEvolution}, $h_P'(t)=V_{P,2}(\sqrt t)$. Using $\dd t/t=2\dd\sigma/\sigma$ in \citet[Eqs.~(4a)--(4b)]{wainwright2026denoising} gives
\[
 \mathcal H_P(\sigma_-^2,\sigma_+^2)
 =\frac12\int_{\sigma_-^2}^{\sigma_+^2}h_P'(t)\,\frac{\dd t}{t}
 =\int_{\sigma_-}^{\sigma_+} V_{P,2}(\sigma)\frac{\dd\sigma}{\sigma}.
\]
With the lower limit fixed, the DGC density with respect to $\log\sigma$ is \mbox{$V_{P,2}(\sigma)=2\,\dd\mathcal H_P/\dd\log t$} \citep[Eq.~(9)]{wainwright2026denoising}. Under the same moment assumption, integration by parts with \mbox{$h_P(t)/t=V_{P,1}(\sqrt t)$} gives~\eqref{eq:covScaleIntegral}, as in \citet[Appendix~A.1]{wainwright2026denoising}.

On the variance grid $\sigma_+^2=t_0>\cdots>t_N=\sigma_-^2$, let $\varepsilon_j=t_j/t_{j+1}-1$ and $\varepsilon_{\max}=\max_{0\le j<N}\varepsilon_j$. For the stochastic innovations Euler scheme with exact score functions, additivity and~\eqref{eq:covScaleIntegral} bound the DGC term in the terminal KL estimate of \citet[Theorem~1]{wainwright2026denoising} by
\[
 \sum_{j=0}^{N-1}\varepsilon_j\mathcal H_P(t_{j+1},t_j)
 \le \varepsilon_{\max}\mathcal H_P(\sigma_-^2,\sigma_+^2)
 \le \varepsilon_{\max} d(\ell_{\mathcal I}+1/2).
\]
For $s_j=1/t_j$, each weight is the relative precision increment $\varepsilon_j=(s_{j+1}-s_j)/s_j$.

\noindent\textbf{One-step conditional KL error.}
For a fixed input law, \citet[Section~2.2.1]{wainwright2026denoising} shows that the ratio of the one-step KL error to its DGC upper bound tends to $1/2$ as the step size vanishes, provided $h_P'$ is continuous and positive at the initial noise variance. At fixed $d$ and precision $s=\sigma^{-2}>0$, we take the supremum over input laws before sending the relative step size to zero, then study how the leading coefficient grows with $d$.

Let $P$ have finite second moment. For the process $sY+B_s$ and a precision increment $\Delta=\varepsilon s>0$, let $\Gamma_P(s,\Delta)$ denote the KL divergence from the exact conditional transition law to its Euler approximation with the exact posterior mean, averaged over the exact marginal at $s$. By \citet[Eq.~(57b)]{wainwright2026denoising},
\[
 \Gamma_P(s,\Delta)
 =\frac12\int_s^{s+\Delta}\bigl(\operatorname{mmse}_P(s)-\operatorname{mmse}_P(u)\bigr)\dd u .
\]
Thus $2\Gamma_P(s,\Delta)$ is the contribution of this step to the discretization energy in \citet[Proposition~4.6]{aghapour2026entropy}. Writing the MMSE difference as an integral of $-\operatorname{mmse}_P'$ and reversing the order of integration gives the weight $s+\Delta-u$ at precision $u$. Using $-u^2\operatorname{mmse}_P'(u)=V_{P,2}(u^{-1/2})$ and setting $u=s(1+\varepsilon v)$, we obtain
\[
 \frac{\Gamma_P(s,\varepsilon s)}{\varepsilon^2}
 =\frac12\int_0^1\frac{1-v}{(1+\varepsilon v)^2}
 V_{P,2}\!\left(\frac{\sigma}{\sqrt{1+\varepsilon v}}\right)\dd v .
\]
For fixed $P$, continuity of $V_{P,2}$ gives the limit $V_{P,2}(\sigma)/4$ as $\varepsilon\downarrow0$.

Let $\mathcal P_2$ be the class of input laws on $\R^d$ with finite second moment. Rescaling $Y$ by $1/\sigma$ maps $\mathcal P_2$ onto itself, so $M_d=\sup_{P\in\mathcal P_2}V_{P,2}(\sigma)$ is independent of $\sigma$. For every $\varepsilon>0$, the integral above is at most $\tfrac12 M_d\int_0^1(1-v)\dd v=M_d/4$. Conversely, the lower limit of the supremum is at least $V_{P,2}(\sigma)/4$ for each $P\in\mathcal P_2$. Taking the supremum over these lower bounds gives
\[
 \lim_{\varepsilon\downarrow0}\sup_{P\in\mathcal P_2}
 \frac{\Gamma_P(s,\varepsilon s)}{\varepsilon^2}
 =\frac{M_d}{4}
 \asymp d^{3/2},
\]
where the last comparison follows from~\eqref{eq:dimCovMoment} since the matching construction in Appendix~\ref{sec:covLower} has finite second moment.

At any one scale, the worst-case coefficient of $\varepsilon^2$ in the averaged conditional KL error thus has order $d^{3/2}$. If we first integrate $V_{P,2}(\sigma)/4$ over a fixed nondegenerate interval in $\log\sigma$ and then maximize over $P\in\mathcal P_2$, the order drops to $d$ by~\eqref{eq:covScaleIntegral} and the Gaussian lower bound.

To match the conditional covariance of the exact increment, \citet[Remark~5, extended version]{reeves2025sampling} replace $\Delta I_d$ by $\Delta I_d+\Delta^2 A_s$. The correction relative to $\Delta$ is $\varepsilon\Sigma_\sigma(X_\sigma)$, with expected squared Frobenius norm $\varepsilon^2 V_{P,2}(\sigma)$.

\noindent\textbf{Total variation between output marginals.}
\citet[Lemmas~2--3]{aghapour2026resolution} bound the total variation (TV) distance between the exact and Euler output marginals when both steps start from the exact marginal at $s$. For a target without added Gaussian smoothing, they control the second term in their TV bound, \mbox{$\Delta^2\E_P\tr[A_s^2(2I_d+\Delta A_s)^{-1}]$}, using the MMSE inequality
\[
 \operatorname{mmse}_P(s)-\operatorname{mmse}_P(s+h)
 \ge h\,\E_P\tr\!\left[A_s^2(I_d+h A_s)^{-1}\right].
\]
Set $h=\Delta/2$ and multiply the inequality by $\Delta$. Since the MMSE is nonincreasing, the second term in the TV bound is at most $\Delta[\operatorname{mmse}_P(s)-\operatorname{mmse}_P(s+\Delta)]$.

Fix $P\in\mathcal P_2$ and $s>0$, and set $\Delta=\varepsilon s$. After division of the second term in the TV bound by $\varepsilon^2$, each eigenvalue $\lambda$ of $A_s$ contributes $s^2\lambda^2/(2+\varepsilon s\lambda)$ inside the expectation. By monotone convergence and $sA_s=\Sigma_\sigma(X_\sigma)$,
\[
 \lim_{\varepsilon\downarrow0}
 \frac{\Delta^2}{\varepsilon^2}\E_P\tr\!\left[A_s^2(2I_d+\Delta A_s)^{-1}\right]
 =\frac{s^2}{2}\E_P\norm{A_s}_F^2
 =\frac12 V_{P,2}(\sigma).
\]
The coefficient of $\varepsilon^2$ is therefore $V_{P,2}(\sigma)/2$ in this term of the marginal TV upper bound and $V_{P,2}(\sigma)/4$ in the averaged conditional KL error.

\section{Regularity and Local Approximation Along Reverse Trajectories}\label{sec:path}

By~\eqref{eq:occupationUpper} in Section~\ref{sec:covAcross}, the expected time spent in regions where $\norm{J_\sigma(X_\sigma)}_{\op}\ge cd$ is $O_c(d^{-1})$ on a fixed interval in $\log\sigma$. A trajectory may nevertheless enter such a region with high probability. We therefore study the minimum of the normalized spatial radius $\rho_{\sigma,2}(X_\sigma)/\sigma$ along the path.

For bounded inputs, \citet[Appendix~H]{wang2026query} control the integrated Frobenius norm of the posterior covariance along a reference diffusion with high probability. For arbitrary target distributions, a bound on the maximum of a posterior exponential moment gives us simultaneous control of the radii along either exact reverse process. We first determine the optimal spatial radii as $d$ grows and then study joint extensions at high confidence for fixed $d$.

For the PF-ODE, the appropriate regularity estimate depends on how the step is chosen. For a prescribed Euler step, the covariance moment in Proposition~\ref{cor:dimCov} controls the root mean square acceleration and hence the leading local error (Section~\ref{sec:acceleration}). For steps chosen along the exact trajectory, the uniform bound on the joint extension in Theorem~\ref{thm:pathBound} gives simultaneous Euler and higher-order Taylor error bounds (Section~\ref{sec:pathErrors}).

\subsection{Reverse-Time SDE and Probability Flow ODE}
Let $\varphi_t$ denote the density of $N(0,tI_d)$ and let $*$ denote convolution. On the noise interval $\mathcal I=[\sigma_-,\sigma_+]$ of~\eqref{eq:covScaleIntegral}, write $t=\sigma^2$ for forward time and $t_\pm=\sigma_\pm^2$. Then $q_{\sqrt t}=P*\varphi_t$. Both exact reverse processes $(X_\sigma)_{\sigma\in\mathcal I}$ start from $X_{\sigma_+}\sim q_{\sigma_+}$ and run toward $\sigma_-$. They share the marginals $q_\sigma$ but couple them differently across scales, so we bound the maximum separately under each path law.

\noindent\textbf{Exact reverse-time SDE.}\enspace
Let $W_t=Y+B_t$ ($t\ge 0$), where $B$ is a standard $d$-dimensional Brownian motion independent of $Y\sim P$, and set $X_\sigma=W_{\sigma^2}$. Under the backward filtration $\mathcal F_t^\leftarrow=\sigma(W_v:t\le v\le t_+)$, the forward Markov property and Bayes' rule give the reverse transition law
\begin{equation}\label{eq:reverseKernel}
 \Prob(W_s\in\dd y\mid\mathcal F_t^\leftarrow)
 =\frac{q_{\sqrt s}(y)\varphi_{t-s}(W_t-y)}{q_{\sqrt{t}}(W_t)}\dd y,\qquad t_-\le s<t\le t_+.
\end{equation}
In reverse time, set $\bar W_v=W_{t_+-v}$ and $\bar{\mathcal F}_v=\mathcal F^\leftarrow_{t_+-v}$.
To identify the reverse SDE \citep{foellmer1985entropy,haussmann1986time}, write $p=q_{\sqrt{t_+-v}}$ for the density of $\bar W_v$. For $g\in C_c^\infty(\R^d)$ and $0\le u<v\le t_+-t_-$, differentiating~\eqref{eq:reverseKernel} in $v$ and using the heat equation gives
\[
 \frac{\dd}{\dd v}\E[g(\bar W_v)\mid\bar{\mathcal F}_u]
 =\E[(\mathcal L_v g)(\bar W_v)\mid\bar{\mathcal F}_u],
 \qquad \mathcal L_v g=\frac{\Delta(pg)-g\Delta p}{2p}
 =\tfrac12\Delta g+(\nabla\log p)^\top\nabla g .
\]
Integration by parts transfers the Laplacian from the heat kernel to $pg$. Compact support of $g$ and $t_->0$ ensure that $\mathcal L_r g$ is uniformly bounded. We integrate over $[u+\varepsilon,v]$ and let $\varepsilon\downarrow0$. Path continuity and dominated convergence yield the martingale problem for~$\mathcal L_v$.

Localizing the coordinate functions and their products to balls of increasing radius shows that
\[
 \overline B_v=\bar W_v-\bar W_0-\int_0^v\nabla\log q_{\sqrt{t_+-r}}(\bar W_r)\dd r
\]
is a continuous local martingale starting at zero with bracket $vI_d$. By L\'evy's characterization, $\overline B$ is Brownian motion in the reverse filtration. The reverse-time SDE is therefore
\[
 \dd\bar W_v=\nabla\log q_{\sqrt{t_+-v}}(\bar W_v)\dd v+\dd\overline B_v,
 \qquad \bar W_0\sim q_{\sqrt{t_+}}.
\]

\noindent\textbf{Exact probability flow ODE.}\enspace
With $\sigma\in\mathcal I$ as the independent variable, the PF-ODE reads
\begin{equation}\label{eq:truePF}
 \frac{\dd X_\sigma}{\dd\sigma}=\mc(\sigma,X_\sigma)=-\sigma\nabla\log q_\sigma(X_\sigma).
\end{equation}
For any Borel law $P$, choose $A<\infty$ such that $p_A=P(\norm Y\le A)>0$. Conditional Jensen's inequality and Bayes' formula give
\[
 e^{\norm{\mc(\sigma,x)}^2/2}
 \le \E_{\sigma,x}e^{\norm U^2/2}
 \le p_A^{-1}e^{(\norm x+A)^2/(2\sigma_-^2)}.
\]
Thus the smooth velocity field grows at most linearly in $\norm x$, uniformly on $\mathcal I$, and generates a global flow of diffeomorphisms on this interval. Since $\partial_\sigma q_\sigma=\sigma\Delta q_\sigma=-\nabla\cdot(q_\sigma\mc)$, Liouville's formula gives $X_\sigma\sim q_\sigma$ for every $\sigma\in\mathcal I$. The bounds below are independent of $A$ and $p_A$.

\subsection{A Maximal Inequality for Posterior Exponential Moments}\label{sec:pathMoments}
To control the analytic neighborhoods centered at $(\sigma,X_\sigma)$, fix $\lambda\in(0,1/2)$ and consider the posterior exponential moment
\[
 \Psi_\lambda(\sigma,x)=\E_{\sigma,x}\exp(\lambda\norm U^2).
\]
By the cancellation estimate in Appendix~\ref{sec:upper}, a zero anywhere in the box~\eqref{eq:box} forces $\Psi_\lambda(\sigma,X_\sigma)$ to be large. Bounding the maximum of this moment over the entire interval lets us control all centers on the path without choosing a sampling grid.

Set $\chi=1-2\lambda$. At a single noise level, \eqref{eq:posteriorAverage} gives $\E\Psi_\lambda(\sigma,X_\sigma)=\chi^{-d/2}$, so Markov's inequality bounds the probability of exceeding $u$ by $\chi^{-d/2}/u$. For either exact process, the same tail bound holds for the supremum over $\mathcal I$ up to a factor of $C_d(1+\ell_{\mathcal I})$.

\begin{lemma}[Trajectory maximal inequality for posterior exponential moments]\label{lem:pathMax}
For either the exact reverse-time SDE or the exact PF-ODE on $\mathcal I=[\sigma_-,\sigma_+]$, and every $u>0$,
\begin{equation}\label{eq:pathMax}
 \Prob_P\left\{\sup_{\sigma\in\mathcal I}\Psi_\lambda(\sigma,X_\sigma)\ge u\right\}
 \le \frac{C_d(1+\ell_{\mathcal I})}{u\,\chi^{d/2}}.
\end{equation}
For the PF-ODE we also have $\E\sup_{\sigma\in\mathcal I}\Psi_\lambda(\sigma,X_\sigma)\le (1+2d\ell_{\mathcal I})\chi^{-d/2}$.
\end{lemma}
\begin{proof}
\emph{Reverse SDE.} We seek a nonnegative martingale that dominates the posterior moment up to a constant on each dyadic interval of forward time. Combining the two Gaussian exponents in the posterior gives the density-ratio identity
\[
 \Psi_\lambda(\sqrt{t},x)=\chi^{-d/2}\frac{q_{\sqrt{t/\chi}}(x)}{q_{\sqrt{t}}(x)}.
\]
To keep the variance difference fixed at $h>0$, change the initial law of $W$ from $P$ to $P*\varphi_h$. For $t\in[t_-,t_+]$, the density of $W_t$ then changes from $q_{\sqrt t}$ to $q_{\sqrt{t+h}}$. By independence of Brownian increments, the conditional law of the subsequent path given $W_t$ is unchanged. On $\mathcal F_t^\leftarrow$, the Radon--Nikodym derivative of the new path law relative to the original law is
\[
 \Lambda_t^{(h)}=\frac{q_{\sqrt{t+h}}(W_t)}{q_{\sqrt t}(W_t)}.
\]
This density ratio is nonnegative and has expectation one. For $t_-\le s<t\le t_+$, the reverse kernel~\eqref{eq:reverseKernel} and the heat semigroup property give
\[
 \E\bigl[\Lambda_s^{(h)}\bigm|\mathcal F_t^\leftarrow\bigr]
 =\frac{\int q_{\sqrt{s+h}}(y)\varphi_{t-s}(W_t-y)\dd y}{q_{\sqrt{t}}(W_t)}
 =\Lambda_t^{(h)},
\]
so $v\mapsto \Lambda_{t_+-v}^{(h)}$ is a continuous nonnegative martingale in $\bar{\mathcal F}_v$.

 On each dyadic subinterval $[T,2T]\cap[t_-,t_+]$, set $h=2T(\chi^{-1}-1)$, so that $t/\chi\le t+h\le 2t/\chi$. The variance comparison gives $\varphi_{t/\chi}(y)\le[(t+h)\chi/t]^{d/2}\varphi_{t+h}(y)$ at every $y$. Convolving with $P$ therefore gives
$\Psi_\lambda(\sqrt t,W_t)\le 2^{d/2}\chi^{-d/2}\Lambda_t^{(h)}$.
Apply Doob's maximal inequality in reverse time on nested finite grids with dense union in $[T,2T]\cap[t_-,t_+]$. By path continuity the grid maxima increase to the supremum. Passing to the limit at thresholds $u'<u$ and then letting $u'\uparrow u$ bounds the probability that the supremum of $\Psi_\lambda$ on this interval is at least $u$ by $2^{d/2}\chi^{-d/2}/u$. Summing over at most $1+2\ell_{\mathcal I}/\log 2$ dyadic windows from $T=t_-$ to $t_+$ gives~\eqref{eq:pathMax}.

\emph{PF-ODE.} Here the path is differentiable. We bound the increase in the posterior moment by integrating the positive part of its derivative with respect to the log noise scale. Along a fixed solution, write $w=\log\sigma$, $\psi(w)=\Psi_\lambda(\sigma,X_\sigma)$ and $m=\mc(\sigma,X_\sigma)$. We differentiate the posterior integrals with respect to $w$ while holding the integration variable $y$ fixed. For $U=U_\sigma(y)=(X_\sigma-y)/\sigma$, equation~\eqref{eq:truePF} gives
$\dot U=\sigma^{-1}\dot X_\sigma-U=m-U$.

Thus the logarithmic derivative of the unnormalized posterior weight $e^{-\norm U^2/2}$ is $A=U^\top(U-m)$, and $f=e^{\lambda\norm U^2}$ satisfies $\dot f=-2\lambda fA$.

Since $m$ is bounded along the fixed trajectory on $\mathcal I$, the derivatives of both integrands are bounded in absolute value by a constant times $(1+\norm U^2)e^{-\chi\norm U^2/2}$. For fixed $\chi>0$ this bound is uniform in $y$ and $\sigma$, so dominated convergence justifies differentiation with respect to $w$ under both integrals.

Differentiating the numerator of $\psi$ and dividing by the normalizing constant yields
$\E_{\sigma,X_\sigma}(\dot f+fA)=\chi\E_{\sigma,X_\sigma}(fA)$.
The same calculation for the denominator gives the logarithmic derivative
$\E_{\sigma,X_\sigma}A=\E_{\sigma,X_\sigma}\norm{U-m}^2$.
The quotient rule therefore gives
\begin{equation}\label{eq:pathDerivative}
 \dot\psi=\chi\E_{\sigma,X_\sigma}(fA)-\psi\,\E_{\sigma,X_\sigma}\norm{U-m}^2.
\end{equation}
For $r=\norm U$, the functions $r$ and $r e^{\lambda r^2}$ are increasing, so their posterior covariance is nonnegative. Hence
\[
 \norm m\,\E_{\sigma,X_\sigma}(fr)
 \le \E_{\sigma,X_\sigma}r\,\E_{\sigma,X_\sigma}(fr)
 \le \E_{\sigma,X_\sigma}(fr^2).
\]
Dropping the nonpositive term in \eqref{eq:pathDerivative} and using $A\le r^2+r\norm m$ now gives $[\dot\psi]_+\le 2\chi\E_{\sigma,X_\sigma}(fr^2)$. Exact marginal preservation gives the following estimate at each scale.
\[
 \E\bigl([\dot\psi]_+\bigr)\le 2\chi\,\E[\norm Z^2 e^{\lambda\norm Z^2}]
 = 2d\chi^{-d/2}.
\]
Although sampling proceeds from the larger scale, we can integrate along the same solution in increasing $w$ because the flow is invertible. Thus
\[
 \sup_{\sigma\in\mathcal I}\Psi_\lambda(\sigma,X_\sigma)
 \le \Psi_\lambda(\sigma_-,X_{\sigma_-})
       +\int_{\log\sigma_-}^{\log\sigma_+}[\dot\psi(w)]_+\dd w .
\]
Taking expectations and applying Tonelli's theorem proves the asserted bound on the expected supremum. Markov's inequality gives \eqref{eq:pathMax}.
\end{proof}

\begin{corollary}[Posterior second moments of the noise along reverse trajectories]\label{cor:pathEnergy}
Fix $d\ge1$, a target distribution $P$ on $\R^d$ and $\delta\in(0,1)$. For either the exact reverse-time SDE or the exact PF-ODE started from $q_{\sigma_+}$, with probability at least $1-\delta$,
\[
 \sup_{\sigma\in\mathcal I}\norm{\mc(\sigma,X_\sigma)}^2
 \le \sup_{\sigma\in\mathcal I}\E_{\sigma,X_\sigma}\norm U^2
 \le C\left(d+\log\frac{1+\ell_{\mathcal I}}{\delta}\right)
\]
with an absolute constant $C$.
\end{corollary}
\begin{proof}
Take $\lambda=1/4$ in Lemma~\ref{lem:pathMax}. The dyadic estimate for the reverse SDE and the expected supremum bound for the PF-ODE give, respectively,
\[
 \Prob_P\left\{\sup_{\sigma\in\mathcal I}\Psi_{1/4}(\sigma,X_\sigma)\ge u\right\}
 \le \frac{B}{u},\qquad
 B=\begin{cases}
 2^d(1+2\ell_{\mathcal I}/\log 2) & \text{for the reverse SDE},\\
 2^{d/2}(1+2d\ell_{\mathcal I}) & \text{for the PF-ODE}.
 \end{cases}
\]
At every center, Jensen's inequality gives
$\norm{\mc(\sigma,x)}^2\le\E_{\sigma,x}\norm U^2\le4\log\Psi_{1/4}(\sigma,x)$.
Taking $u=B/\delta$ proves the claim since $\log B\le C d+\log(1+\ell_{\mathcal I})$ in both cases.
\end{proof}

Corollary~\ref{cor:pathEnergy} bounds the squared speed of the PF-ODE. It also controls the normalized Jacobian of the score function along either exact process, since $J_\sigma(x)=\Sigma_\sigma(x)-I_d$ and
$\norm{\Sigma_\sigma(x)}_{\op}\le\tr\Sigma_\sigma(x)\le\E_{\sigma,x}\norm U^2$.
Thus, on the same event and with an absolute constant $C$,
\[
 \sup_{\sigma\in\mathcal I}\sigma^2\norm{\nabla^2\log q_\sigma(X_\sigma)}_{\op}
 \le C\left(d+\log\frac{1+\ell_{\mathcal I}}{\delta}\right).
\]

\subsection{Large Jacobians and Optimal Spatial Radii Along a Trajectory}\label{sec:pathRadii}

At fixed confidence, the directional variance bounds in Section~\ref{sec:posteriorCov} yield a logarithmic gain in the Euclidean spatial radius at a prescribed scale. The gain disappears when we require a bound that holds along the entire trajectory uniformly over target distributions. The following codebook construction explains why.

For $p\in\{2,\infty\}$, let $R_p^{\rm path}=\inf_{\sigma\in\mathcal I}\rho_{\sigma,p}(X_\sigma)/\sigma$. By Lemma~\ref{lem:radius}, for $r>0$ we have $R_p^{\rm path}\le r$ exactly when $\Zs(X_\sigma+\sigma v)=0$ for some $\sigma\in\mathcal I$ and $\norm v_p\le r$. Compactness gives attainment whenever $R_p^{\rm path}$ is finite. The event is closed in the uniform topology on paths by joint continuity of the partition function. The same argument with a common $\sigma$ and two displacements applies to the event below.

\begin{proposition}[Transition width, occupation time and hitting probability]\label{prop:pathHit}
Fix $\mathcal I=[\sigma_-,\sigma_+]$ with $0<\sigma_-<\sigma_+<\infty$ and let $\sigma_c=\sqrt{\sigma_-\sigma_+}$. There are absolute constants $a_*,c_*,\eta_*,C>0$ and a sequence of finitely supported target distributions $P_d$ depending on $\mathcal I$ such that, for all sufficiently large $d$,
\[
 p_{P_d,c_*}(\sigma)\ge\frac{\eta_*}{\sqrt d}
 \qquad\text{whenever}\qquad
 \left|\log\frac{\sigma}{\sigma_c}\right|\le\frac{a_*}{\sqrt d}.
\]
For either exact process, fix $c\in(0,c_*]$ and $\eta\in(0,\eta_*]$. Then, for all sufficiently large $d$,
\begin{align*}
 |S_{P_d,c,\eta}| &\asymp_{\mathcal I,c,\eta}\sup_P |S_{P,c,\eta}|
 \asymp_{\mathcal I,c,\eta}d^{-1/2},\\
 \E_{P_d}T_{c,d} &\asymp_{\mathcal I,c}\sup_P \E_PT_{c,d}
 \asymp_{\mathcal I,c}d^{-1}.
\end{align*}
Under the same laws $P_d$, each process satisfies
\begin{equation}\label{eq:simultaneousHit}
 \Prob_{P_d}\left\{\exists\,\sigma\in\mathcal I:
 \ \norm{J_\sigma(X_\sigma)}_{\op}\ge c_*d,\quad
 \frac{\rho_{\sigma,2}(X_\sigma)}{\sigma}\le\frac C{\sqrt d},\quad
 \frac{\rho_{\sigma,\infty}(X_\sigma)}{\sigma}\le\frac C{d}
 \right\}\longrightarrow 1
\end{equation}
as $d\to\infty$.
\end{proposition}

\noindent\textbf{Proof idea.}
Let $W$ be uniform on our symmetric codebook and write $V_\tau=\tau W+Z$ for the normalized observation at amplitude $\tau$, with $Z$ independent standard Gaussian noise. The maximum posterior mass $A_\tau(V_\tau)$ satisfies $\E A_\tau(V_\tau)=\Prob\{B_d(Z)\le\tau\}$ for the decoding threshold in~\eqref{eq:mapThreshold}. We scale the codebook to center the transition at $\sigma_c$.

Consider the amplitude window of half-width $8/\sqrt d$ about $\E B_d(Z)$. By Gaussian concentration, $\E A_\tau(V_\tau)$ at the lower endpoint and $\E[1-A_\tau(V_\tau)]$ at the upper endpoint are each at most $2e^{-8}$. Markov's inequality at threshold $1/4$ thus gives $A_\tau(V_\tau)<1/4$ and $A_\tau(V_\tau)>3/4$ at the respective endpoints, each with probability at least $1-8e^{-8}$.

Since the codewords have equal norms, the posterior weights depend only on $G_\tau=\tau V_\tau$, so the two regions are fixed in these coordinates. By symmetry we can fix the transmitted codeword. The resulting Gaussian laws have bounded pairwise KL divergence, so both regions have probability bounded away from zero throughout the window.

The maximum posterior mass is $(\sqrt d/2)$-Lipschitz in $G_\tau$, so the regions are at least $1/\sqrt d$ apart. By Gaussian isoperimetry, the intervening region has probability at least $c/\sqrt d$. There, codeword separation forces a large Jacobian. Integration gives the occupation time lower bound (Appendix~\ref{sec:transitionWidth}).

For the hitting probability, we use a window of fixed width in $\log\sigma$ centered at $\log\sigma_c$. Its endpoint amplitudes stay a fixed positive distance from the mean decoding threshold, so the same concentration bound now decays exponentially in $d$. With probability tending to one, the maximum posterior mass is below $1/4$ at the larger noise level and above $3/4$ at the smaller one. Continuity along either exact trajectory gives a crossing of $1/2$.

At the crossing $(\sigma,x)$, let $u$ be the unit vector in the direction of a codeword with maximal posterior probability. The projection $u^\top Y/\sigma$ is bounded by $C\sqrt d$ in absolute value and has posterior variance of order $d$ by codeword separation. Its posterior moment generating function is \mbox{$\Zs(x+\sigma zu)/\Zs(x)$}. The Carath\'eodory estimate in Lemma~\ref{lem:varianceZero} gives a zero with $\abs z\lesssim d^{-1/2}$. Since $\norm{zu}_\infty=\norm{zu}/\sqrt d$, this zero gives both spatial bounds in~\eqref{eq:simultaneousHit}.

For each process, define the guaranteed radius along the path in units of $\sigma$ by
\[
 r^{\rm path}_{d,p}(\delta;\mathcal I)
 =\sup\bigl\{r>0:\sup_P\Prob_P\{R_p^{\rm path}\le r\}\le\delta\bigr\}.
\]

\begin{theorem}[Optimal spatial radii along exact trajectories]\label{thm:pathRadii}
Fix $0<\sigma_-<\sigma_+<\infty$. For either exact process, all sufficiently large $d$ and every $\delta\in(0,e^{-1}]$, with $L=\log(1/\delta)$,
\begin{equation}\label{eq:pathRadii}
 r^{\rm path}_{d,2}(\delta;\mathcal I)\asymp_{\mathcal I}\frac1{\sqrt{d+L}},
 \qquad
 r^{\rm path}_{d,\infty}(\delta;\mathcal I)\asymp_{\mathcal I}\frac1{\sqrt{d(d+L)}}.
\end{equation}
The comparison constants and the dimension threshold are independent of $\delta$.
\end{theorem}
\begin{proof}
For the lower bounds we use the exponential moment estimate in the proof of Corollary~\ref{cor:pathEnergy}. Put $D_{\mathcal I}=d+L+\log(1+\ell_{\mathcal I})$. With probability at least $1-\delta$, uniformly over the path,
$\log\Psi_{1/4}(\sigma,X_\sigma)\le C D_{\mathcal I}$.
At each such center $x=X_\sigma$, Jensen's inequality applied to the power $1/D_{\mathcal I}$ gives, for $S=\norm U/\sqrt{D_{\mathcal I}}$,
\[
 \E_{\sigma,x} e^{S^2/4}
 \le \Psi_{1/4}(\sigma,x)^{1/D_{\mathcal I}}\le e^C .
\]
For a complex vector $v$ with $\norm v\le c/\sqrt{D_{\mathcal I}}$, the partition function in~\eqref{eq:partition} satisfies
\[
 \frac{\Zs(x+\sigma v)}{\Zs(x)}
 =e^{v^\top x/\sigma}\E_{\sigma,x}e^{-v^\top U},
 \qquad
 \left|\E_{\sigma,x}e^{-v^\top U}-1\right|
 \le c\,\E_{\sigma,x}S e^{cS}\le C'c .
\]
The last step uses $s e^{s}\le C''e^{s^2/4}$ for $s\ge0$ and $c\le1$. Choosing $C'c<1$ excludes zeros on every such closed ball. Since $\norm v\le\sqrt d\,\norm v_\infty$ and $D_{\mathcal I}\asymp_{\mathcal I}d+L$, Lemma~\ref{lem:radius} gives both lower bounds.

For the upper bounds when $L\le d$, the codebook in Proposition~\ref{prop:pathHit} is independent of $\delta$. The probability in~\eqref{eq:simultaneousHit} exceeds $e^{-1}\ge\delta$ for all sufficiently large $d$, and $d+L\le2d$.

For $L>d$, failure at one prescribed scale suffices, so $r^{\rm path}_{d,p}(\delta;\mathcal I)\le r_{d,p}(\delta)$. Here $H=1$ in~\eqref{eq:dimRadii}, and the binary input in Appendix~\ref{sec:binaryInputs}, with spacing and prior odds chosen as functions of $L$, gives the matching upper bounds of Theorem~\ref{thm:dim}.
\end{proof}

When $\delta\le d^{-1/2}$, the single-scale and pathwise bounds already agree in order.

\subsection{The Probability of Failure Along a Trajectory}
We now fix $d$ and allow both space and noise scale to vary. The maximal inequality determines the exponential rate at which the worst-case failure probability decays as $L$ grows. For a trajectory $(X_\sigma)_{\sigma\in\mathcal I}$, the exceptional sets of Section~\ref{sec:failureEvents} give the events
\begin{align*}
 \mathcal A_L^0&=\{\exists\,\sigma\in\mathcal I:X_\sigma\in E_L^0(\sigma)\},\\
 \mathcal A_L&=\{\exists\,\sigma\in\mathcal I:X_\sigma\in E_L(\sigma)\},\\
 \mathcal A_L(C)&=\{\exists\,\sigma\in\mathcal I:X_\sigma\in E_L(\sigma;C)\}.
\end{align*}
Path evaluation is continuous on $\mathcal I\times C(\mathcal I,\R^d)$, and the three conditions on $(\sigma,x)$ are Borel by Appendix~\ref{sec:upper}. The measurable projection theorem \citep{elkaroui2013capacities} therefore gives measurability of these events under the completed path laws.

\begin{theorem}[Sharp exponential rate for failure of joint analyticity along reverse trajectories]\label{thm:pathJoint}
Fix $a,b\ge 0$ with $a+b>0$, and let $R_*,I$ be given by~\eqref{eq:criticalR}. For both the exact reverse-time SDE and the exact PF-ODE, and all sufficiently large $L$,
\begin{equation}\label{eq:pathJoint}
 p_L\ \le\ \sup_P\Prob_P(\mathcal A_L)\ \le\ \sup_P\Prob_P(\mathcal A_L^0)\ \le\ C_{d,a,b}(1+\ell_{\mathcal I})L^{d/2}e^{-IL},
\end{equation}
where $p_L$ is the single-scale failure probability of Theorem~\ref{thm:joint}. Whenever $\log(1+\ell_{\mathcal I})=o(L)$,
\[
 \lim_{L\to\infty}\frac{1}{L}\log\sup_P\Prob_P(\mathcal A_L)
 =\lim_{L\to\infty}\frac{1}{L}\log\sup_P\Prob_P(\mathcal A_L^0)=-I.
\]
\end{theorem}
\begin{proof}
The main step is to retain the exponent $I=R_*^2/2$ when passing from a zero to a large posterior moment. At any $(\sigma,x)$ where $K_L(\sigma,x)$ contains a zero of $q_\zeta(z)$, rescaling by $\sigma$ and applying Lemma~\ref{lem:cancel} in Appendix~\ref{sec:upper} gives $\E_{\sigma,x} g(Lh_{\rm rad}(u))\ge c_*>0$, where $u=U/\sqrt{L}$, $h_{\rm rad}(u)\le\norm{u}^2-R_*^2$, and $g(q)=\exp\{\min(q,q/4)\}$. 

Taking $\lambda=1/2-1/L$ keeps $\lambda LR_*^2$ within a constant of $IL$ and costs only a polynomial factor in Lemma~\ref{lem:pathMax} since $\chi=2/L$. We have $g(q)\le e^{\lambda q}$ for all $q\in\R$ when $L\ge 4$, and therefore
\[
 c_*\le e^{-\lambda L R_*^2}\Psi_\lambda(\sigma,x)=e^{-(IL-R_*^2)}\Psi_\lambda(\sigma,x).
\]
Thus $\mathcal A_L^0\subseteq\{\sup_{\sigma\in\mathcal I}\Psi_\lambda(\sigma,X_\sigma)\ge c_* e^{IL-R_*^2}\}$. Lemma~\ref{lem:pathMax} gives the upper bound in~\eqref{eq:pathJoint} with $\chi^{-d/2}=(L/2)^{d/2}$. For the lower bound, fix any $\sigma\in\mathcal I$. Since $X_\sigma\sim q_\sigma$, failure at this scale alone gives $\sup_P\Prob_P(\mathcal A_L)\ge p_L$. Theorem~\ref{thm:joint} now gives the limit $-I$ after taking logarithms and dividing by $L$.
\end{proof}

\begin{corollary}[Spatial radius of analyticity along a trajectory]\label{cor:pathSpace}
For all sufficiently small $r>0$, both reverse processes satisfy
\[
 c_d r^{(5-d)/2}e^{-\pi^2/(8r^2)}
 \ \le\ \sup_P\Prob_P\bigl\{R_2^{\rm path}\le r\bigr\}
 \ \le\ C_d(1+\ell_{\mathcal I})r^{-d}e^{-\pi^2/(8r^2)}.
\]
\end{corollary}
\begin{proof}
Set $\mathcal B=\mathcal B_2$, $a=0$, $b=1$, and $L=r^{-2}$ ($R_*=\pi/2$). By path continuity on compact $\mathcal I$ and joint continuity of $(\sigma,z)\mapsto q_\sigma(z)$, the infimum defining $R_2^{\rm path}$ is attained whenever finite. Thus $\{R_2^{\rm path}\le r\}=\mathcal A_L^0$. Theorem~\ref{thm:pathJoint} and Corollary~\ref{cor:spatial}(a) yield the upper and lower bounds.
\end{proof}

Theorem~\ref{thm:pathJoint} gives the exponential decay rate of the worst-case probability that joint analyticity fails somewhere along the path when $\log(1+\ell_{\mathcal I})=o(L)$. To bound the Taylor error, we also need a uniform bound on the extension at all centers along the path. As at a single scale, the strict margin against phase cancellation in Theorem~\ref{thm:bounded} is decisive. We state the result for a general failure probability $e^{-JL}$ to show how the required margin depends on confidence.
\begin{theorem}[Uniform modulus control along continuous trajectories]\label{thm:pathBound}
For every $0<J<I$, there exist constants $C_J,C'_J<\infty$ depending only on $d,a,b,J$ such that both reverse processes satisfy, for all sufficiently large $L$,
\begin{equation}\label{eq:pathBound}
 \sup_P\Prob_P\bigl(\mathcal A_L(C_J)\bigr)\le C'_J(1+\ell_{\mathcal I})e^{-JL}.
\end{equation}
Moreover, when $\log(1+\ell_{\mathcal I})=o(L)$, for any fixed $J>0$ there exists $C=C(d,a,b,J)<\infty$ with $\sup_P\Prob_P(\mathcal A_L(C))\le e^{-JL}$ for all large $L$ if and only if $J<I$ (equivalently, $\mathcal D_{\sqrt{2J}}(a,b)<\pi$).
\end{theorem}
\begin{proof}
Fix $\sqrt{2J}<R_0<R_*$ and $\lambda\in(J/R_0^2,1/2)$. Because $\mathcal D_{R_0}(a,b)<\pi$, the phase-rotation estimate in the proof of Theorem~\ref{thm:bounded} yields $\mathcal M_L(\sigma,x)\le C_J\sqrt{L}$ whenever the tail functional $T(\sigma,x)=\E_{\sigma,x}[(1+\norm{u})e^{C_0(1+\norm{u}^2)}\ind_{\{\norm{u}>R_0\}}]$ satisfies $T(\sigma,x)\le c_0$. For $\lambda L\ge C_0+1$ and $v\ge R_0$, $(1+v)e^{C_0(1+v^2)}\le C' e^{\lambda L(v^2-R_0^2)}$, whence $T(\sigma,x)\le C' e^{-\lambda LR_0^2}\Psi_\lambda(\sigma,x)$. Thus
\[
 \mathcal A_L(C_J)\subseteq\left\{\sup_{\sigma\in\mathcal I}\Psi_\lambda(\sigma,X_\sigma)>\frac{c_0}{C'}e^{\lambda LR_0^2}\right\},
\]
and Lemma~\ref{lem:pathMax} together with $\lambda R_0^2>J$ proves~\eqref{eq:pathBound} (taking $J'=(J+I)/2$ absorbs $C'_{J'}(1+\ell_{\mathcal I})$ when $\log(1+\ell_{\mathcal I})=o(L)$). Conversely, if $J\ge I$, applying the two-atom necessity construction of Theorem~\ref{thm:bounded} with $0<R_1<R_*$ at a single fixed scale $\sigma\in\mathcal I$ gives $e^{JL}\sup_P\Prob_P(\mathcal A_L(C))\ge c_C L^{-1/2}e^{L(J-R_1^2/2)}\to\infty$.
\end{proof}

Fix $0<J<I$. Let $T_{k,\sigma}$ be the Taylor polynomial of $\mc$ at $(\sigma,X_\sigma)$ of total degree $k$ in the active variables. Outside $\mathcal A_L(C_J)$, $\norm{\mc}\le C_J\sqrt L$ on every box. Applying the Cauchy estimate in the proof of Corollary~\ref{cor:taylor} gives, for all integers $k\ge0$ and all $\theta\in(0,1)$,
\[
 \sup_{\sigma\in\mathcal I}
 \ \sup_{(\zeta,z)\in K_L^\theta(\sigma,X_\sigma)}
 \norm{\mc(\zeta,z)-T_{k,\sigma}(\zeta,z)}
 \le C_J\sqrt L\,\frac{\theta^{k+1}}{1-\theta}.
\]
At $\theta=1/2$, a common degree $k$ gives error at most $C_J\sqrt L\,2^{-k}$ at every scale. The coefficients depend on the path.

\subsection{Sharp Bounds on PF-ODE Acceleration and Local Euler Error}\label{sec:acceleration}
We turn from high-probability bounds along the entire path to the root mean square local error of a prescribed Euler step. Since the step freezes the velocity at its initial value, the acceleration determines the leading error.

Write $\norm W_{L^2}=(\E_P\norm W^2)^{1/2}$ and let primes denote derivatives along~\eqref{eq:truePF}. Theorem~\ref{thm:acceleration} answers a question raised by \citet[Theorem~2 and Appendix~C.6]{brosse2026universal} concerning the optimal dimension dependence of the root mean square acceleration.

\Needspace{15\baselineskip}
\begin{theorem}[Root mean square acceleration of the PF-ODE]\label{thm:acceleration}
For $d\ge1$ and $\sigma>0$, let $C_{\rm acc}(d)=\sup_P\norm{\sigma X_\sigma''}_{L^2}$, where $P$ ranges over all Borel probability laws on $\R^d$. This supremum is independent of $\sigma$, and
\begin{equation}\label{eq:accOpt}
 C_{\rm acc}(d)\asymp d^{5/4}.
\end{equation}
More generally, for $\rho>0$ let $\widetilde X_\eta=X_{\eta^{1/\rho}}$. Then at $\eta=\sigma^\rho$,
\[
 \sup_P\left\|\frac{\mathrm d^2\widetilde X_\eta}{\mathrm d\eta^2}\right\|_{L^2}
 \asymp \frac{\sigma^{1-2\rho}}{\rho^2}
 \bigl(d^{5/4}+|1-\rho|\sqrt d\bigr).
\]
In both estimates the comparison constants are independent of $d,\sigma$ and $\rho$. Both lower bounds hold even when the supremum is restricted to inputs with finite second moment.
\end{theorem}

\begin{proof}
By~\eqref{eq:truePF}, the trajectory for the rescaled input $Y/\sigma$ is $t\mapsto X_{\sigma t}/\sigma$. Its second derivative at $t=1$ is $\sigma X_\sigma''$. Since rescaling is invertible, the supremum over target distributions is unchanged.

Write $m=\mc(\sigma,X_\sigma)$ and $\Sigma=\Sigma_\sigma(X_\sigma)$. We use the channel representation $X_\sigma=Y+\sigma Z$ only to evaluate the marginal at this scale. Put $V=Z-m$ and $S_c=\norm Z^2-d$. At fixed $x$, differentiating the residual $U=(x-Y)/\sigma$ and its posterior weight gives
\[
 \sigma\partial_\sigma\mc(\sigma,x)=-\mc(\sigma,x)+\Cov_{\sigma,x}(U,\norm U^2).
\]
Gaussian damping justifies differentiation for every target distribution.

At $x=X_\sigma$, the covariance term equals $Q=\E[VS_c\mid X_\sigma]$ because $\E[V\mid X_\sigma]=0$. With $\sigma D_x\mc(\sigma,X_\sigma)=I_d-\Sigma$ and $X_\sigma'=m$, the chain rule gives
\begin{equation}\label{eq:accSplit}
 \sigma X_\sigma''=(-m+Q)+(I_d-\Sigma)m=Q-\Sigma m.
\end{equation}
Centering the Gaussian energy as in Lemma~\ref{lem:cov} reduces its $L^4$ norm from order $d$ to order $\sqrt d$. Conditional Jensen and Cauchy--Schwarz then give
\[
 \norm Q_{L^2}^2\le \E[\norm V^2 S_c^2]
 \le (\E\norm V^4)^{1/2}(\E S_c^4)^{1/2}\lesssim d^2,
\]
since $\E\norm V^4\le16d(d+2)$ and $\E S_c^4=12d^2+48d$.

Expanding $Z=V+m$ gives $Q=\E[V\norm V^2\mid X_\sigma]+2\Sigma m$. Substitution into~\eqref{eq:accSplit} recovers the formula of \citet[Proposition~24]{brosse2026universal}.

Since $\norm Q_{L^2}\lesssim d$ uniformly over target distributions, we can prove~\eqref{eq:accOpt} for large $d$ by showing that $\sup_P\norm{\Sigma m}_{L^2}\asymp d^{5/4}$. For the upper bound, let $R=\E[\norm Z^2\mid X_\sigma]=\norm m^2+\tr\Sigma$. Separating the mean of $R$ from its fluctuation yields
\begin{align*}
 \E\norm{\Sigma m}^2
 &\le \E[R\norm\Sigma_F^2]\\
 &\le d\,\E\norm\Sigma_F^2+
       \bigl(\E(R-d)^2\bigr)^{1/2}\bigl(\E\norm\Sigma_F^4\bigr)^{1/2}
 \lesssim d^{5/2}.
\end{align*}
The first term uses Proposition~\ref{cor:dimCov}. For the second, we use $\norm\Sigma_F\le R$. Conditional Jensen's inequality gives $\E(R-d)^2\le2d$ and $\E R^4\le\E\norm Z^8\lesssim d^4$. This proves the upper bound.

For the lower bound at $\sigma=1$, it suffices to find an input for which $\norm{\Sigma m}\gtrsim d^{3/2}$ with probability at least $c/\sqrt d$. For large $d$, the input in Appendix~\ref{sec:accLower} has second moment at most $1.1d$. By~\eqref{eq:accEvent}, on an event of the required probability,
\[
 m^\top\Sigma m\ge c d^2,\qquad \norm m\le2\sqrt d .
\]
Hence $\norm{\Sigma m}\ge m^\top\Sigma m/\norm m\gtrsim d^{3/2}$ on this event. By~\eqref{eq:accSplit},
\[
 \norm{X_1''}_{L^2}\ge \norm{\Sigma m}_{L^2}-\norm Q_{L^2}
 \ge c''d^{3/2}d^{-1/4}-Cd\gtrsim d^{5/4}
\]
for all sufficiently large $d$. In the remaining dimensions take $P=N(0,I_d)$. Then $\mc(\sigma,x)=\sigma x/(1+\sigma^2)$ and $\norm{X_1''}_{L^2}=\sqrt d/(2\sqrt2)$, so a smaller absolute constant suffices.

For the power parametrization of \citet{brosse2026universal}, the chain rule gives
\[
 \frac{\mathrm d^2\widetilde X_\eta}{\mathrm d\eta^2}
 =\frac{\sigma^{1-2\rho}}{\rho^2}
 \bigl(\sigma X_\sigma''+(1-\rho)X_\sigma'\bigr).
\]
Conditional Jensen gives $\norm{X_\sigma'}_{L^2}\le\sqrt d$, so the upper bound follows from~\eqref{eq:accOpt}. For the lower bound, a point mass gives $X_\sigma''=0$ and $\norm{X_\sigma'}_{L^2}=\sqrt d$. Hence the supremum of $\norm{\sigma X_\sigma''+(1-\rho)X_\sigma'}_{L^2}$ is at least $|1-\rho|\sqrt d$. By the reverse triangle inequality it is also at least $C_{\rm acc}(d)-|1-\rho|\sqrt d$. The larger of these bounds is at least one third of $C_{\rm acc}(d)+|1-\rho|\sqrt d$. The same argument applies when both suprema are restricted to laws with finite second moment, since this class contains the point mass and the inputs used for the lower bound in~\eqref{eq:accOpt}.
\end{proof}

\noindent\textbf{Local Euler error at a prescribed step.}
We return to the noise scale $\sigma$ as the time variable. For $\sigma>0$ and $h\in(0,\sigma)$, put $\alpha=h/\sigma$ and $g_{\rm E}(\alpha)=\alpha+(1-\alpha)\log(1-\alpha)$. Taylor's formula along the exact flow gives
\begin{equation}\label{eq:eulerIntegral}
 E_{\sigma,h}:=X_{\sigma-h}-X_\sigma+h\mc(\sigma,X_\sigma)
 =\int_{\sigma-h}^{\sigma}(s-\sigma+h)X_s''\dd s .
\end{equation}
Minkowski's integral inequality and~\eqref{eq:accOpt} yield
\begin{equation}\label{eq:eulerRms}
 \sup_P\norm{E_{\sigma,h}}_{L^2}
 \le C_{\rm acc}(d)\int_{\sigma-h}^\sigma\frac{s-\sigma+h}{s}\dd s
 =C_{\rm acc}(d)\,\sigma g_{\rm E}(\alpha).
\end{equation}
For inputs with finite second moment, \citet[Lemma~3 and Appendix~C.5]{brosse2026universal} obtain the same function $g_{\rm E}$ with a dimension factor of order $d^{3/2}$. Equation~\eqref{eq:eulerRms} reduces this factor to order $d^{5/4}$ for arbitrary target distributions.

\noindent\textbf{Infinitesimal steps.}
The constant in~\eqref{eq:eulerRms} is optimal in the limit $h\downarrow0$ with $d$ and $\sigma>0$ fixed. More precisely,
\begin{equation}\label{eq:eulerSharp}
 \lim_{h\downarrow0}\frac{\sigma}{h^2}\sup_P\norm{E_{\sigma,h}}_{L^2}
 =\tfrac12 C_{\rm acc}(d).
\end{equation}
Indeed, $g_{\rm E}(\alpha)=\alpha^2/2+O(\alpha^3)$ gives the upper limit. For each fixed $P$, smoothness of the flow gives $E_{\sigma,h}/h^2\to X_\sigma''/2$ almost surely. Fatou's lemma bounds the lower limit in~\eqref{eq:eulerSharp} from below by $\norm{\sigma X_\sigma''}_{L^2}/2$ for every $P$. Taking the supremum now gives the reverse inequality.

\noindent\textbf{Fixed relative steps.}
When $\alpha=h/\sigma$ is held fixed as $d$ grows, the speed gives a tighter bound. Indeed, $E_{\sigma,h}=\int_{\sigma-h}^{\sigma}(X_\sigma'-X_s')\dd s$ and $\norm{X_s'}_{L^2}\le\sqrt d$ imply $\norm{E_{\sigma,h}}_{L^2}\le 2h\sqrt d$. Since $\log(1-\alpha)\le-\alpha$, we have $g_{\rm E}(\alpha)\le\alpha^2$. Thus for every $\alpha\in(0,1)$, equation~\eqref{eq:eulerRms} and the speed bound give
\[
 \sup_P\norm{E_{\sigma,\alpha\sigma}}_{L^2}
 \le \sigma\min\{C_{\rm acc}(d)\alpha^2,\,2\alpha\sqrt d\}.
\]
To see that the second bound has the correct dimension dependence at fixed $\alpha$, fix the starting scale $\sigma$ and take $P=N(0,\sigma^2 I_d)$. At noise level $s$ the velocity is $s x/(\sigma^2+s^2)$, so the exact trajectory is $X_s=\sqrt{\sigma^2+s^2}\,G$ with a single $G\sim N(0,I_d)$. It follows that
\[
 \norm{E_{\sigma,\alpha\sigma}}_{L^2}
 =\sigma\sqrt d\left(\sqrt{1+(1-\alpha)^2}-\sqrt2+\frac{\alpha}{\sqrt2}\right).
\]
Strict convexity of $t\mapsto\sqrt{1+t^2}$ makes the factor in parentheses positive. Thus, at fixed $\alpha\in(0,1)$,
\begin{equation}\label{eq:eulerFixed}
 \sup_P\norm{E_{\sigma,\alpha\sigma}}_{L^2}
 \asymp_\alpha \sigma\sqrt d ,
\end{equation}
where the comparison constants may depend on $\alpha$.

\subsection{Pathwise Derivative Bounds and Local Errors for the PF-ODE}\label{sec:pathErrors}
For adaptive step sizes, we use a single event that covers all admissible steps along the exact trajectory. For $I>1$, choose $C_1$ large enough for both conclusions of Theorem~\ref{thm:pathBound} at $J=1$. On a fixed interval, $\mathcal A_L(C_1)$ then has probability at most $e^{-L}$ for all large $L$. For a prescribed $\delta$, the next two corollaries use~\eqref{eq:pathBound} with $C'_1(1+\ell_{\mathcal I})e^{-L}\le\delta$ to control the same failure event.

At fixed $\sigma$, the subexponential Hessian bound of \citet[Lemma~C.7]{chen2023improved} gives $\norm{D_x\mc(\sigma,X_\sigma)}_{\op}=O(dL/\sigma)$ with probability at least $1-e^{-L}$ for $L\ge1$. The trace estimate in the proof of Corollary~\ref{cor:scoreLip} makes the dependence on $d$ and $L$ additive. Since $\sigma D_x\mc(\sigma,x)=I_d-\Sigma_\sigma(x)$, with the same confidence we have
\[
 \norm{D_x\mc(\sigma,X_\sigma)}_{\op}
 \le\frac{1+2d\log 2+4L}{\sigma}.
\]

Corollary~\ref{cor:pathEnergy} gives a corresponding bound along the entire path. To control the acceleration we also need $\partial_\sigma\mc$. Cauchy's estimates on the joint neighborhood in Theorem~\ref{thm:pathBound} control both derivatives simultaneously along the trajectory.

\begin{corollary}[Derivatives along a trajectory and local Euler error]\label{cor:trueEuler}
Take the spatial region in~\eqref{eq:box} to be a Euclidean ball and fix $a,b>0$ with $\mathcal D_{\sqrt{2}}(a,b)<\pi$. Use the constants $C_1,C_1^\prime$ and a sufficiently large cutoff $L_0>2a$ in Theorem~\ref{thm:pathBound} for $J=1$. For $\delta\in(0,1)$, set $L=\max\{L_0,\log(C'_1(1+\ell_{\mathcal I})/\delta)\}$. For every Borel law $P$, with probability at least $1-\delta$ along either exact process, the following bounds hold simultaneously for all $\sigma\in\mathcal I$.
\[
 \norm{D_x\mc(\sigma,X_\sigma)}_{\op}\le\frac{C_1 L}{b\sigma},\qquad
 \norm{\partial_\sigma\mc(\sigma,X_\sigma)}\le\frac{C_1 L^{3/2}}{a\sigma}.
\]
Set $C_{\rm E}=C_1/a+C_1^2/b$. Along the exact PF-ODE, $\norm{\frac{\dd}{\dd\sigma}\mc(\sigma,X_\sigma)}\le C_{\rm E}L^{3/2}/\sigma$. On the same event, for all $\sigma\in\mathcal I$ and $h\in(0,\sigma)$ with $\sigma-h\in\mathcal I$,
\begin{equation}\label{eq:trueEuler}
 \norm{X_{\sigma-h}-X_\sigma+h\mc(\sigma,X_\sigma)}
 \le C_{\rm E}L^{3/2}\left[h-(\sigma-h)\log\frac{\sigma}{\sigma-h}\right].
\end{equation}
\end{corollary}
\begin{proof}
On the event supplied by Theorem~\ref{thm:pathBound}, apply Cauchy's estimate along each spatial unit vector and in the scale direction, with radii $b\sigma/\sqrt L$ and $a\sigma/L$, respectively. Along~\eqref{eq:truePF}, the chain rule gives
\[
 \frac{\dd}{\dd\sigma}\mc(\sigma,X_\sigma)
 =\partial_\sigma\mc(\sigma,X_\sigma)
  +D_x\mc(\sigma,X_\sigma)\mc(\sigma,X_\sigma).
\]
The derivative bounds and $\norm{\mc(\sigma,X_\sigma)}\le C_1\sqrt L$ give the stated bound on the acceleration.

Applying the acceleration bound in the integral remainder~\eqref{eq:eulerIntegral} gives
\[
 \norm{E_{\sigma,h}}
 \le C_{\rm E}L^{3/2}\int_{\sigma-h}^{\sigma}\frac{s-\sigma+h}{s}\dd s .
\]
Evaluating the integral as in~\eqref{eq:eulerRms} gives~\eqref{eq:trueEuler}.
\end{proof}

For a relative step $h=\alpha\sigma$ with $\alpha\in(0,1)$ and $\sigma,(1-\alpha)\sigma\in\mathcal I$, we have
\[
 \frac{\norm{E_{\sigma,h}}}{\sigma}
 \le C_{\rm E}L^{3/2}g_{\rm E}(\alpha)\le C_{\rm E}L^{3/2}\alpha^2,
\]
where the last inequality uses $\log(1-\alpha)\le-\alpha$. The dependence on $\alpha$ is the same as in~\eqref{eq:eulerRms}. Here the bound holds simultaneously for all admissible steps, so the step size may depend on the current state.

\noindent\textbf{From the velocity field to the solution.}
For higher orders, we extend the trajectory itself to complex noise scales. As in Section~\ref{sec:jointRadii}, we limit the step by both the scale radius and the ratio of the spatial radius to the speed bound. Here $a\sigma/L$ and $(b\sigma/\sqrt L)/(C_1\sqrt L)$ are both of order $\sigma/L$ along the path. We shrink the disc further to make the Picard iteration a contraction.

\begin{corollary}[Holomorphic extension and local Taylor errors for the exact PF-ODE]\label{cor:flowTaylor}
Under the assumptions of Corollary~\ref{cor:trueEuler}, let
\[
 M=C_1\sqrt L,\qquad c_{\rm ODE}=\min\{a/2,b/(4C_1)\},\qquad
 R_\sigma=c_{\rm ODE}\sigma/L .
\]
On the same event $\mathcal A_L(C_1)^c$ of probability at least $1-\delta$ for the exact PF-ODE, the solution extends holomorphically to each disc $\abs{\zeta-\sigma}<R_\sigma$, $\sigma\in\mathcal I$, with $\norm{X'_\zeta}\le M$. Simultaneously for all such centers and all integers $p\ge1$,
\[
 \norm{X_\sigma^{(p)}}\le (p-1)!\,\frac{M}{R_\sigma^{p-1}} .
\]
For $0<h<R_\sigma$ with $\sigma-h\in\mathcal I$, put $\theta=h/R_\sigma$. Then
\begin{equation}\label{eq:flowTaylor}
 \left\|X_{\sigma-h}-\sum_{j=0}^p\frac{(-h)^j}{j!}X_\sigma^{(j)}\right\|
 \le \frac{M R_\sigma}{p+1}\,\frac{\theta^{p+1}}{1-\theta}.
\end{equation}
\end{corollary}
\begin{proof}
Fix a center $(\sigma,X_\sigma)$ on the stated event and write $r_x=b\sigma/\sqrt L$. The extension of $\mc$ is bounded by $M$ on the product of the scale disc of radius $a\sigma/L$ and the spatial ball of radius $r_x$. On the concentric ball of radius $r_x/2$, Cauchy's estimate along complex lines of radius $r_x/2$ gives $\norm{D_z\mc}_{\op}\le 2M/r_x$ uniformly over the scale disc. By convexity this is also a Lipschitz bound in the spatial variable.

Consider continuous maps $z$ on $\abs{\zeta-\sigma}\le R_\sigma$, holomorphic in the interior and satisfying $\sup_\zeta\norm{z(\zeta)-X_\sigma}\le r_x/2$. They form a complete space in the supremum norm by the uniform limit theorem. Integrating along straight segments, define
\[
 (\mathcal P z)(\zeta)=X_\sigma+\int_\sigma^\zeta \mc(w,z(w))\dd w .
\]
The integrand is holomorphic in the interior, and $M R_\sigma\le r_x/4$, so $\mathcal P$ maps the space into itself. Its Lipschitz constant is at most $2M R_\sigma/r_x\le1/2$. The fixed point solves the complex ODE and has derivative bounded by $M$.

Iteration from the constant map $X_\sigma$ preserves real values on the real diameter. By uniqueness in~\eqref{eq:truePF}, the fixed point agrees with the exact solution wherever the disc meets $\mathcal I$. If two discs with distinct centers overlap, their intersection contains a nondegenerate real interval between the centers, hence in $\mathcal I$. Both extensions agree there with the exact solution. The identity theorem then gives agreement throughout the convex intersection.

Applying Cauchy's estimate to $X'_\zeta$ on circles of radius $r<R_\sigma$ and letting $r\uparrow R_\sigma$ gives the derivative bound. The Taylor series tail is therefore bounded by
\[
 M R_\sigma\sum_{j=p+1}^\infty\frac{\theta^j}{j}
 \le \frac{M R_\sigma}{p+1}\,\frac{\theta^{p+1}}{1-\theta},
\]
which proves~\eqref{eq:flowTaylor}.
\end{proof}

For a relative step $\alpha=h/\sigma$, we have $\theta=L\alpha/c_{\rm ODE}$. If $\theta\le\theta_0<1$ for fixed $\theta_0$, taking $p=1$ in~\eqref{eq:flowTaylor} recovers the local Euler error bound $O(\sigma L^{3/2}\alpha^2)$ from~\eqref{eq:trueEuler}. Increasing $p$ then reduces the error bound geometrically, uniformly over these steps.

High-order samplers evaluate the score function at intermediate states to exploit the smoothness of the solution without computing its higher derivatives explicitly. For compactly supported inputs, \citet{huang2025convergence} analyze the total variation error of order-$p$ Runge--Kutta schemes at early stopping. They assume bounded space and time derivatives of the approximate score function through order $p+1$. Under the same support condition, \citet[Assumptions~3.2 and~3.5, Theorem~3.7]{huang2025fast} analyze discretization with the exact score function separately from the error due to its estimation. For fixed $p$, bounds on the higher derivatives of the exact score function yield an $O(H_{\max}^p)$ discretization term when the maximum time step $H_{\max}$ is sufficiently small. Gagliardo--Nirenberg interpolation controls the Jacobian error via the error in estimating the score function and bounds on the first two spatial derivatives of the estimated function.

\citet[Assumptions~2--3 and Theorem~1]{wei2026higher} combine Chebyshev interpolation with Gauss--Seidel iterations. Their total variation bound includes separate errors for the score function and its Jacobian at the Gauss--Seidel iterates. They average the squared errors over starting points drawn from the exact marginal at the beginning of each step.

For any target distribution, Corollary~\ref{cor:flowTaylor} controls all Taylor orders along the exact PF-ODE on a single event of probability at least $1-\delta$. For fixed $d$ and $\mathcal I$, the relative radius $R_\sigma/\sigma=c_{\rm ODE}/L$ is of order $1/\log(1/\delta)$ as $\delta\downarrow0$. On the same event, Theorem~\ref{thm:pathBound} bounds the modulus of $\mc$ uniformly on the joint neighborhoods of $(\sigma,X_\sigma)$ with scale radius $a\sigma/L$ and spatial radius $b\sigma/\sqrt L$. If an intermediate state of a high-order sampler lies within $\lambda b\sigma/\sqrt L$ of $X_\sigma$ at its evaluation scale $\sigma\in\mathcal I$ for fixed $\lambda\in(0,1)$, Cauchy's estimates with the remaining radii $a\sigma/L$ and $(1-\lambda)b\sigma/\sqrt L$ bound the mixed derivatives of the exact velocity field at that state.

\section{Conclusion and Discussion}\label{sec:discussion}
\noindent\textbf{Local Taylor approximation.}
For fixed $d$, $I>1$ and all large $L$, the Taylor error for $\mc$ on the box with both radii halved is at most $C\sqrt L\,2^{-k}$ with probability at least $1-e^{-L}$ (Corollary~\ref{cor:taylor}). Thus $k\ge\log_2(C\sqrt L/\varepsilon)$ suffices for accuracy $\varepsilon$. At fixed confidence, decreasing $\sigma$ shrinks the box without increasing this degree bound. The absolute error bound for the score function carries an extra factor of $1/\sigma$.

At $I=1$, near cancellation of the complex posterior weights precludes a uniform $O(\sqrt L)$ bound on the full box even when $p_L\le e^{-L}$. On any fixed contraction of the box, however, the Taylor error still decays geometrically in $k$ with probability at least $1-e^{-L}$. The key is to apply Cauchy's estimate on an intermediate box (Section~\ref{sec:modulus}).

When $I=1$ and $\gamma=0$, the bounds in Theorem~\ref{thm:joint} are insufficient to determine whether $p_L\le e^{-L}$ for all large $L$. For purely spatial perturbations, the leading constant in the tail probability is known only for $d=1$.

\smallskip
\noindent\textbf{Dimension and confidence.}
At a prescribed noise level and fixed confidence, the optimal Euclidean spatial and scale radii have orders $\sigma(\log d)/\sqrt d$ and $\sigma/\sqrt d$, respectively. Combining the spatial radius with the $O(\sqrt d)$ speed bound shows that $h/\sigma\le c(\log d)/d$ suffices to keep the exact PF-ODE trajectory within the Taylor neighborhood of a starting point in $\Omega$ for sufficiently small $c>0$ (Section~\ref{sec:jointRadii}).

The gain from controlling directional variances disappears at $\delta=d^{-1/2}$. In the matching construction, competition between an atom and a Gaussian component gives $\norm{J_1(X_1)}_{\op}\ge cd$ with probability at least $d^{-1/2}$ for some absolute $c>0$ (Section~\ref{sec:posteriorCov}). The Jacobian lower bound persists after Gaussian smoothing (Corollary~\ref{cor:scoreLip}).

\smallskip
\noindent\textbf{Posterior competition along trajectories.}
For the codebook laws $P_d$ of Proposition~\ref{prop:pathHit} and small fixed $c>0$, the probability that $\norm{J_\sigma(X_\sigma)}_{\op}\ge cd$ has order $d^{-1/2}$ throughout a deterministic window of width $\asymp d^{-1/2}$ in $\log\sigma$. This window alone accounts for order $d^{-1}$ in expected occupation time, matching the upper bound over $\mathcal I$.

Despite this short occupation time, each exact process encounters a large Jacobian and a small spatial radius at the same point with probability tending to one. At fixed confidence, the optimal lower bound on $\rho_{\sigma,2}(X_\sigma)/\sigma$ at a prescribed scale has order $(\log d)/\sqrt d$. For the pathwise minimum $\inf_{\sigma\in\mathcal I}\rho_{\sigma,2}(X_\sigma)/\sigma$, the corresponding bound drops to order $1/\sqrt d$. When $\delta\le d^{-1/2}$, the optimal lower bounds for both normalized Euclidean radii are of order $(d+\log(1/\delta))^{-1/2}$ (Theorems~\ref{thm:dim} and~\ref{thm:pathRadii}).

For fixed $d$ and $\mathcal I$, the worst-case probability that joint analyticity fails somewhere along either exact trajectory has the same exponential rate $I$ as at a single scale (Theorems~\ref{thm:joint} and~\ref{thm:pathJoint}). The sharp prefactor and its dependence on the reverse process, the geometry of the neighborhood and $\ell_{\mathcal I}$ remain to be determined. For scale perturbations along a path, alone or jointly with spatial perturbations, the optimal dependence of the radii on dimension and confidence is also unknown.

\smallskip
\noindent\textbf{Implications for discretization.}
A PF-ODE step changes both state and noise scale. Fix $d$ and $\mathcal I$. For $I>1$ and all large $L$, Theorem~\ref{thm:pathBound} guarantees the Taylor bound for $\mc$ on the smaller boxes with probability at least $1-e^{-L}$, even for centers chosen adaptively along the exact path. For a Euclidean spatial ball and $a,b>0$, the same event gives the Euler bound~\eqref{eq:trueEuler} for every $h>0$ with $\sigma,\sigma-h\in\mathcal I$. For $h\le\theta c_{\rm ODE}\sigma/L$ and fixed $\theta\in(0,1)$, the degree-$p$ Taylor approximation of the solution has local error $O(\sigma\theta^{p+1}/((p+1)\sqrt L))$ for $p\ge1$ by~\eqref{eq:flowTaylor}.

At a prescribed scale, rare observations can dominate the root mean square acceleration. In the example of Appendix~\ref{sec:accLower} at $\sigma=1$, with probability at least $c/\sqrt d$, the velocity has a projection of order $\sqrt d$ along the separation between the competing posterior components. On this event $\norm{\Sigma m}\ge c'd^{3/2}$. The resulting contribution of order $d^{5/4}$ in root mean square dominates the $O(d)$ remainder in~\eqref{eq:accSplit}.

As $h\downarrow0$ at fixed $d,\sigma$, the coefficient $X_\sigma''/2$ of $h^2$ in the Euler error has worst-case $L^2$ norm of order $d^{5/4}/\sigma$ by~\eqref{eq:eulerSharp}. Over a fixed relative step, $\norm{X_s'}_{L^2}\le\sqrt d$ limits the accumulated velocity difference to $2h\sqrt d$ in root mean square. The Gaussian input $N(0,\sigma^2 I_d)$ has initial root mean square acceleration only $\sqrt d/(2\sqrt2\,\sigma)$ yet attains the optimal order $\sigma\sqrt d$ for every fixed $h/\sigma\in(0,1)$ by~\eqref{eq:eulerFixed}.

For stochastic sampling, the covariance integral in~\eqref{eq:covScaleIntegral} controls both expected occupation time and a term in the discretization error bound. On the codebook window, $V_{P_d,2}(\sigma)\ge(c^2d^2/4)p_{P_d,c}(\sigma)\gtrsim d^{3/2}$, matching~\eqref{eq:dimCovMoment}. The one-step KL coefficient is therefore of order $d^{3/2}$ throughout the window. The window has width $\asymp d^{-1/2}$ in $\log\sigma$, so it contributes order $d$ to the integral. On a fixed interval, integrating for each target distribution before taking the supremum improves the bound by a factor of $\sqrt d$ compared with integrating the single-scale worst case.

\Needspace{2\baselineskip}
With exact score functions and $\E_P\norm Y^2<\infty$, the DGC term in the terminal KL bound is therefore $O(\varepsilon_{\max} d(\ell_{\mathcal I}+1/2))$ at maximum relative grid spacing $\varepsilon_{\max}$ (Section~\ref{sec:covAcross}). Under the grid condition of \citet{benton2024nearly} with parameter $\kappa$, the weighted Hessian term for the Ornstein--Uhlenbeck process is $O(\kappa d(\ell_{\mathcal I}+1/2))$ (Appendix~\ref{sec:ouHessian}).

\smallskip
\noindent\textbf{Error propagation with a learned score function.}
Suppose a high-order sampler and the exact PF-ODE start from the same draw from $q_{\sigma_+}$. A natural next step is to identify conditions on the learned score function and the step sizes under which all intermediate states remain within the corresponding analytic neighborhoods of the exact trajectory with high probability. A further goal is to use this control to derive a bound on the total variation distance between the output law and $q_{\sigma_-}$ that separates the error in estimating the score function from the discretization error.

\section*{Acknowledgments}
The authors used AI tools to assist with the literature review in
Section~\ref{sec:intro} and to check references throughout the manuscript.
For Sections~\ref{sec:model}--\ref{sec:path} and
Appendices~\ref{sec:upper}--\ref{sec:pathCode}, they used these tools to explore
and assess proof strategies, develop intermediate arguments, and check
individual proof steps. AI tools also assisted in preparing the code for
Figures~\ref{fig:roadmap}--\ref{fig:directions} and in drafting and
revising portions of the manuscript.

\clearpage
\appendix
\renewcommand{\theequation}{\Alph{section}.\arabic{equation}}
\section{Proof of the Joint Analyticity Upper Bound}\label{sec:upper}
The upper bound in Theorem~\ref{thm:joint} concerns the probability of a zero anywhere in the prescribed box. Section~\ref{sec:model} already gives an upper bound at the correct exponential rate by excluding cancellation on each residual ball of radius strictly below $R_*$. To recover the power of $L$, we need to work at $R_*$ itself. There the phases can span a half-circle, and we have to quantify how nearly the posterior weights balance at its endpoints.

\noindent\textbf{Measurability of the exceptional sets.}\enspace
We first verify joint measurability in $(\sigma,x)$ for the three sets in Section~\ref{sec:failureEvents}. The minimum of $\abs{q_\zeta(z)}$ over $K_L(\sigma,x)$ depends continuously on $(\sigma,x)$ by the compact parametrization in~\eqref{eq:box}. Its zero set is precisely the set of pairs with $x\in E_L^0(\sigma)$.

To account for possible removable singularities of $\mc$ when $b=0$, consider the Taylor expansion at $t=0$ of
\[
 t\longmapsto\mc\bigl(\sigma(1+t\omega/L),x+t\sigma\eta/\sqrt L\bigr).
\]
Let $b_j(\sigma,x)$ be the maximum norm of the coefficient of $t^j$ over the compact set of perturbations in~\eqref{eq:box}. Each coefficient depends continuously on the center and the perturbation, so $b_j$ is continuous. We claim that
\[
 x\notin E_L(\sigma)
 \quad\Longleftrightarrow\quad
 \limsup_{j\to\infty} b_j(\sigma,x)^{1/j}<1.
\]
Indeed, an extension to a neighborhood of the closed box is bounded on a slightly enlarged box. Cauchy's estimate on $\abs t=1+\epsilon$ for sufficiently small $\epsilon>0$ then gives $b_j\le C(1+\epsilon)^{-j}$. Conversely, if the limsup is less than one, choose $\epsilon>0$ so that $\sum_j b_j(1+\epsilon)^j<\infty$. The coefficients are homogeneous polynomials of degree $j$ in the perturbations. Their sum thus converges uniformly on the box enlarged by a factor $1+\epsilon$ and agrees locally with $\mc$, giving the required holomorphic extension in the active variables.

This criterion makes the set of pairs with $x\in E_L(\sigma)$ Borel. On its complement, $\mathcal M_L(\sigma,x)$ is the limit of the maximum norms of the Taylor partial sums on the original box. These maxima are continuous by compactness. Assigning $+\infty$ on failure therefore makes $\mathcal M_L$ Borel, as required for $E_L(\sigma;C)$.

\noindent\textbf{Notation for the probability bounds.}\enspace
For the remainder of this appendix and in Appendix~\ref{sec:lower}, we set $\sigma=1$ by scale invariance and write $R=R_*$ and $s=s_*$ as in~\eqref{eq:criticalR}. We denote the posterior $\mu_{1,x}$ by $\mu_x$ and use $\Prob_x$, $\E_x$ and $\Cov_x$ under this law. For the scaled residual $u=U/\sqrt L=(x-Y)/\sqrt L$, write $r=\norm u$. Its posterior mean and covariance are
\[
 \bar u(x)=\E_x u=\frac{\mc(1,x)}{\sqrt L},\qquad
 V(x)=\Cov_x(u)=\frac{\Sigma_1(x)}{L}.
\]

Our first estimate bounds the probability of reaching the critical radius. We then use the variation of $\bar u$ with $x$ to show that only a small fraction of the observations can sustain the required balance. This proves the bounds for polydiscs with $b>0$ and Euclidean balls with $0<b\le 2aR$ in Section~\ref{sec:meanVolume}. Two cases require more information. On the flat part of the Euclidean curve ($b>2aR$), several directions compete for the same prior mass (Section~\ref{sec:sharedMass}). For scale perturbations alone ($b=0$), the phase does not distinguish directions (Sections~\ref{sec:scaleSlice}--\ref{sec:pairIntegration}). Both arguments use the localization estimates of Section~\ref{sec:localMass}.

\subsection{Radial Tail and Directional Penalty}\label{sec:radial}
For a spatial polydisc ($\mathcal B=\mathcal B_\infty$, $b>0$), near-maximal phase oscillation requires the direction of $u$ to be close to one of the $2^d$ unit vectors pointing from the center of the cube to its vertices. To track both radial exceedance and angular deviation, define
\[
 \ell(u)=\begin{cases}
 \norm{u}_1/\sqrt{d},& \mathcal B=\mathcal B_\infty,\ b>0,\\
 r,& \text{otherwise},
 \end{cases}
 \qquad
 h_{\rm rad}(u)=r^2-R^2-\kappa\bigl(r-\ell(u)\bigr),
\]
where $\norm{u}_1=\sum_{i=1}^d\abs{u_i}$ and $\kappa>0$ is a sufficiently small fixed constant chosen below. The relevant transition occurs when $h_{\rm rad}$ is of order $L^{-1}$. Setting $q=Lh_{\rm rad}(u)$, define
\[
 g(q)=\exp\bigl\{\min(q,q/4)\bigr\},\qquad
 \widetilde g(q)=\exp\bigl\{\min(3q/4,3q/8)\bigr\},
\]
\[
 K(x)=\E_x g\bigl(Lh_{\rm rad}(u)\bigr),\qquad
 \widetilde K(x)=\E_x \widetilde g\bigl(Lh_{\rm rad}(u)\bigr).
\]
The two weights serve different purposes. Cancellation will force $K(x)$ to be bounded away from zero. The larger weight $\widetilde g$ allows us to transfer this bound to nearby observations, which need not themselves admit a zero. The next bound shows that this transfer costs no extra power of $L$.

\begin{lemma}[Average of posterior exponential weights]\label{lem:weight}
Let $\gamma_0=-1/2$ if $\mathcal B=\mathcal B_\infty$ and $b>0$, and $\gamma_0=d/2-1$ otherwise. Then
\begin{equation}\label{eq:average}
 \int_{\R^d}\bigl(K(x)+\widetilde K(x)\bigr)q_1(x)\dd x\le C L^{\gamma_0}e^{-IL}.
\end{equation}
\end{lemma}
\begin{proof}
Integrating the posterior law of $u$ against $q_1(x)\dd x$ gives $u\sim N(0,L^{-1}I_d)$. For either choice $g_0\in\{g,\widetilde g\}$, we have $g_0(q)e^{-q/2}\le e^{-\abs{q}/8}$. Combining this estimate with $\abs{r^2-R^2}\le\abs{h_{\rm rad}(u)}+\kappa(r-\ell(u))$ yields
\[
 g_0\bigl(Lh_{\rm rad}(u)\bigr)e^{-Lr^2/2}
 \le e^{-IL}\exp\bigl\{-cL\bigl(\abs{r^2-R^2}+\kappa(r-\ell(u))\bigr)\bigr\}.
\]
In polar coordinates, the radial integral $\int_0^\infty e^{-cL\abs{r^2-R^2}}r^{d-1}\dd r$ is $O(L^{-1})$, with an exponentially small contribution from outside $[R/2,2R]$. For $\mathcal B=\mathcal B_\infty$ and $b>0$, let $V_d=\{(\pm 1,\dots,\pm 1)^\top/\sqrt{d}\}$ be the vertices of the normalized real cube. Writing $u=r\vartheta$ with $\norm{\vartheta}=1$ gives $r-\ell(u)=\frac{r}{2}\min_{v\in V_d}\norm{\vartheta-v}^2$. For $r\in[R/2,2R]$, summing the Gaussian angular bounds over $v\in V_d$ gives a factor $O_d(L^{-(d-1)/2})$. In the other cases the angular integral is bounded by the surface area of the unit sphere. Combining these bounds with the factor $C_d L^{d/2}e^{-IL}$ gives~\eqref{eq:average}.
\end{proof}

\subsection{Posterior Concentration Near the Extreme Phases}
A lower bound on $K$ alone would give only the estimate of Lemma~\ref{lem:weight}. To improve it, we use the geometry of cancellation. On $r\le R$, a common rotation places the leading phases in $[-\pi/2,\pi/2]$. By~\eqref{eq:expansion}, the rotated weights can still have negative real parts of magnitude $O(L^{-1})$ there. When $K(x)$ is moderate, the negative contribution from $r>R$ is also small. Cancellation then forces the posterior to concentrate near the two extreme phases.

Fix an observation $x\in E_L^0(1)$ and pick parameters $(\omega,\eta)$ achieving $D_L=0$ in~\eqref{eq:jointD}. Taking complex conjugates if needed, we may assume $A=\operatorname{Im}\omega\in[0,a]$. Set $B=-\operatorname{Im}\eta$ and $\phi(u)=Ar^2+B^\top u$, so $\abs{B^\top u}\le b\ell(u)$. On $r\le R$, Lemma~\ref{lem:osc} applied to $(A,b)$ shows $\phi(u)\in[m_-,m_+]$, where
\[
 m_+=AR^2+bR,\qquad
 m_-=\min_{0\le t\le R}(At^2-bt),\qquad
 \delta_0=\pi-(m_+-m_-)\ge 0.
\]
Let $m_c=(m_++m_-)/2$, $G_+=m_+-\phi$, $G_-=\phi-m_-$, $n=B/\norm{B}$ (an arbitrary real unit vector if $B=0$), and let $s_A$ be the minimizer of $At^2-bt$ on $[0,R]$ ($s_A=0$ if non-unique).

\begin{lemma}[Posterior concentration forced by cancellation]\label{lem:cancel}
Whenever $x\in E_L^0(1)$, $K(x)\ge c_*>0$. Moreover, if $b>0$ and $K(x)\le C_0 e^j$ with $0\le j\le\epsilon L$ ($C_0$ fixed, $\epsilon>0$ sufficiently small), then with $\xi=(j+1)/L$ we have
\begin{equation}\label{eq:mom}
 \norm{\bar u(x)-\tfrac{R-s}{2}n}\le C\sqrt{\xi},\qquad
 \left\|V(x)-\tfrac{(R+s)^2}{4}nn^\top\right\|_{\op}\le C\sqrt{\xi}.
\end{equation}
\end{lemma}
\begin{proof}
When $b>0$, the reference values in~\eqref{eq:mom} are the mean and covariance of the uniform law on $\{Rn,-sn\}$. We first relate the phase gaps to distances from the extremizers for the chosen perturbation. For $r\le 2R$ and $b>0$, we claim that
\begin{equation}\label{eq:gaps}
 G_+\ge c\norm{u-Rn}^2-C [h_{\rm rad}(u)]_+,\qquad
 G_-\ge c\norm{u+s_A n}^2-C [h_{\rm rad}(u)]_+.
\end{equation}
On $[0,R]$, the radial parts $A(R^2-r^2)+b(R-r)$ and $Ar^2-br-m_-$ are bounded below by $(b/R)(R-r)^2$ and $c(r-s_A)^2$ uniformly in $A\in[0,a]$ (using quadratic curvature when $A\ge b/(4R)$, and $s_A=R$ with slope $\le -b/2$ when $A<b/(4R)$). Extending to $[R,2R]$ costs at most $C[r^2-R^2]_+$. The angular parts $br\mp B^\top u$ satisfy $br\mp B^\top u\ge b(r-\ell(u))$ and $br\mp B^\top u\ge\frac{b}{4r}\norm{u\mp rn}^2$ ($r>0$). Splitting the angular part equally and choosing $\kappa>0$ with $C\kappa\le b/2$ in $[r^2-R^2]_+\le [h_{\rm rad}(u)]_++\kappa(r-\ell(u))$ gives~\eqref{eq:gaps} (while $G_\pm\ge -a[h_{\rm rad}(u)]_+$ directly when $b=0$).

Write $J(u)=\operatorname{Re}\exp(F_L(u)-\ii m_c)$ and set $G=\min\{G_+,G_-\}$. Then $\pi/2-\abs{\phi-m_c}=\delta_0/2+G$. For $r\le 2R$, \eqref{eq:expansion} shows that $\operatorname{Re}F_L$ is bounded and the phase error is $O(L^{-1})$. We estimate $\cos(\phi-m_c)=\sin(\delta_0/2+G)$ separately for $G\ge 0$ and $G<0$, using $G\ge -C[h_{\rm rad}]_+$ in the latter case. This gives
\begin{equation}\label{eq:J}
 J(u)\ge c\bigl(\delta_0+[\min\{G_+,G_-\}]_+\bigr)-C\bigl([h_{\rm rad}(u)]_++L^{-1}\bigr).
\end{equation}

\emph{A lower bound on the tail weight.}
Since the minimum phase may be attained in the interior, we rotate the weights to leave a margin at the lower endpoint. The radial gap on $\{h_{\rm rad}\le -M/L\}$ supplies the margin at the upper endpoint. To prove $K(x)\ge c_*$, we use the following bounds for $r\le 2R$.
\[
 \delta_0+G_+\ge c[-h_{\rm rad}]_+-C[h_{\rm rad}]_+,
 \qquad G_-\ge -C[h_{\rm rad}]_+.
\]
The second bound was proved above. For $b>0$, choose $\kappa$ so that $\kappa(a+b/R)\le b$. Then
$G_+\ge (A+b/(R+r))(R^2-r^2)+b(r-\ell(u))$
implies $G_+\ge -(A+b/(R+r))h_{\rm rad}$.
The first bound follows since $b/(3R)\le A+b/(R+r)\le a+b/R$.
For $b=0$, we have $h_{\rm rad}=r^2-R^2$ and $G_+=-Ah_{\rm rad}$.
This suffices if $A\ge a/2$. If $A<a/2$, use $\delta_0=(a-A)R^2\ge\pi/2$ and $[-h_{\rm rad}]_+\le R^2$.

After rotation by $\psi=m_-+\pi/2-M_0/L$, the signed distances of the leading phase from the two endpoints of $[-\pi/2,\pi/2]$ are $G_-+M_0/L$ and $\delta_0+G_+-M_0/L$, respectively.
Choose $M_0$ to exceed the error constant in~\eqref{eq:expansion} on $r\le2R$ by at least one. On $\{h_{\rm rad}\le-M/L\}$ the second distance is at least $(cM-M_0)/L$. Choosing $M$ sufficiently large makes both distances exceed the phase error by at least $1/L$. Thus we obtain $\operatorname{Re}e^{F_L-\ii\psi}\ge c/L$ on this set. Elsewhere on $\{r\le 2R\}$, we have $\operatorname{Re}e^{F_L-\ii\psi}\ge -C([h_{\rm rad}]_++L^{-1})$.

Choose $\kappa>0$ small enough that $h_{\rm rad}(u)\ge cr^2$ for $r>2R$. Then $Cg(Lh_{\rm rad})$ bounds $1+L[h_{\rm rad}]_+$ on $\{Lh_{\rm rad}>-M\}$ and $Le^{C(1+r^2)}$ on $\{r>2R\}$. Combining the two regions gives $\operatorname{Re}e^{F_L-\ii\psi}\ge c/L-(C/L)g(Lh_{\rm rad})$. Taking posterior expectations and using $\E_x\operatorname{Re} e^{F_L-\ii\psi}=\operatorname{Re}(e^{-\ii\psi}D_L)=0$ gives $K(x)\ge c_*$.

\emph{Concentration near the extreme phases.} For any $b\ge0$, suppose $K(x)\le C_0 e^j$ with $0\le j\le\epsilon L$ and set $\xi=(j+1)/L$. Then $\Prob_x(h_{\rm rad}>t)\le\min(1,C_0 e^{j-Lt/4})$ ($t>0$), so $\E_x\bigl([h_{\rm rad}]_+\bigr)\le C\xi$, and posterior integrals over $\{r>2R\}$ of any polynomial times $e^{C(1+r^2)}$ are $O(e^{-cL}K(x))$, hence exponentially small for small $\epsilon$. Integrating~\eqref{eq:J} over $\{r\le 2R\}$ and using $\E_x J=0$ gives
\begin{equation}\label{eq:concentrated}
 \delta_0+\E_x\bigl([\min\{G_+,G_-\}]_+\ind_{\{r\le 2R\}}\bigr)\le C\xi.
\end{equation}
For the remainder of the proof assume $b>0$. Set $J_+=\{G_+\le G_-\}$ and $J_-=J_+^c$.
To replace $s_A$ by $s$ in~\eqref{eq:gaps}, observe that
\[
 \begin{aligned}
 \delta_0
 &=\bigl[\mathcal D_R(a,b)-a(R^2-s_A^2)-b(R+s_A)\bigr]
    +(a-A)(R^2-s_A^2)\\
 &\ge a(s_A-s)^2.
 \end{aligned}
\]
Indeed, the bracket equals $a(s_A-s)^2+(b-2as)(s-s_A)$, and the last product is nonnegative since $s$ maximizes the quadratic on $[0,R]$. Thus~\eqref{eq:concentrated} gives $\abs{s_A-s}^2\le C\xi$ for $a>0$, while $s_A=s=R$ for $a=0$.

Integrate the two bounds in~\eqref{eq:gaps} on $J_+$ and $J_-$, respectively, restricting to $r\le2R$. Using~\eqref{eq:concentrated}, the tail estimates above and the bound on $\abs{s_A-s}^2$, we obtain
\[
 \E_x\bigl[\norm{u-Rn}^2\ind_{J_+}+\norm{u+sn}^2\ind_{J_-}\bigr]\le C\xi.
\]
Hence $\E_x r\ge\min(R,s)-C\sqrt{\xi}>0$ for small $\epsilon$.
Combining $G_\pm\ge(b-\norm{B})r/2-C[h_{\rm rad}]_+$ with~\eqref{eq:concentrated} gives $(b-\norm{B})\E_x r\le C\xi$.
It follows that $\norm{\operatorname{Re}\eta}^2\le 2b(b-\norm{B})\le C\xi$.

\emph{Balance of the two masses.}
To deduce balance of the posterior masses from cancellation, we must also compare the moduli at the two extreme phases. We show that the real part of the exponent is close in posterior mean to a common value on both sets.

If $s<R$, then $R^2-s_A^2$ is bounded away from zero for small $\epsilon$. The inequality $(a-A)(R^2-s_A^2)\le\delta_0$ gives $\abs{\operatorname{Re}\omega}^2\le 2a(a-A)\le C\xi$. If $s=R$, the mean square estimate gives $\E_x\abs{r^2-R^2}\le C\sqrt{\xi}$. In both cases $c_L:=(\operatorname{Re}\omega)R^2$ satisfies $\E_x\abs{\operatorname{Re}F_L-c_L}\le C\sqrt{\xi}$, while $\E_x[\abs{\operatorname{Im}F_L-(m_c\pm\pi/2)}\ind_{J_\pm}]\le C\xi$. 

Indeed, on $J_\pm$ the leading phase differs from $m_c\pm\pi/2$ by $\mp(G_\pm+\delta_0/2)$, whose absolute expectation on that set is $O(\xi)$ by \eqref{eq:concentrated} and $G_\pm\ge-C[h_{\rm rad}]_+$. On $r\le2R$ the exponential is Lipschitz on the bounded range of the exponents. Using the tail bound elsewhere gives
\[
 0=e^{-c_L-\ii m_c}D_L
   =\ii\big(\Prob_x(J_+)-\Prob_x(J_-)\big)+O(\sqrt\xi).
\]
This yields $\abs{\Prob_x(J_\pm)-1/2}\le C\sqrt{\xi}$, and approximating $u$ by $Rn\ind_{J_+}-sn\ind_{J_-}$ gives~\eqref{eq:mom}.
\end{proof}

\subsection{Volume Bounds from the Posterior Mean}\label{sec:meanVolume}
We now turn the posterior restrictions into a bound on the volume of exceptional observations. A larger $K(x)$ weakens the concentration in~\eqref{eq:mom}, but makes the corresponding observations less likely by Lemma~\ref{lem:weight}. To keep both effects in the estimate, partition $E_L^0(1)$ into the following layers using Lemma~\ref{lem:cancel}.
\[
 \mathcal L_j=\{x\in E_L^0(1):c_*e^j\le K(x)<c_*e^{j+1}\},\qquad j=0,1,\ldots.
\]
The layers with $j>\epsilon L$ have total probability $O(e^{-\epsilon L}L^{\gamma_0}e^{-IL})$ by~\eqref{eq:average}. For $b>0$, slicing the remaining layers along a direction of rapid variation of the posterior mean gains a factor $L^{-1/2}$ over Lemma~\ref{lem:weight}.

To integrate the weight over the part of a cube occupied by a layer, we first extend the estimate from one point to the entire cube. Partition $\R^d$ into half-open cubes $Q$ of side $\ell_0/\sqrt L$ for small $\ell_0>0$. Fix $0\le j\le\epsilon L$ and write $\xi=(j+1)/L$ as in Lemma~\ref{lem:cancel}. For each cube meeting the layer, choose $x\in\mathcal L_j\cap Q$. For $y=x+t/\sqrt L\in Q$, Gaussian likelihood tilting shifts $u$ by $t/L$ with weight
\begin{equation}\label{eq:tilt}
 W_t(u)=\exp\bigl(-t^\top u-\norm{t}^2/(2L)\bigr),\qquad
 \frac{q_1(y)}{q_1(x)}=\E_x W_t(u).
\end{equation}
For each fixed $C$ and integer $m\ge0$ we have $\E_x[(1+r^m)e^{Cr}]\le C'$ by the tail estimate in the proof of Lemma~\ref{lem:cancel}. This estimate and Jensen's inequality bound $\E_xW_t$ above and away from zero on $\norm t\le\sqrt d\,\ell_0$ with $\ell_0\le1$. We also claim that
\begin{equation}\label{eq:spread}
 q_1(y)\widetilde K(y)\ge c\,q_1(x)K(x).
\end{equation}
Indeed, $\abs{Lh_{\rm rad}(u+t/L)-Lh_{\rm rad}(u)}\le C(1+r)$ and $\log \widetilde g$ is Lipschitz with constant at most one. The difference $\log \widetilde g(q)-\log g(q)\ge\abs q/8$ absorbs this change and $\log W_t$ up to a constant, since $h_{\rm rad}\ge cr^2$ for $r>2R$. Thus $W_t(u)\widetilde g(Lh_{\rm rad}(u+t/L))\ge c g(Lh_{\rm rad}(u))$. Averaging proves \eqref{eq:spread} throughout the cube. The tilt and weight comparisons also apply when $b=0$, since they use only the growth bounds on $h_{\rm rad}$ and the posterior tail estimate.

Assume now that $b>0$ and fix the direction $n$ supplied by \eqref{eq:mom} at the representative $x$. Differentiating the normalized tilt in~\eqref{eq:tilt} gives
\[
 D_t\bigl[\bar u(x+t/\sqrt L)\bigr]=L^{-1/2}(D_x\bar u)(y)=I_d/L-V(y).
\]
The shift $t/L$ contributes $I_d/L$. Differentiating a covariance entry in $t_i$ gives minus the corresponding centered third moment. The moment bound above justifies both differentiations. When $s<R$, the norm of the mean stays close to a nonzero value on the layer. When $s=R$, the posterior mean is close to zero. Since the gradient of $v\mapsto\norm v^2$ vanishes at the origin, we use the projection $n^\top\bar u(y)$ instead. The resulting function has a uniformly bounded Hessian in both cases.
\[
 f(t)=\begin{cases}
 \norm{\bar u(y)}^2,&s<R,\\
 n^\top\bar u(y),&s=R.
 \end{cases}
\]
By \eqref{eq:mom}, $\partial_n f(0)=-c_s+O(\sqrt\xi+L^{-1})$, where $c_s=(R-s)(R+s)^2/4$ for $s<R$ and $c_s=R^2$ for $s=R$. Choose $\epsilon$ small and $L$ large, then $\ell_0$ small, to ensure $\partial_n f\le-c_s/2$ throughout the cube. At other points of $\mathcal L_j\cap Q$ the direction in \eqref{eq:mom} may change. Nevertheless, $\norm{\bar u(y)}=(R-s)/2+O(\sqrt\xi)$ on this set, so in both cases $f$ varies by at most $O(\sqrt\xi)$.

Slicing parallel to $n$ bounds $|\mathcal L_j\cap Q|/|Q|$ by $C\sqrt\xi$. Combining the density comparison and \eqref{eq:spread} now gives
\[
 \int_{\mathcal L_j\cap Q}q_1(y)\dd y
 \le C\sqrt{(j+1)/L}\,e^{-j}\int_Q q_1(y)\widetilde K(y)\dd y .
\]
Summing first in $Q$ and then using $\sum_{j\ge0}\sqrt{j+1}\,e^{-j}<\infty$ in \eqref{eq:average} yields $p_L^0\le C L^{\gamma_0-1/2}e^{-IL}$. This proves the desired upper bound for polydiscs with $b>0$ and for Euclidean balls with $0<b\le2aR$.

\subsection{Localization and Covariance Integral Bounds}\label{sec:localMass}
It remains to treat the flat part of the curve for Euclidean balls ($b>2aR$) and the pure-scale case ($b=0$), where $h_{\rm rad}(u)=r^2-R^2$. In both cases we will integrate over observations near a fixed group of inputs. The large cubes below identify which inputs can contribute, while small cubes of side comparable to $L^{-1/2}$ let us compare posterior covariances at neighboring observations.

Set $D(x,y)=\norm{x-y}^2-LR^2$, $Q(x)=(2\pi)^{d/2}e^{IL}q_1(x)$, and $w_L=L^{1/8}$, so
\begin{equation}\label{eq:priorConversion}
 P(\dd y)=Q(x)e^{D(x,y)/2}\mu_x(\dd y).
\end{equation}
Retain the layers $\mathcal L_j$ with $0\le j\le(d+5)\log L$ and put $J_j=j+1$. The discarded layers have total probability $O(L^{-d/2-6}e^{-IL})$ by~\eqref{eq:average}. Partition $\R^d$ into half-open cubes $\mathcal Q$ of side $\sqrt L$ and let $\mathcal Q^*$ denote the concentric $(1+6R)$-dilation. For $x\in\mathcal Q$, the set of $y$ with $\norm{x-y}\le 2R\sqrt L$ lies in $\mathcal Q^*$. Thus $M_{\mathcal Q}=P(\mathcal Q^*)$ satisfies $\sum_{\mathcal Q} M_{\mathcal Q}\le C$ by bounded overlap. For $M_{\mathcal Q}>0$ write $V^{\mathcal Q}(x)$ for the covariance of $u$ under $\mu_x^{\mathcal Q}=\mu_x(\cdot\mid\mathcal Q^*)$.

\begin{lemma}[Localization and covariance bounds]\label{lem:localCov}
At every retained center $x\in\mathcal L_j\cap\mathcal Q$, with $D=D(x,Y)$,
\begin{equation}\label{eq:Dtail}
 \E_x\bigl([D]_+\bigr)\le C J_j,\qquad
 \E_x\bigl[(1+r^m)e^{C_1(1+r^2)}\ind_{\{D>\epsilon w_L\}}\bigr]=O(L^{-N})
\end{equation}
for fixed $\epsilon,C_1,N>0$ and $m\ge0$. In particular, $M_{\mathcal Q}>0$ and $\norm{V^{\mathcal Q}(x)-V(x)}_{\op}=O(L^{-N})$.
For every cube $\mathcal Q$ with $M_{\mathcal Q}>0$ and every unit vector $e$,
\begin{equation}\label{eq:lineVariance}
 \int_{\{t:x+te\in\mathcal Q\}}e^\top V^{\mathcal Q}(x+te)e\dd t\le C L^{-1/2},\qquad
 \int_{\mathcal Q}\tr V^{\mathcal Q}(x)\dd x\le C L^{d/2-1}.
\end{equation}
Subdivide $\mathcal Q$ into equal cubes of side comparable to $\ell_0/\sqrt L$. If a small cube contains a retained center $x$, every $x'$ in the same cube satisfies
\begin{equation}\label{eq:cellVariance}
 Q(x')\asymp Q(x),\qquad
 c V^{\mathcal Q}(x)\preceq V^{\mathcal Q}(x')\preceq C V^{\mathcal Q}(x),\qquad
 V(x')\succeq c' V^{\mathcal Q}(x').
\end{equation}
\end{lemma}
\begin{proof}
The bound $K(x)<c_*e^{j+1}$ gives $\Prob_x(D>t)\le\min(1,Ce^{j-t/4})$ for $t>0$. Integration yields the first bound in~\eqref{eq:Dtail}. On $D>\epsilon w_L$, the integrand is at most $Ce^{D/8}$ for large $L$, so its expectation on this set is at most $Ce^{j-\epsilon w_L/8}$. Outside $\mathcal Q^*$, $D>3LR^2$, and the resulting tail estimate for moments up to order two proves the covariance comparison.

To prove~\eqref{eq:lineVariance}, consider the projected conditional mean $t\mapsto\E_{x+te}^{\mathcal Q}[e^\top Y]$. Its derivative is $L e^\top V^{\mathcal Q}(x+te)e\ge0$, and its range has length at most $\operatorname{diam}\mathcal Q^*\le C\sqrt L$. Integrating along the line gives the first bound. Integrating over transverse coordinates and summing over coordinate directions gives the second.

To see \eqref{eq:cellVariance}, use \eqref{eq:tilt} at a retained center. The tilt has bounded expectation above and below by \eqref{eq:Dtail}. On $\mathcal Q^*$ the residual is bounded, so the two restricted posterior laws have density ratio bounded above and below. Taking the infimum over $m\in\R$ of the second moment of $e^\top u-m$ gives comparability of every directional variance, since the shift of $u$ is deterministic. The restricted set has posterior probability bounded below throughout the small cube. Conditioning on that set gives the last inequality.
\end{proof}

\subsection{Shared Prior Mass on the Flat Part of the Curve}\label{sec:sharedMass}
For a Euclidean ball with $b>2aR$, the volume estimate of Section~\ref{sec:meanVolume} gives the power $h-1$, where $h=(d-1)/2$. We need $h\theta_*-1$ with $\theta_*=1/2+aR/b<1$. To account for the prior mass shared by competing directions, we retain the signs of the radial deviations at the two ends of each diameter. The coefficients of these deviations determine the weights in a geometric mean of two local prior masses. Integrating the product of the two masses reduces the upper bound by a factor of $L^{h(1-\theta_*)}$.

Since $2bR=\pi$ and $s=R$, the extremal residuals are $\pm Rn$. The proof of Lemma~\ref{lem:cancel} gives $(b-\norm B)\E_x r\le C J_j/L$ and $\E_x r\ge c>0$ on each retained layer. Thus $Z_b=L(b-\norm B)\le C J_j$.

For $u=(x-y)/\sqrt L$, set $T_\pm=L\norm{u\mp Rn}^2$ and $T=\min(T_+,T_-)$. The coefficients $c_\pm=\frac{b}{2R}\pm A$ satisfy $c_\pm\ge\frac{b}{2R}-a>0$. With $m_c=AR^2$, expanding $G_\pm=bR\mp(\phi-m_c)$ gives
\begin{equation}\label{eq:signedGap}
 LG_\pm=-c_\pm D+\frac{b}{2R}T_\pm+Z_b(\pm n^\top u).
\end{equation}
Define the local prior masses $A_\pm(x,n)=\int_{\mathcal Q^*}e^{-\lambda T_\pm}P(\dd y)$. The next lemma converts posterior balance into a bound on the density $q_1$ in terms of these two masses. Its dependence on the posterior mean will allow us to sum over regions of different widths.

\begin{lemma}[Local prior masses and posterior balance]\label{lem:localBalance}
Suppose $b>2aR$ for the Euclidean ball. At a retained center $x\in\mathcal L_j\cap\mathcal Q$, choose any canceling perturbation with $\operatorname{Im}\omega=A\ge0$ as in Lemma~\ref{lem:cancel}. For sufficiently small fixed $\lambda>0$ and $\theta_A=1/2+AR/b$,
\begin{align*}
 \E_x(\abs D+T)&\le CJ_j,\qquad L\norm{\bar u(x)}^2\le C(1+Z_b+\E_x T),\\
 \log\frac{A_+^{\theta_A}A_-^{1-\theta_A}}{Q(x)}
 &\ge c(Z_b+\E_x T)-C .
\end{align*}
The constants are uniform in the center, the input law and the choice of perturbation.
\end{lemma}
\begin{proof}
Both identities in \eqref{eq:signedGap} hold for every $u$. Since $c_\pm$ are bounded below and the last term is at least $-Z_b r$, on $r\le 2R$ we have $[-D]_++T\le C(L[\min\{G_+,G_-\}]_++[D]_++Z_b)$. Equations~\eqref{eq:concentrated} and~\eqref{eq:Dtail} give $\E_x\abs D+\E_x T\le C J_j$.

\noindent\textbf{A signed radial estimate.}\enspace
Let $U_\pm$ be the intersections of $\{\abs D+T\le w_L\}$ with $\{n^\top u\ge0\}$ and $\{n^\top u<0\}$, respectively. Their posterior masses satisfy $p_\pm=1/2+O(\sqrt{J_j/L}+J_j/w_L)$ by Lemma~\ref{lem:cancel} and Markov's inequality. Indeed, any residual assigned to a different half-space by the split $J_\pm$ has squared distance at least $R^2$ from its assigned endpoint, so changing the split costs $O(J_j/L)$. 

Write $\E_\pm$ for the conditional averages. On $U_\pm$, $r^2=R^2+O(w_L/L)$ and $\abs{\operatorname{Re}F_L-c_L}=O(w_L/L+\sqrt{J_j/L})$. Expanding the cosine about the endpoint phase gives
\[
 L e^{-c_L}J(u)\ge -c_\pm D+cT+cZ_b-C.
\]
Indeed, $\pm n^\top u\ge R-\sqrt{w_L/L}$ on the respective sets. The $O(L^{-1})$ phase error costs a bounded amount after multiplication by $L$. The remaining errors from the real exponential and the sine are $O(w_L\sqrt{J_j/L}+w_L^2/L+w_L^3/L^2)=o(1)$ uniformly over the retained layers.

Outside $U_+\cup U_-$ with $D\le\epsilon w_L$, we have $[-D]_++T>(1-\epsilon)w_L$. Both identities in \eqref{eq:signedGap} give $LG_\pm\ge c(w_L+T)$ for small fixed $\epsilon$, because $Z_b=O(\log L)$ and $\min(c_+,c_-)>0$. Reducing $\epsilon$ again absorbs the $CL[h_{\rm rad}]_+$ term of \eqref{eq:J}, so $LJ(u)\ge c'(w_L+T)$. The integrals of $L|J(u)|$ and $T$ over $D>\epsilon w_L$ are negligible by \eqref{eq:Dtail}. Since $p_++p_-\ge1/2$, averaging over all three regions gives
\[
 0=\E_x[Le^{-c_L}J(u)]
 \ge -c_+p_+\E_+ D-c_-p_-\E_- D+c(Z_b+\E_x T)-C.
\]
Both $p_\pm\ge1/4$, so $\E_\pm(|D|+T)\le CJ_j$. We control the cost of replacing $p_\pm$ by $1/2$ before exponentiation. Uniformly for $j\le(d+5)\log L$,
\[
 \sum_{\pm}c_\pm |p_\pm-1/2|\,|\E_\pm D|
 \le C\left(J_j^{3/2}/\sqrt L+J_j^2/w_L\right)=o(1).
\]
Dividing by $(c_++c_-)/2$ gives the weight $\theta_A=c_+/(c_++c_-)$ on the positive half-space. Thus
\begin{equation}\label{eq:weightedRadial}
 \theta_A\E_+ D+(1-\theta_A)\E_- D\ge c(Z_b+\E_x T)-C,\qquad
 \theta_A=\frac{1}{2}+\frac{AR}{b}\in\Bigl[\frac{1}{2},\theta_*\Bigr].
\end{equation}
The gain in~\eqref{eq:weightedRadial} is expressed in terms of the perturbation and the distances to its extremal residuals. To use it for slicing in observation space, we relate it to $L\norm{\bar u(x)}^2$. Set $\varepsilon(u)=\operatorname{sgn}(n^\top u)$. For residuals with $r\le 2R$, the difference between $e^{F_L(u)-c_L-\ii m_c}$ and $\ii\varepsilon(u)$ is bounded by $C(\sqrt{T/L}+\sqrt{Z_b/L}+1/L)$ by comparison at the nearer endpoint. The tail is negligible by \eqref{eq:Dtail}. 

Cancellation and Cauchy--Schwarz give $L|\E_x\varepsilon(u)|^2\le C(1+Z_b+\E_x T)$. Since $\norm{u-R\varepsilon(u)n}^2=T/L$, Jensen's inequality yields $\norm{\bar u(x)-Rn\E_x\varepsilon(u)}^2\le \E_x T/L$. The desired bound $L\norm{\bar u(x)}^2\le C(1+Z_b+\E_x T)$ follows by the triangle inequality.

\noindent\textbf{Sharing the mass across directions.}\enspace
By~\eqref{eq:priorConversion} and Jensen's inequality on $U_\pm\subset\mathcal Q^*$, we have $A_\pm\ge Q(x)p_\pm\exp\{\E_\pm D/2-\lambda\E_\pm T\}$. Taking logarithms and using $\E_\pm T\le4\E_xT$ and \eqref{eq:weightedRadial}, we obtain
\begin{align*}
 \log\frac{A_+^{\theta_A}A_-^{1-\theta_A}}{Q(x)}
 &\ge \tfrac12[\theta_A\E_+ D+(1-\theta_A)\E_-D]-4\lambda\E_x T-\log 4\\
 &\ge c' Z_b+(c'-4\lambda)\E_x T-C .
\end{align*}
Taking $0<\lambda<\min(c'/8,1/2)$ proves the logarithmic bound.
\end{proof}

By~\eqref{eq:weightedRadial}, both $\theta_A$ and $1-\theta_A$ are at least $1-\theta_*$. Since $A_\pm\le M_{\mathcal Q}$,
\begin{equation}\label{eq:priorMass}
 A_+^{\theta_A}A_-^{1-\theta_A}
 =(A_+A_-)^{1-\theta_*}A_+^{\theta_A+\theta_*-1}A_-^{\theta_*-\theta_A}
 \le M_{\mathcal Q}^{2\theta_*-1}(A_+A_-)^{1-\theta_*}.
\end{equation}
The parallelogram identity gives $T_+(x,y)+T_-(x,y')\ge2\norm{x-(y+y')/2}^2$, eliminating the common direction from the bound
\[
 A_+ A_-\le B_{\mathcal Q}(x):=\iint_{(\mathcal Q^*)^2}
 e^{-2\lambda\norm{x-(y+y')/2}^2}P(\dd y)P(\dd y').
\]
The original layers $\mathcal L_j$ controlled posterior tails. We now regroup the retained centers by the quantity that controls the width of a slice. Within $\mathcal Q$, let $E_k$ consist of all centers in the retained layers $\mathcal L_j$ with $\lfloor L\norm{\bar u(x)}^2\rfloor=k$. Lemma~\ref{lem:localBalance} gives $Q(x)\le C e^{-cL\norm{\bar u(x)}^2}A_+^{\theta_A}A_-^{1-\theta_A}$. For $x\in E_k$, combining this estimate with~\eqref{eq:priorMass} and the kernel bound yields
\[
 Q(x)\le C e^{-ck}M_{\mathcal Q}^{2\theta_*-1}B_{\mathcal Q}(x)^{1-\theta_*}.
\]
The next estimate accounts for both the unweighted volume of $E_k$ and its contribution against the Gaussian kernel in $B_{\mathcal Q}$.

\begin{lemma}[Slices of the balance region]\label{lem:balanceSlice}
Under the assumptions of Lemma~\ref{lem:localBalance}, fix a large cube $\mathcal Q$ and a nonnegative integer $k$. The small cubes meeting $E_k$ can be assigned coordinates $i$ with $V_{ii}^{\mathcal Q},V_{ii}\ge c$ throughout the assigned cube. Each line parallel to axis $i$ meets at most $C$ such cubes assigned to $i$ in $\mathcal Q$. In each of them the slice of $E_k$ has length at most $C\sqrt{k+1}/L$. Consequently, for any $w\in\R^d$, $t>0$ and fixed $c'>0$,
\[
 \abs{E_k\cap B(w,t)}\le C\frac{\sqrt{k+1}}{L}t^{d-1},\qquad
 \int_{E_k}e^{-c'\norm{x-w}^2}\dd x\le C_{c'}\frac{\sqrt{k+1}}{L}.
\]
\end{lemma}
\begin{proof}
In each small cube meeting $E_k$, fix a point of $E_k$ and use~\eqref{eq:mom} to assign the cube a coordinate $i$ with $V_{ii}\ge c$ there. By Lemma~\ref{lem:localCov}, $V_{ii}^{\mathcal Q},V_{ii}\ge c$ throughout the cube. In the original coordinates, the derivative formula in Appendix~\ref{sec:meanVolume} gives
$\partial_{x_i}\bar u_i=L^{-1/2}-\sqrt L V_{ii}\le-c'\sqrt L$.
Within the cube, each line parallel to axis $i$ cuts out a subset of $E_k$ of length at most $C\sqrt{k+1}/L$, since $|\bar u_i|\le\sqrt{(k+1)/L}$ on $E_k$. By~\eqref{eq:lineVariance}, the cubes assigned to $i$ on this line have total length $O(L^{-1/2})$. Each contributes its full side length of order $L^{-1/2}$, so the line meets only a bounded number of them.
For the first integral estimate, project the ball onto the transverse coordinates. For the second, integrate the transverse Gaussian over the whole orthogonal space. Summing over the coordinate choices gives the two bounds.
\end{proof}

Taking a ball containing $\mathcal Q$ of radius $C_d\sqrt L$ and applying the Gaussian bound of Lemma~\ref{lem:balanceSlice} at $w=(y+y')/2$ in the integral defining $B_{\mathcal Q}$ gives
\[
 |E_k|\le C\sqrt{k+1}\,L^{h-1},\qquad
 \int_{E_k}B_{\mathcal Q}(x)\dd x\le C M_{\mathcal Q}^2\frac{\sqrt{k+1}}{L}.
\]
Only the unweighted volume contributes the transverse factor $L^h$. Applying H\"older's inequality with weights $\theta_*$ and $1-\theta_*$ reduces this factor to $L^{h\theta_*}$, giving
\[
 \int_{E_k}Q(x)\dd x
 \le C e^{-ck}M_{\mathcal Q}^{2\theta_*-1}\abs{E_k}^{\theta_*}\left(\int_{E_k}B_{\mathcal Q}\dd x\right)^{1-\theta_*}
 \le C e^{-ck}\sqrt{k+1}\,M_{\mathcal Q}L^{h\theta_*-1}.
\]
The powers of $M_{\mathcal Q}$ sum to $(2\theta_*-1)+2(1-\theta_*)=1$. Since $\sum_{\mathcal Q}M_{\mathcal Q}\le C$ and $\sum_{k\ge0}e^{-ck}\sqrt{k+1}<\infty$, we obtain $p_L^0\le C L^{h\theta_*-1}e^{-IL}$.

\subsection{Cancellation Under Perturbations of the Noise Scale Alone}\label{sec:scaleSlice}
Scale perturbations depend only on the residual length, so we slice by the posterior second moment. A large gradient gives a factor $L^{-1/2}$ after summing over layers. For small mean residuals the gradient may vanish, leaving only $L^{-1/4}$ from the second derivative. In this case the outer residuals have large lengths but small mean. Sections~\ref{sec:outerPairs} and~\ref{sec:pairIntegration} exploit the separation of two independent outer draws to bound the mass of the remaining slices.

For $b=0$, $aR^2=\pi$ and $F_L(u)=\alpha r^2$, where $\alpha=\frac{L}{2}[1-(1+\omega/L)^{-2}]=\omega+O(L^{-1})$. Set $Z_a=L(a-A)$. On each retained layer, \eqref{eq:Dtail} gives $\E_x\bigl([h_{\rm rad}]_+\bigr)=\E_x\bigl([D]_+\bigr)/L\le CJ_j/L$ and negligible tails for $r>2R$. Integrating~\eqref{eq:J} as in~\eqref{eq:concentrated}, we use $\E_x J=0$ to obtain $\delta_0=(a-A)R^2\le CJ_j/L$. Thus $Z_a\le CJ_j$ and, for large $L$, $A\ge a/2$ uniformly. The smaller phase gap is $A\min(r^2,R^2-r^2)$ for $r\le R$, while $r^2-R^2=[D]_+/L$ for $r>R$. Hence~\eqref{eq:concentrated} and~\eqref{eq:Dtail} give
\begin{equation}\label{eq:scaleConcentration}
 Z_a+L\E_x\min\bigl(r^2,\abs{r^2-R^2}\bigr)\le C J_j.
\end{equation}
The posterior concentrates near $0$ and $\{r=R\}$. Set $F=\{r^2\ge R^2/2\}$ and $f(x)=\E_x r^2$.
Since $|\omega|\le a$ and $A=\operatorname{Im}\omega$, we have $|\operatorname{Re}\omega|^2\le a^2-A^2\le 2aZ_a/L$.
For $r\le 2R$, replacing $e^{\alpha r^2}$ by $1-2\ind_F$ gives a mean absolute phase error of $O(J_j/L)$ and an error in the real part of the exponent bounded by $4R^2|\operatorname{Re}\alpha|\le C\sqrt{(1+Z_a)/L}$. Cancellation, \eqref{eq:Dtail} and~\eqref{eq:scaleConcentration} give
\[
 |\mu_x(F)-1/2|+|f(x)-R^2/2|\le C\left(\sqrt{(1+Z_a)/L}+J_j/L\right).
\]
Consequently $k=\lfloor L(f(x)-R^2/2)^2\rfloor\le C(1+Z_a)$, since $J_j^2/L=o(1)$.

\noindent\textbf{Two ways to slice the second moment.}\enspace
For a fixed center $x$, define $f_x(t)=f(x+t/\sqrt L)$. For a unit vector $v$, put $u_v=v^\top u$. Differentiating the tilt in \eqref{eq:tilt} with respect to $t$ gives
\begin{align*}
 \partial_v f_x(0)&=-\Cov_x(r^2,u_v)+2\E_x u_v/L,\\
 \partial_v^2 f_x(0)&=\Cov_x(r^2,u_v^2)-2\E_x u_v\Cov_x(r^2,u_v)
                -4\Cov_x(u_v,u_v)/L+2/L^2 .
\end{align*}
By~\eqref{eq:scaleConcentration} and Cauchy--Schwarz,
\[
 \E_x[r\ind_{F^c}]\le C\sqrt{J_j/L},\qquad
 \E_x[\abs{r^2-R^2}\ind_F]\le C J_j/L.
\]
Together with these bounds, \eqref{eq:Dtail} yields $\E_x(r^2 u_v^l)=R^2\E_x u_v^l+O(\sqrt{J_j/L})$ for $l=1,2$. Substitution gives
\begin{equation}\label{eq:scaleDerivatives}
 \nabla f_x(0)=-\tfrac{R^2}{2}\bar u+O\bigl(\sqrt{J_j/L}\bigr),\qquad
 \partial_v^2 f_x(0)=\tfrac{R^2}{2}\bigl(\E_x u_v^2-2(\E_x u_v)^2\bigr)+O\bigl(\sqrt{J_j/L}\bigr).
\end{equation}
The posterior moment bound for $(1+r^5)e^{Cr}$ and the lower bound on the normalizer in \eqref{eq:tilt} give uniform bounds on the second and third derivatives of $f_x$ for bounded $t$.

Fix a small $c_0>0$. At a retained center $x$ with $\norm{\bar u}\ge c_0/J_j$, some coordinate of $\nabla f_x(0)$ has magnitude at least $c/J_j$ by \eqref{eq:scaleDerivatives}, since $J_j\sqrt{J_j/L}=o(1)$ uniformly.

For each $j$, partition the observation space into cubes of side $\ell_1/(J_j\sqrt L)$. In a cube containing such an $x$, the Hessian bound limits the change in this derivative to $C\ell_1/J_j$ in the $t$ coordinates. Choose $\ell_1$ small enough to retain the lower bound $c/(2J_j)$ in magnitude throughout the cube. It follows that on each line parallel to the chosen coordinate axis, the set where $|f_x(t)-R^2/2|\le C\sqrt{J_j/L}$ lies in an interval of length at most $CJ_j^{3/2}/\sqrt L$. Dividing by the side $\ell_1/J_j$ in the same coordinates and using \eqref{eq:spread} and \eqref{eq:average} bounds the total probability by
\[
 CL^{d/2-1}e^{-IL}\sum_{j\ge0}e^{-j}J_j^{5/2}L^{-1/2}
 \le C L^{(d-3)/2}e^{-IL}.
\]
Summing with the exponential weight avoids replacing $J_j$ by its maximum of order $\log L$.

For the remaining centers, $\norm{\bar u}<c_0/J_j$ and
$\sum_i(\E_x u_i^2-2\bar u_i^2)=f-2\norm{\bar u}^2\ge R^2/4$
when $c_0$ is small. By \eqref{eq:scaleDerivatives}, a coordinate second derivative of $f_x$ at zero is bounded below by a positive constant. The third derivative bound preserves half this lower bound for all $t$ with $x+t/\sqrt L$ in the small cube $C'$ containing $x$ (Section~\ref{sec:localMass}), provided $\ell_0$ is sufficiently small.
Within each $\mathcal Q$, let $E_k^{\mathrm{s}}$ consist of the centers from all retained layers $\mathcal L_j$ satisfying $\norm{\bar u(x)}<c_0/J_j$ and $\lfloor L(f(x)-R^2/2)^2\rfloor=k$. Then
\begin{equation}\label{eq:fraction}
 |E_k^{\mathrm{s}}\cap C'|\le C(k+1)^{1/4}L^{-1/4}|C'|.
\end{equation}
Indeed, on a line in the chosen direction, the restriction of $f_x$ has at most two monotone pieces. On each piece its change between two points is at least a constant times the square of their separation in $t$ coordinates by the second derivative bound. On the set of interest the change is at most $2\sqrt{(k+1)/L}$. Integrating over the other coordinates proves \eqref{eq:fraction}.

\subsection{Pairs of Residuals in the Outer Shell}\label{sec:outerPairs}
Fix $x\in E_k^{\mathrm{s}}$ and let $j$ be the index of the original layer $\mathcal L_j$ containing $x$. The second derivative estimate~\eqref{eq:fraction} gives only a factor $L^{-1/4}$. To improve the probability estimate, we use the fact that a small mean on the outer shell requires mass in more than one direction. Two independent draws from this shell provide a line along which we can integrate a directional variance. We first derive a bound on $Q(x)^2$ in terms of such pairs. Write $\mathcal S_x=\{y:|D(x,y)|\le w_L\}$ and $\nu_x=\mu_x(\cdot\mid\mathcal S_x)$. Since $\mathcal S_x\subset F$ and $\mu_x(F\setminus\mathcal S_x)\le CJ_j/w_L$,
\[
 \mu_x(\mathcal S_x)=1/2+o(1),\qquad
 \E_{\nu_x}|D|\le CJ_j,\qquad
 \norm{\E_{\nu_x}u}\le C\left(c_0/J_j+\sqrt{J_j/L}+J_j/w_L\right).
\]
The last estimate follows by subtracting the contributions on $F^c$ and $F\setminus\mathcal S_x$ from $\bar u$, using \eqref{eq:Dtail} beyond $2R$. The right side is $O(1/J_j)$ and less than $R/4$ for small $c_0$ and large $L$.

On the retained layers, \eqref{eq:scaleConcentration} gives $Z_a\le CJ_j=O(\log L)$. Since $\operatorname{Im}\alpha=a-Z_a/L+O(L^{-1})$, $r^2=R^2+D/L$ and $aR^2=\pi$, the phase gap on the shell satisfies
\[
 L(\pi-\operatorname{Im}(\alpha)r^2)=R^2 Z_a-aD+O(1+Z_a w_L/L).
\]
Expanding the sine about $\pi$ gives
\[
 L e^{-R^2\operatorname{Re}\alpha}\operatorname{Im} e^{\alpha r^2}
 = R^2 Z_a-aD+O(1).
\]
The sine remainder contributes $O((w_L+J_j)^3/L^2)$ and the real exponential factor contributes $O(w_L(w_L+J_j)/L)$. Both are $o(1)$ uniformly over the retained layers since $w_L=L^{1/8}$.

For $D<-w_L$ the phase lies between zero and $(a+C/L)(R^2-w_L/L)<\pi$, so the imaginary part is nonnegative. For $D>w_L$ its integral is negligible by \eqref{eq:Dtail}. The full imaginary part integrates to zero. Hence $\mu_x(\mathcal S_x)(R^2Z_a-a\E_{\nu_x}D)\le C$, giving
\begin{equation}\label{eq:farMargin}
 \E_{\nu_x}D\ge\frac{R^2}{a}Z_a-C\ge ck-C.
\end{equation}

\noindent\textbf{Weighting by squared distance.}\enspace
Draw $y,y'$ independently from $\nu_x$ and use primes for quantities associated with $y'$. Write $w=u-u'$ and $S=D+D'$. We weight pairs by their squared separation to control the reciprocal directional variance below. The cutoff excludes nearly coincident pairs so that the two shell constraints localize $x$ along the line through $y$ and $y'$. Define the probability measure
\[
 \dd\Pi_x=N_x^{-1}\norm w^2\ind_{\{\norm w\ge L^{-1/4}\}}\dd\nu_x^{\otimes 2},
 \qquad
 N_x=\E_{\nu_x^{\otimes2}}[\norm w^2\ind_{\{\norm w\ge L^{-1/4}\}}].
\]
The untruncated expectation is $2(\E_{\nu_x}r^2-\norm{\E_{\nu_x}u}^2)$, and truncation costs at most $L^{-1/2}$, so $N_x\asymp1$. For fixed $u$ on this shell, integrating the weight in the second variable gives
\[
 \norm u^2+\E_{\nu_x}r^2-2u^\top\E_{\nu_x}u+O(L^{-1/2})
 =2R^2+O(1/J_j).
\]
Averaging in $u$ gives the same estimate for $N_x$. Writing $\Pi_{x,1}$ for the first marginal of $\Pi_x$, we obtain by symmetry
\[
 |\E_{\Pi_x} S-2\E_{\nu_x}D|
 \le 2\left\|\frac{\dd\Pi_{x,1}}{\dd\nu_x}-1\right\|_\infty\E_{\nu_x}|D|
 \le (C/J_j)\,C'J_j=O(1).
\]
The threshold $c_0/J_j$ keeps this error bounded across layers. Thus~\eqref{eq:farMargin} gives \mbox{$\E_{\Pi_x} S\ge ck-C$} uniformly in $j$ before exponentiation.

\noindent\textbf{Directional variance.}\enspace
Let $e=(y-y')/\norm{y-y'}$, $V_0=V^{\mathcal Q}(x)$ and $v=e^\top V_0e$. For each fixed pair, Lemma~\ref{lem:localCov} controls the integral of $v$ along lines parallel to $e$. To bring $v$ into the pair integral, we will apply Cauchy--Schwarz to $e^{S/8}=v^{-1/2}(v^{1/2}e^{S/8})$.

We therefore need $\E_{\Pi_x}[v^{-1}]\lesssim_{d,a}1$, even when $V_0$ is singular. Indeed, $\nu_x\le C\mu_x^{\mathcal Q}$, and each null direction of $V_0$ has constant projection under the restricted posterior. Thus $w$ belongs almost surely to the range of $V_0$ and is nonzero under $\Pi_x$. For the Moore--Penrose inverse $V_0^\dagger$, Cauchy--Schwarz on that range gives $\norm w^4\le(w^\top V_0w)(w^\top V_0^\dagger w)$. Consequently
\begin{align*}
 \E_{\Pi_x}[v^{-1}]
 &=\frac{1}{N_x}\int_{\norm w\ge L^{-1/4}}\frac{\norm w^4}{w^\top V_0w}\dd\nu_x^{\otimes2}\\
 &\le C\E_{(\mu_x^{\mathcal Q})^{\otimes2}}[w^\top V_0^\dagger w]
 =2C\tr(V_0^\dagger V_0)\le 2Cd .
\end{align*}
Here the second moment matrix of the difference of two independent restricted draws is $2V_0$. The constant is independent of the smallest positive eigenvalue.

By Jensen's inequality, $\E_{\Pi_x} e^{S/8}\ge e^{ck-C}$. Discarding $S<-C_0$ costs at most $e^{-C_0/8}$, so a fixed sufficiently large $C_0$ suffices for every $k$. On the remaining set, $e^{S/4}\le e^{C_0/2}e^{S/2-\abs S/4}$. Thus Cauchy--Schwarz gives
\[
 ce^{ck}\le\big(\E_{\Pi_x}[e^{S/8}\ind_{\{S\ge -C_0\}}]\big)^2
 \le C\E_{\Pi_x}[v^{-1}]\E_{\Pi_x}[v e^{S/2-\abs{S}/4}].
\]
 On its support $\Pi_x\le C\mu_x^{\otimes 2}$ since the residuals are bounded there. Converting $\mu_x^{\otimes 2}$ to $P^{\otimes 2}$ via~\eqref{eq:priorConversion} cancels $e^{S/2}=e^{D/2}e^{D'/2}$, yielding $Q(x)^2\le C e^{-ck}W_{w_L}(x)$ on $E_k^{\mathrm{s}}$, where
\[
 W_{B_0}(x)=\iint_{(\mathcal Q^*)^2}\ind_{\{\abs{D},\abs{D'}\le B_0,\ \norm{y-y'}\ge L^{1/4}\}}\,v(x,y,y')e^{-\abs{S}/4}P(\dd y)P(\dd y').
\]
The integrand is defined to be zero on the diagonal. Here $v(x,y,y')$ is the directional variance of the restricted posterior at $x$ along the unit vector from $y'$ to $y$.

\subsection{Integration of the Pair Weight over Small Cubes}\label{sec:pairIntegration}
To retain the full volume gain in~\eqref{eq:fraction}, we extend the bound on $Q^2$ to each small cube $C'$ meeting $E_k^{\mathrm{s}}$ by doubling the shell width. Fix a representative $x\in E_k^{\mathrm{s}}\cap C'$. For any $x'\in C'$,
\[
 |D(x',y)-D(x,y)|\le 2\norm{x-y}\norm{x'-x}+\norm{x'-x}^2=O(1)
\]
on the original shell, where $\norm{x-y}=O(\sqrt L)$ and $\norm{x'-x}=O(L^{-1/2})$. The same holds for $y'$, so the exponential weight changes by a bounded factor and the separation cutoff is unchanged. The directional variance is comparable by~\eqref{eq:cellVariance}, even if the restricted covariance is singular. By~\eqref{eq:tilt}, $Q(x')/Q(x)=q_1(x')/q_1(x)\asymp1$. Hence the estimate at the representative gives, for every $x'\in C'$,
\[
 Q(x')^2\le C e^{-ck}W_{2w_L}(x').
\]
This argument requires the cancellation estimates only at the representative.

We next fix the input pair and integrate over observations. The two shell constraints restrict motion along the line joining the inputs, while the exponential weight restricts the transverse coordinates. For $y,y'$ with $\norm{y-y'}\ge L^{1/4}$, write $x=(y+y')/2+te+z$ with $z\perp e$. Then
$S=2t^2+2\norm{z}^2-A_0$, where $A_0=2LR^2-\norm{y-y'}^2/2$.
On the widened shell, subtracting the two squared distances gives $|D-D^\prime|=2|t|\,\norm{y-y^\prime}\le4w_L$. The separation of $y$ and $y'$ implies $\abs t\le 2w_L/L^{1/4}=2L^{-1/8}$. We may thus drop $2t^2$ in the exponential weight at a bounded cost. By \eqref{eq:lineVariance} the integral of $v$ along $e$ is $O(L^{-1/2})$. The transverse integral of $e^{-\abs{2\norm z^2-A_0}/4}$ is $O(L^{[d-3]_+/2})$. Indeed it is at most one in dimension $d=1$. For $d\ge2$, polar integration with $\xi=2\norm z^2$ gives weight $\xi^{(d-3)/2}$, integrable at zero and of order at most $L^{[d-3]_+/2}$ on $[1,4LR^2]$, with an exponentially small tail. Consequently
\[
 \int_{\mathcal Q}W_{2w_L}(x)\dd x\le C M_{\mathcal Q}^2 L^{-1/2+[d-3]_+/2}.
\]
Let $\mathcal A_k$ be the union of small cubes in $\mathcal Q$ meeting $E_k^{\mathrm{s}}$. At a representative, $\tr V=f-\norm{\bar u}^2\ge R^2/4$. The truncation error in $V^{\mathcal Q}$ is negligible and \eqref{eq:cellVariance} propagates this lower bound up to a constant, so \eqref{eq:lineVariance} gives $\abs{\mathcal A_k}\le C L^{d/2-1}$. Using the same density comparison on each cube, we obtain from~\eqref{eq:fraction} that
$\int_{E_k^{\mathrm{s}}\cap C'}Q\dd x\le C(k+1)^{1/4}L^{-1/4}\int_{C'}Q\dd x$.
Summing over the disjoint cubes and applying Cauchy--Schwarz on $\mathcal A_k$ gives, with a possibly smaller $c>0$,
\begin{align*}
 \int_{E_k^{\mathrm{s}}}Q\dd x
 &\le C e^{-ck}(k+1)^{1/4}L^{-1/4}\abs{\mathcal A_k}^{1/2}\left(\int_{\mathcal Q}W_{2w_L}\dd x\right)^{1/2}
 \\
 &\le C e^{-ck}(k+1)^{1/4}M_{\mathcal Q}L^{d/4-1+[d-3]_+/4}.
\end{align*}
The exponent of $L$ equals $-3/4$ for $d=1$ and $-1/2$ for $d=2$, and is smaller than $(d-3)/2$ for $d\ge3$. Summing over $k$ and $\mathcal Q$ and adding the first derivative bound from Section~\ref{sec:scaleSlice} completes the upper bound in Theorem~\ref{thm:joint}.

\section{Discrete-Prior Pole Constructions for the Joint Lower Bound}\label{sec:lower}
To match the upper bound, we need both a pole and enough real observations near it. We start with the two extremal residuals of Lemma~\ref{lem:osc}. In each chosen direction a pair of atoms realizes these residuals up to a small displacement. The main constraint is that all pairs share the atom at the origin. We choose the displacements to keep the prior mass at the origin bounded away from zero and still allow enough phase variation to place the poles strictly inside the box.
\subsection{Choice of Directions and Prior Weights}
Set $h=(d-1)/2$. For $\mathcal B=\mathcal B_\infty$ with $b>0$, take $N=1$, $h_0=0$, and $e_1=(1,\dots,1)^\top/\sqrt{d}$. In all other cases, choose a maximal $L^{-1/2}$-separated set $e_1,\dots,e_N$ on $\mathbb S^{d-1}$, so $h_0=h$, $N\asymp L^{h_0}$, and $\#\{i:k\le\sqrt{L}\norm{e_i-e_j}<k+1\}\le C_d(k+2)^d$ for each $j$. Fix a large constant $K_0>0$ and set
\[
 R_L=R+\frac{\alpha\log L+K_0}{L},\qquad
 s_L=s-\frac{\nu\log L}{L},
\]
with $\alpha=\nu=0$ when $s<R$. To choose the shifts when $s=R$, consider a central atom at $0$ and an outer atom at $\sqrt L(R_L+s_L)e_i$. At $x=\sqrt L R_L e_i$ the likelihood at the central atom divided by that at the outer atom is $\exp\{-L(R_L^2-s_L^2)/2\}$. Equal posterior weights for this pair require the prior mass of the outer atom relative to the central one to equal this ratio.

When $s=R$, we choose the ratio to be of order $L^{-h_0}$ so that the total prior mass of the $N$ outer atoms is comparable to that of the central atom. The coefficient of $\log L$ in $L(R_L^2-s_L^2)/2$ is $R(\alpha+\nu)$. We also cancel the coefficient of $(\log L)/L$ in the phase difference $a(R_L^2-s_L^2)+b(R_L+s_L)$, leaving $K_0$ to set the margin above $\pi$. These two requirements give
\[
 R(\alpha+\nu)=h_0,\qquad
 (2aR+b)\alpha+(2aR-b)\nu=0.
\]
Since $s=R$ implies $b\ge2aR$ and $b>0$, the solution is
\begin{equation}\label{eq:abshift}
 \alpha=\frac{h_0}{R}\,\frac{b-2aR}{2b},\qquad
 \nu=\frac{h_0}{R}\,\frac{b+2aR}{2b}.
\end{equation}
For either choice of shifts, set $\Delta_L=R_L+s_L$. Place atoms at $y_0=0$ and $y_i=\sqrt{L}\Delta_L e_i$ ($1\le i\le N$) with relative prior masses
\begin{equation}\label{eq:weights}
 \frac{P\{y_i\}}{P\{y_0\}}=\exp\bigl\{-L(R_L^2-s_L^2)/2\bigr\},\qquad 1\le i\le N.
\end{equation}
For $s<R$ the ratios are exponentially small. For $s=R$ we have $L(R_L^2-s_L^2)/2=h_0\log L+RK_0+o(1)$. Thus $P\{y_0\}\ge c>0$ in either case, and the phase difference satisfies
\begin{equation}\label{eq:margin}
 T_L:=a(R_L^2-s_L^2)+b\Delta_L=\pi+\frac{(2aR+b)K_0}{L}+O\bigl((\log L)^2/L^2\bigr).
\end{equation}

\subsection{Poles in the Interior and the Probability Lower Bound}\label{sec:balance}
At the reference point $\sqrt L R_L e_j$, the $j$th outer atom and the central atom have equal posterior mass. We now locate a nearby band on which the \emph{combined} posterior mass of the outer atoms nearly balances that of the central atom.

\begin{lemma}[Disjoint regions of posterior balance]\label{lem:directionBands}
For sufficiently large fixed $K_0$ and all large $L$, each direction $e_j$ determines a band of observations of volume at least $c/L$ and probability at least $c L^{-1}e^{-LR_L^2/2}$ under $q_1$. The bands are disjoint. For every observation in these bands, the noise predictor has a pole strictly inside the prescribed complex neighborhood.
\end{lemma}
\begin{proof}
Fix $1\le j\le N$ and parametrize observations by
\[
 x=(\sqrt L R_L+t/\sqrt L)e_j+w,\qquad w\perp e_j,\quad \norm w\le c_1<R/8,\quad |t|\le C_1.
\]
Write $k_i=\sqrt L\norm{e_i-e_j}$ and let $p_i(x)$ denote the posterior odds of $y_i$ relative to $y_0$. By \eqref{eq:weights},
\[
 \log p_i(x)=\Delta_L t-\tfrac12 \Delta_L(R_L+t/L)k_i^2+\Delta_L\sqrt L\,w^\top(e_i-e_j).
\]
The last term is at most $C k_i$ and the quadratic term is at most $-c k_i^2$ for large $L$. The packing count, summed over unit annuli, gives
\[
 e^{\Delta_L t}\le S(t,w):=\sum_{i=1}^N p_i(x)
 \le \sum_{i=1}^N(1+k_i^4)p_i(x)\le C e^{\Delta_L t}.
\]
The lower bound uses $i=j$. Differentiation gives
$\partial_t\log S=\Delta_L(1-\sum_i k_i^2 p_i/(2LS))=\Delta_L+O(L^{-1})$.
The comparison constants hold whenever $R_L+t/L$ and $\Delta_L$ stay in fixed positive neighborhoods of their limits. We can therefore fix $C_1$ large so that the solution of $S=1$ stays uniformly away from both endpoints.

The phase margin in~\eqref{eq:margin} has order $L^{-1}$. As we verify below, the squared modulus of the candidate zero depends on the imbalance through $(\log S)^2$. This suggests the band
\begin{equation}\label{eq:band}
 |\log S(t,w)|\le L^{-1/2}.
\end{equation}
For each $w$, the derivative bound above ensures that this band contains an interval in $t$ of length at least $cL^{-1/2}$. The Jacobian contributes another $L^{-1/2}$, giving volume at least $c/L$ also for $d=1$. Distinct reference points $\sqrt L R_L e_j$ are separated by at least $R_L$, so the bands are disjoint.

\noindent\textbf{A pole strictly inside the box.}\enspace
Along a complex line we compare all the outer contributions with a single exponential. The packing estimate controls the accumulated error even as the number of atoms grows. Take $\omega=\ii a\lambda$ and $\eta=-\ii b\lambda e_j$. For $u_i=(x-y_i)/\sqrt L$, divide the denominator in \eqref{eq:jointD} by the nonzero term from $y_0$. The resulting function is
\[
 B_L(\lambda)=1+\sum_{i=1}^N p_i(x)e^{F_L(u_i)-F_L(u_0)} .
\]
For $|\lambda|\le2$, \eqref{eq:expansion} still holds with an enlarged constant. We have
\begin{align*}
 e_j^\top(u_0-u_i)&=\Delta_L(1-k_i^2/(2L)),\\
 \norm{u_0}^2-\norm{u_i}^2
 &=2\Delta_L e_i^\top u_0-(\Delta_L)^2
 =R_L^2-s_L^2+O((1+k_i^2)/L),
\end{align*}
using $w^\top e_j=0$. It follows that $F_L(u_i)-F_L(u_0)=-\ii\lambda T_L+O((1+k_i^2)/L)$. The remainder is bounded even for the most distant directions since $k_i^2\le4L$. Thus $|e^v-1|\le e^{|v|}|v|$ and the weighted moment bound give
\[
 \sum_i p_i(x)\left|e^{F_L(u_i)-F_L(u_0)}-e^{-\ii\lambda T_L}\right|
 \le\frac{C}{L}\sum_i(1+k_i^2)p_i(x)\le C'/L.
\]
In particular, uniformly in the number of atoms,
\[
 B_L(\lambda)=1+S e^{-\ii\lambda T_L}+O(L^{-1}),\qquad|\lambda|\le2.
\]
The leading term has a simple zero at $\lambda_0=(\pi-\ii\log S)/T_L$. On $|\lambda-\lambda_0|=C_2/L$ its modulus is $|1-e^{-\ii T_L(\lambda-\lambda_0)}|\ge c C_2/L$. Fix $C_2$ large enough for Rouch\'e's theorem. 

The constants above do not depend on $K_0$ once $L$ is sufficiently large for that fixed $K_0$. We can now choose $K_0$ so that \eqref{eq:margin} and \eqref{eq:band} give
\[
 |\lambda_0|\le(\pi+C/L)/T_L<1-C_2/L .
\]
The resulting simple zero of $B_L$ lies strictly inside the unit disc. At that zero, divide the numerator in \eqref{eq:jointN} by the same term and use $B_L=0$ to subtract $u_0$. Its projection onto $e_j$ is
\[
 \sum_i p_i e^{F_L(u_i)-F_L(u_0)}e_j^\top(u_i-u_0)=\Delta_L+O(L^{-1})\ne0
\]
by the first identity above and the weighted second moment bound. Thus the restriction has a genuine pole, ruling out a joint extension.

On each band the central atom gives $q_1(x)\ge c e^{-LR_L^2/2}$, which yields the stated probability bound.
\end{proof}

Summing the probabilities of the $N\asymp L^{h_0}$ disjoint bands in Lemma~\ref{lem:directionBands} gives
\[
 p_L\ge c(N/L)e^{-LR_L^2/2}\ge c' L^{h_0-1-R\alpha}e^{-IL}.
\]
The exponent is $-1$ for a polydisc with $b>0$. For Euclidean balls with $0<b\le 2aR$ it is $h-1$. When $\mathcal B=\mathcal B_2$ and $b>2aR$, \eqref{eq:abshift} gives $R\alpha=h(1-\theta_*)$, so the exponent is $h\theta_*-1$. For $b=0$ it is $(d-3)/2$, matching the upper bound for $d\ge2$.

\subsection{Three-Point Construction for the Scalar Pure-Scale Endpoint}\label{sec:threePoint}
When $d=1$ and $b=0$, the preceding construction gives a band of width $L^{-1}$. The upper bound allows a wider band because the gradient used in Section~\ref{sec:scaleSlice} can vanish. To realize this possibility, we use the symmetric three-point prior of Section~\ref{sec:failureEvents}. Symmetry makes the change in the combined outer odds quadratic near the origin. At $x=0$, however, symmetry makes the singularity in the scale variable removable. We therefore use observations on one side of the origin. With $aR^2=\pi$, set $A_L=\sqrt{R^2 L+K_0}$ and
\[
 P_L=\frac{e^{-A_L^2/2}\delta_0+\tfrac{1}{2}(\delta_{A_L}+\delta_{-A_L})}{1+e^{-A_L^2/2}},
 \qquad x=t L^{-3/4},\quad t\in[c_1,c_2]\subset(0,\infty).
\]
At $\sigma=1$, the outer pair has posterior odds $\cosh(A_Lx)$ against the central atom. Thus $\log\cosh(A_Lx)$ has order $L^{-1/2}$ throughout this window of width proportional to $L^{-3/4}$. To check that the zero lies inside the disc, we need its modulus to order $L^{-1}$. For $\zeta=1+\ii a\lambda/L$, dividing $q_\zeta(x)$ by the contribution of the atom at $y=0$ gives
\[
 F_x(\lambda)=1+\exp\left\{\frac{A_L^2}{2}(1-\zeta^{-2})\right\}
 \cosh(A_L x\zeta^{-2}).
\]
Since $A_Lx=O(L^{-1/4})$, the hyperbolic cosine factor is close to $1$. Using the branch of the logarithm with $\log 1=0$, we write $F_x=1+\exp(G_x)$ and seek a zero by solving $G_x(\lambda)=\ii\pi$. Uniformly for $\lambda$ near $1$,
\[
 \begin{aligned}
 G_x(\lambda)&=\tfrac12 A_L^2(1-\zeta^{-2})+\log\cosh(A_L x\zeta^{-2})\\
 &=\ii\pi\lambda+\frac{R^2t^2}{2\sqrt L}
 +\frac{\ii aK_0\lambda+\tfrac32 a^2R^2\lambda^2-R^4t^4/12}{L}
 +O(L^{-3/2}).
 \end{aligned}
\]
On a small fixed circle about $1$, $G_x(\lambda)-\ii\pi$ differs from $\ii\pi(\lambda-1)$ by $O(L^{-1/2})$. Rouch\'e's theorem thus gives a unique simple root $\lambda_*$ inside the circle. Matching the coefficients of $L^{-1/2}$ and $L^{-1}$ gives
\[
 \lambda_*=1+\frac{\ii R^2 t^2}{2\pi\sqrt{L}}
 +\frac{1}{L}\left[-\frac{aK_0}{\pi}+\frac{\ii}{\pi}\left(\frac{3}{2}a^2 R^2-\frac{R^4 t^4}{12}\right)\right]+O(L^{-3/2}).
\]
To verify the remainder, let $\widehat\lambda$ denote the expansion through order $L^{-1}$. Substitution gives $G_x(\widehat\lambda)-\ii\pi=O(L^{-3/2})$. Both $\lambda_*$ and $\widehat\lambda$ tend to $1$, and Cauchy's estimate on a smaller disc gives $G_x'=\ii\pi+O(L^{-1/2})$ uniformly. Integrating along the segment between the two points yields $G_x(\widehat\lambda)-G_x(\lambda_*)=(\widehat\lambda-\lambda_*)(\ii\pi+O(L^{-1/2}))$, which proves the claimed error uniformly in $t\in[c_1,c_2]$.

Both $\operatorname{Re}(\lambda_*-1)$ and $(\operatorname{Im}(\lambda_*-1))^2/2$ contribute at order $L^{-1}$ to the modulus. Thus
\begin{equation}\label{eq:threePointModulus}
 \abs{\lambda_*}=1+\frac{1}{L}\left(\frac{R^4 t^4}{8\pi^2}-\frac{aK_0}{\pi}\right)+O(L^{-3/2}).
\end{equation}
Choosing $K_0>R^4 c_2^4/(8\pi a)$ ensures $\abs{\lambda_*}\le 1-c/L$ across $t\in[c_1,c_2]$. 

At $\zeta_*=1+\ii a\lambda_*/L$ the denominator vanishes, as does the term proportional to $x$ in the numerator of the noise predictor. Up to sign and the nonzero scale factor, the remaining numerator after the same normalization has modulus $\left|A_L\exp\{A_L^2(1-\zeta_*^{-2})/2\}\sinh(A_L x\zeta_*^{-2})\right|\asymp L^{1/4}$ because $t\ge c_1>0$. Integrating $q_1(x)\ge c e^{-A_L^2/2}\ge c' e^{-IL}$ over $x\in[c_1 L^{-3/4},c_2 L^{-3/4}]$ yields $p_L\ge c L^{-3/4}e^{-IL}$, completing the proof of Theorem~\ref{thm:joint}.

\section{Proof of Theorem~\ref{thm:scalarTail}}\label{sec:scalarTail}

Let $P^{(\sigma)}$ be the law of $Y/\sigma$. Indicating the input law by a superscript, we have
\[
 \mathcal Z_\sigma^P(z)=\mathcal Z_1^{P^{(\sigma)}}(z/\sigma),
 \qquad \rho_{\sigma,2}^P(x)=\sigma\rho_{1,2}^{P^{(\sigma)}}(x/\sigma).
\]
Since $X_\sigma/\sigma=Y/\sigma+Z$ and $P\mapsto P^{(\sigma)}$ is a bijection on input laws, the supremum is independent of $\sigma$. We take $\sigma=1$, set $q=q_1$ and $A=\pi/(2r)$, and write $\varphi$ for the standard normal density. As in Appendix~\ref{sec:upper}, $\E_x$ and $\Prob_x$ refer to the posterior at $\sigma=1$. All upper bounds are uniform in the input law.

Each zero $z_j=x_j+\ii v_j$ of $q$ with $0<v_j\le r$ contributes a real interval
$I_j=[x_j-\ell_j,x_j+\ell_j]$ with $\ell_j=\sqrt{r^2-v_j^2}$.
By Lemma~\ref{lem:radius} and conjugate symmetry, $\{x:\rho_{1,2}(x)\le r\}=\bigcup_j I_j$, where the union runs over distinct zeros in this strip. The sharp constant comes from two separate optimizations. The first balances the width of one interval against the density at its center. The second asks how many such intervals can receive substantial contributions from the same input point. We will show that, up to a negligible error, there can be at most one on each side of that point.

\subsection{Posterior Concentration at the Centers of the Intervals}

The zero gives information about the posterior at $x_j$, whereas the probability we want to bound is spread over $I_j$. We first discard observations with a large posterior tail. For any interval that survives, we transfer the tail bound from a point of the interval to its center. Define
\[
 T_A(x)=\E_x\left[e^{((Y-x)^2-A^2)/4}\ind_{\{\abs{Y-x}\ge A\}}\right],
 \qquad \mathcal G_A=\{x:T_A(x)\le A^3\}.
\]
Averaging over the observation replaces $Y-X_1$ by a standard Gaussian. Thus
\[
 \E T_A(X_1)=2\varphi(A)\int_A^\infty e^{-(u^2-A^2)/4}\dd u
 \le 4\varphi(A)/A.
\]
By Markov's inequality,
\begin{equation}\label{eq:scalarDiscard}
 \Prob\{X_1\notin\mathcal G_A\}\le 4\varphi(A)/A^4.
\end{equation}
Since $r=\pi/(2A)$, the bound in~\eqref{eq:scalarDiscard} is $O(r^2)$ relative to the leading term in Theorem~\ref{thm:scalarTail}. Retain only indices $j$ for which $I_j$ meets $\mathcal G_A$. Fix such an index and write
\[
 V=Y-x_j,\qquad B_j=\frac{\pi}{2v_j}\ge A,\qquad D_j=B_j^2-A^2.
\]

Choose $x\in I_j\cap\mathcal G_A$, and set $W=Y-x$ and $h=x_j-x$. Since $\abs h\le\pi/(2A)$, the change of posterior satisfies
\[
 \E_{x_j}f(V)=\frac{\E_x[f(W-h)e^{hW}]}{\E_x e^{hW}},
 \qquad
 \E_x e^{hW}\ge e^{-\pi}(1-A^3e^{-3A^2/4}).
\]
The lower bound follows by restricting to $\abs W\le2A$. For all real $w$ and all sufficiently large $A$, we have
\[
 \frac{[(w-h)^2-A^2]_+}{8}+hw
 \le \frac{[w^2-A^2]_+}{8}+\frac54\abs{hw}+\frac{h^2}{8}
 \le C+\frac{[w^2-A^2]_+}{4}.
\]
Indeed, $\abs{hw}$ is bounded for $\abs w\le 2A$, and $w^2-A^2\ge 3w^2/4$ otherwise. The definition of $\mathcal G_A$ now gives
\begin{equation}\label{eq:scalarTransfer}
 \E_{x_j}\exp\left([V^2-A^2]_+/8\right)\le CA^3.
\end{equation}

The tail estimate controls the contribution of inputs far from $x_j$. Cancellation imposes a constraint in the opposite direction. The identity $q(z_j)=q(x_j)e^{v_j^2/2}\E_{x_j}e^{\ii v_jV}=0$ implies $\E_{x_j}\cos(v_jV)=0$. Following \citet{kosinski2006elementary}, we use $\cos u\ge\pi/4-u^2/\pi$. For $u\ge0$, the derivative $2u/\pi-\sin u$ of $u^2/\pi+\cos u$ changes sign from negative to positive at $\pi/2$ by concavity of sine on $[0,\pi/2]$ and $\sin u\le1$ thereafter. The minimum is therefore $\pi/4$, and evenness gives the inequality for all real $u$. Taking expectations at $u=v_j V$ yields
\begin{equation}\label{eq:scalarMoment}
 \E_{x_j}V^2\ge B_j^2.
\end{equation}
By Jensen's inequality and~\eqref{eq:scalarTransfer}, $\E_{x_j}\bigl([V^2-A^2]_+\bigr)\le C\log A$. By~\eqref{eq:scalarMoment} the negative part has no larger expectation. Consequently,
\begin{equation}\label{eq:scalarShell}
 0\le D_j\le C\log A,\qquad
 \E_{x_j}\abs{V^2-A^2}\le C\log A,\qquad
 \ell_j=\frac{r\sqrt{D_j}}{B_j}.
\end{equation}

\subsection{Separation of the Retained Centers}

To separate two centers, we first exclude a second zero within horizontal distance $A^{-1}$ by comparison with $\cosh$. We then use monotonicity of the posterior mean to extend the separation to $A/2$. Both arguments use a local approximation of the law of $V/A$ by equal masses at $-1$ and $1$. Put $S=V/A$, $\delta_A=(\log A)/A^2$, and $L_j(w)=\E_{x_j}e^{wS}$. By~\eqref{eq:scalarShell},
\[
 \E_{x_j}\abs{S-\operatorname{sgn}(S)}\le\E_{x_j}\abs{S^2-1}\le C\delta_A,
 \qquad v_jA=\pi/2+O(\delta_A).
\]
Since $\E_{x_j}\sin(v_jAS)=0$, comparison with $\sin((\pi/2)\operatorname{sgn}(S))=\operatorname{sgn}(S)$ gives $\abs{\E_{x_j}\operatorname{sgn}(S)}\le C\delta_A$.

For every fixed $R>0$,~\eqref{eq:scalarTransfer} implies
\[
 \E_{x_j}\left[(1+S^2)e^{R\abs S}\ind_{\{\abs S>2\}}\right]
 \le C_R A^3 e^{-cA^2},
\]
since $S^2-1\ge 3S^2/4$ on this tail. On $[-2,2]$, the functions $s\mapsto e^{ws}$ and $s\mapsto s e^{ws}$ are Lipschitz with constants bounded uniformly for $\abs w\le R$. Replacing $S$ by its sign therefore gives
\begin{equation}\label{eq:scalarCosh}
 \sup_{\abs w\le R}\left(\abs{L_j(w)-\cosh w}+\abs{L_j'(w)-\sinh w}\right)
 \le C_R\delta_A.
\end{equation}

Suppose two distinct retained zeros satisfy $0\le x_k-x_j\le A^{-1}$.
For large $A$, both $A(z_j-x_j)$ and $A(z_k-x_j)$ lie in the disc
$\abs{w-\ii\pi/2}<3/2$. Both are zeros of $L_j$ by the identity
$q(x_j+w/A)=q(x_j)e^{-w^2/(2A^2)}L_j(w)$.
By~\eqref{eq:scalarCosh} and Rouch\'e's theorem, this disc contains exactly one zero, counted with multiplicity, a contradiction.

For larger separations, we use the identity $M_1'(x)=\operatorname{Var}_x(Y)\ge0$. Thus the posterior mean $M_1(x)=\E_xY$ is nondecreasing. By real exponential tilting and~\eqref{eq:scalarCosh},
\[
 M_1(x_j+A^{-1})=x_j+A\frac{L_j'(1)}{L_j(1)}
 =x_j+A\tanh(1)+O(A\delta_A),\qquad
 M_1(x_k)=x_k+O(A\delta_A).
\]
As $\tanh(1)>1/2$, monotonicity rules out $A^{-1}<x_k-x_j\le A/2$. Thus, for all $j\ne k$,
\begin{equation}\label{eq:scalarSep}
 \abs{x_j-x_k}>A/2.
\end{equation}

\subsection{Prior Mass and the Probability Upper Bound}

We now count contributions from the perspective of a fixed input $y$. For this purpose we need an upper bound on $q(x_j)$ that charges only inputs near $x_j\pm A$ and preserves the leading constant. The following weight uses the slack in the second moment inequality~\eqref{eq:scalarMoment}. Define
\[
 \psi_B(u)=\left[1+\frac{u^2-B^2}{2}\right]_+ e^{-(u^2-B^2)/2}.
\]
Since $[1+t]_+e^{-t}\le1$, we have $0\le\psi_B\le1$. Multiplying~\eqref{eq:scalarMoment} by $q(x_j)$ gives
\[
 q(x_j)\le\int\left(1+\frac{(y-x_j)^2-B_j^2}{2}\right)\varphi(y-x_j)P(\dd y)
 \le\varphi(B_j)\int\psi_{B_j}(y-x_j)P(\dd y).
\]

For fixed $y$, the weight vanishes for $\abs{y-x_j}<7A/8$ when $A$ is large. In the range $7A/8\le\abs{y-x_j}\le9A/8$,~\eqref{eq:scalarSep} allows at most one center on each side of $y$. For $\abs{y-x_j}>9A/8$,~\eqref{eq:scalarShell} gives $(y-x_j)^2-B_j^2\ge c(y-x_j)^2$. Grouping the distances on each side into intervals of length $A/2$, we bound the sum of these outer weights by
\[
 C\sum_{k\ge0}e^{-c(9A/8+kA/2)^2}\le C e^{-c'A^2}.
\]
Integrating the sum of the weights against $P$ and applying Tonelli's theorem yields
\begin{equation}\label{eq:scalarSharing}
 \sum_j\frac{q(x_j)}{\varphi(B_j)}\le 2+Ce^{-c'A^2}.
\end{equation}
If the prior is supported on exactly $M\ge2$ points, all retained centers lie strictly between the extreme atoms. Indeed, the sign estimate and $\Prob_{x_j}(S=0)\le\E_{x_j}\abs{S^2-1}=O(\delta_A)$ give positive posterior mass on both sides of each center.

In the middle range, each extreme atom therefore contributes to at most one center. Writing $p_-$ and $p_+$ for the masses of the two extreme atoms, we sharpen~\eqref{eq:scalarSharing} to
\[
 \sum_j\frac{q(x_j)}{\varphi(B_j)}
 \le p_-+p_++2(1-p_--p_+)+Ce^{-c'A^2}
 =2-p_--p_++Ce^{-c'A^2}.
\]
Up to the exponentially small remainder, this upper bound is $2(1-1/M)$ for equal weights and $1$ for any binary law.

It remains to account for the width of each interval. Symmetric integration removes the first-order change of density about $x_j$. Since $A\ell_j\le1$ for large $A$ by~\eqref{eq:scalarShell} and $\E_{x_j}S^2e^{\abs S}\le C$ by the tail estimate above, $\cosh u-1\le u^2e^{\abs u}/2$ gives
\[
 \begin{aligned}
 \int_{I_j}q(x)\dd x
 &=2q(x_j)\int_0^{\ell_j}e^{-h^2/2}\E_{x_j}\cosh(hV)\dd h\\
 &\le 2\ell_j q(x_j)(1+CA^2\ell_j^2)
 \le 2\ell_j q(x_j)(1+CD_j/A^2).
 \end{aligned}
\]
The estimate $D_j=O(\log A)$ alone would give a relative error of order $(\log A)/A^2$. Wider intervals also have smaller density bounds. Retaining the Gaussian factor in $D_j$ gives
\[
 \ell_j\varphi(B_j)(1+CD_j/A^2)
 \le\frac rA\varphi(A)\sqrt{D_j}\,e^{-D_j/2}(1+CD_j/A^2)
 \le\frac rA\varphi(A)\bigl(e^{-1/2}+O(A^{-2})\bigr),
\]
since $\sqrt D\,e^{-D/2}$ is maximized at $D=1$ and $D^{3/2}e^{-D/2}$ is bounded for $D\ge0$. Every observation in the event lies either outside $\mathcal G_A$ or in a retained interval. Summing the interval bounds and using~\eqref{eq:scalarDiscard} gives
\[
 \Prob_P\{\rho_{1,2}(X_1)\le r\}
 \le \frac{4\varphi(A)}{A^4}
 +2\frac rA\varphi(A)\bigl(e^{-1/2}+O(A^{-2})\bigr)
 \sum_j\frac{q(x_j)}{\varphi(B_j)}.
\]
Applying~\eqref{eq:scalarSharing} yields
\begin{equation}\label{eq:scalarUpper}
 \Prob_P\{\rho_{1,2}(X_1)\le r\}
 \le 4\frac rA\varphi(A)e^{-1/2}\bigl(1+O(A^{-2})\bigr).
\end{equation}
The corresponding factors in~\eqref{eq:scalarUpper} are $1-1/M$ for equal weights and $1/2$ for any binary law. Since $1-1/M\ge1/2$, the relative error is uniform in $M$.

\subsection{Matching Lower Bound from Equally Spaced Atoms}

To approach the upper bound, we want each interior atom to contribute on both sides, with the optimal spacing for each pair. The maximizing value $D=1$ suggests taking $B=\sqrt{A^2+1}$. Give each of the $M$ points $2Bk$, $1\le k\le M$, mass $1/M$. At the midpoint $s_j=(2j+1)B$ of each adjacent pair, $1\le j<M$, the two nearest atoms give the hyperbolic cosine in
\[
 q(s_j+w/B)=\frac{2\varphi(B)}{M}e^{-w^2/(2B^2)}
 \bigl(\cosh w+E_{j,M}(w)\bigr).
\]
Uniformity in $M$ follows from the spacing. At most two atoms lie at each remaining distance $(2k+1)B$, $k\ge1$. Hence for fixed $R$, uniformly in $j$ and $M$,
\[
 \sup_{\abs w\le R}\abs{E_{j,M}(w)}
 \le\sum_{k\ge1}e^{-((2k+1)^2-1)B^2/2+(2k+1)R}
 \le C_R e^{-4B^2}.
\]
On a circle of radius $K e^{-4B^2}$ about $\ii\pi/2$, the modulus of $\cosh w$ is at least $K e^{-4B^2}/2$ for large $B$. Take $R=3$ and $K>2C_3$. Rouch\'e's theorem then gives a zero
\[
 z_j=s_j+\frac{\ii\pi}{2B}+O(B^{-1}e^{-4B^2}).
\]
Writing $v_j=\operatorname{Im}z_j$, we have $v_j^2-(\pi/(2B))^2=O(B^{-2}e^{-4B^2})$. Since $B^2=A^2+1$,
\[
 \ell_j^2=r^2-v_j^2
 =\frac{r^2}{B^2}+O(B^{-2}e^{-4B^2})
 =\frac{r^2}{B^2}\bigl(1+O(A^2e^{-4B^2})\bigr).
\]
Thus $\ell_j=(r/B)(1+O(A^2e^{-4B^2}))$ uniformly in $j,M$. The $M-1$ intervals are disjoint. On each interval, $\abs{x-s_j}=O(A^{-2})$. Since $\cosh u\ge1$ for real $u$, the two adjacent atoms give
\[
 q(x)\ge\frac{2\varphi(B)}{M}e^{-(x-s_j)^2/2}
 \ge\frac{2\varphi(B)}{M}\bigl(1-O(A^{-4})\bigr).
\]
Integrating over the $M-1$ intervals gives
\[
 \Prob_P\{\rho_{1,2}(X_1)\le r\}\ge
 4(1-1/M)\frac rB\varphi(B)\bigl(1-O(A^{-4})\bigr).
\]
Since $\varphi(B)=e^{-1/2}\varphi(A)$ and $A/B=1+O(A^{-2})$, choosing $M=\lceil A^2\rceil$ matches~\eqref{eq:scalarUpper} to relative error $O(A^{-2})$. Substitution of $A=\pi/(2r)$ gives
\[
 \mathcal P_{1,2}(r)=4\frac rA\varphi(A)e^{-1/2}\bigl(1+O(A^{-2})\bigr)
 =\frac{8r^2}{\pi\sqrt{2\pi e}}e^{-\pi^2/(8r^2)}\bigl(1+O(r^2)\bigr).
\]
For each $M\ge2$, the lower bound for the equally spaced atoms and the refined upper bound both carry the factor $1-1/M$. Dividing by $\mathcal P_{1,2}(r)$ proves the ratio in Theorem~\ref{thm:scalarTail}.

\section{Joint Extension and Integrated Hessian Bounds}\label{sec:dimUpper}
We prove the joint extension in Theorem~\ref{thm:dim} by keeping the normalized denominator close to one. This requires two different estimates at the real center. Fluctuations of the Gaussian energy control changes in scale. Directional variances allow larger spatial displacements than a bound on the length of the residual would give. We obtain both estimates on a common set of observations before introducing complex perturbations.

We use the notation of Theorem~\ref{thm:dim} and the posterior in Section~\ref{sec:model}. At a real center $(\sigma,x)$ set
\[
 S=\norm U^2,\qquad m=\mc(\sigma,x),\qquad V=U-m,\qquad
 \Sigma_\sigma(x)=\E_{\sigma,x}[VV^\top].
\]

\subsection{Energy and Directional Fluctuations}
At fixed $x$, replacing $\sigma$ by $\sigma e^w$ gives the Gaussian log likelihood ratio $-dw+\tfrac12(1-e^{-2w})S$. The normalizing factor contributes $-dw$, so the linear term is $w(S-d)$. \citet[Eq.~(34)]{wang2026query} use the same conditional Gaussian likelihood ratio to justify polynomial approximation of the normalized score function across noise levels. The two terms in the minimum defining $T$ below capture the quadratic and linear regimes of the Gaussian energy tail.

\begin{lemma}[Posterior bounds on Gaussian energy]\label{lem:energy}
Let \mbox{$T=\min\{(S-d)^2/d,|S-d|\}$}. Outside an event of probability
at most $\delta/2$ under $X_\sigma\sim q_\sigma$,
\begin{equation}\label{eq:T}
 \E_{\sigma,x} e^{a_0T/L}\le C_0,\qquad
 \E_{\sigma,x} S\le C D
\end{equation}
for absolute constants $a_0,C_0>0$.
\end{lemma}
\begin{proof}
Under the joint law, for $|t|\le1/4$,
$\E e^{t(S-d)}=e^{-dt}(1-2t)^{-d/2}\le e^{2dt^2}$.
Chernoff bounds with $|t|=\min\{u/(4d),1/4\}$ give
$\Prob(|S-d|>u)\le2\exp[-c\min(u^2/d,u)]$.
Thus $\E e^{a_0T}\le C$ for some absolute $a_0>0$.
By Markov's inequality, $\E_{\sigma,x} e^{a_0T}\le2C/\delta$ off the stated event.
Concavity of $u^{1/L}$ gives
$\E_{\sigma,x} e^{a_0T/L}\le(2C/\delta)^{1/L}\le 2Ce$.
Jensen's inequality now gives $\E_{\sigma,x}T\le (L/a_0)\log C_0$.
Since $|S-d|\le\sqrt{dT}+T$, we have $S\le C(d+T)$ and hence
$\E_{\sigma,x}S\lesssim d+L=D$.
\end{proof}

For a spatial displacement, the relevant quantity is the projection of $V$ onto the direction of motion. We need a bound that holds for all directions at the same observation. The following identity controls the entire covariance matrix by relating its squared Frobenius norm in expectation to fluctuations of $S$.
\begin{lemma}[A covariance identity]\label{lem:cov}
For every input law and every $\sigma>0$,
\begin{align}
 2\E\norm{\Sigma_\sigma(X_\sigma)}_F^2
 &=\E\!\left[(\norm Z^2-d)\norm{Z-\mc(\sigma,X_\sigma)}^2\right],
 \label{eq:ibp}\\
 \E\norm{\Sigma_\sigma(X_\sigma)}_F^2&\lesssim d^{3/2}.
 \label{eq:cov}
\end{align}
\end{lemma}
\begin{proof}
Differentiating the posterior integral gives
$\sigma D_x\mc(\sigma,x)=I_d-\Sigma_\sigma(x)$.
Indeed, the residual contributes $I_d$ and differentiation of the normalized
posterior weight contributes $-\Cov_{\sigma,x}(U)$. Gaussian damping justifies the
differentiation even if $Y$ has no finite moments.
The vector $V=Z-\mc(\sigma,Y+\sigma Z)$ satisfies $D_Z V=\Sigma_\sigma(X_\sigma)$. Conditional on $Y$, we apply Gaussian integration by parts to $Z_j\norm V^2$ in the $j$th coordinate. We then sum over $j$ and average over $Y$ to obtain
\[
 \E[(\norm Z^2-d)\norm V^2]
 =2\E[Z^\top\Sigma_\sigma(X_\sigma)V]
 =2\E\tr\big(\Sigma_\sigma(X_\sigma)^2\big),
\]
where the last equality uses $\E[VZ^\top\mid X_\sigma]=\Sigma_\sigma(X_\sigma)$.
To justify Gaussian integration by parts, first insert a smooth cutoff equal to one on
$\norm Z\le R$ and zero outside $\norm Z\le2R$, with gradient at most
$C/R$. The cutoff term is bounded in expectation by
$C\E[\norm V^2\mathbf1_{\{\norm Z\ge R\}}]\to0$.
The remaining terms are integrable by conditional Jensen and
$\norm{\Sigma_\sigma(X_\sigma)}_F\le\E[\norm Z^2\mid X_\sigma]$.
Cauchy--Schwarz, $\E(\norm Z^2-d)^2=2d$ and
$\E\norm V^4\le16\E\norm Z^4=16d(d+2)$ give~\eqref{eq:cov}.
\end{proof}

Equation~\eqref{eq:cov} proves the upper bound in~\eqref{eq:dimCovMoment}. For the upper bound in~\eqref{eq:dimCovTail}, fix $c_0>0$ and apply Markov's inequality to obtain
\[
 \Prob_P\{\norm{\Sigma_\sigma(X_\sigma)}_{\op}\ge c_0d\}
 \le \frac{\E_P\norm{\Sigma_\sigma(X_\sigma)}_F^2}{c_0^2d^2}
 \le \frac{C}{c_0^2\sqrt d}.
\]

Intersect the good set in Lemma~\ref{lem:energy} with $\{\norm{\Sigma_\sigma(x)}_F^2\le C d^{3/2}/\delta\}$, losing at most an additional $\delta/2$ in probability. On the intersection $\Omega$, use also $\norm{\Sigma_\sigma(x)}_{\op}\le\tr\Sigma_\sigma(x)\le\E_{\sigma,x} S$ to obtain
\begin{equation}\label{eq:covgood}
 \norm{\Sigma_\sigma(x)}_{\op}\lesssim
 \min\{D,d^{3/4}\delta^{-1/2}\},
 \qquad
 \frac{\norm{\Sigma_\sigma(x)}_{\op}^{1/2}}{\sqrt D}
 \lesssim e^{-(H-1)/4}.
\end{equation}
Indeed the ratio is bounded by a constant and by
$C(\delta\sqrt d)^{-1/4}$. Both posterior constraints are Borel,
and $\Prob_P(X_\sigma\in\Omega)\ge1-\delta$.

\subsection{Joint Perturbations and Norm Control}\label{sec:jointPerturbations}
Fix $x\in\Omega$ and write $\zeta=\sigma e^w$, $z=x+\sigma v$ for
$w\in\C$, $v\in\C^d$. The logarithm of the relative Gaussian weight is
\[
 -dw+\tfrac12(1-e^{-2w})S-e^{-2w}v^\top U-\tfrac12e^{-2w}v^\top v .
\]
The factors involving $v^\top v$ and $v^\top m$ cancel between the numerator and denominator in Bayes' formula. We retain $-dw$ to apply the exponential moment bound for $T$ in Lemma~\ref{lem:energy}. With
\[
 A=-dw+\tfrac12(1-e^{-2w})S,\qquad B=-e^{-2w}v^\top V,\qquad
 J=\E_{\sigma,x} e^{A+B},
\]
Bayes' formula at nearby real parameters reads
\begin{equation}\label{eq:quotient}
 \mc(\sigma e^w,x+\sigma v)
 =e^{-w}\left(m+v+\frac{\E_{\sigma,x}[V e^{A+B}]}{J}\right).
\end{equation}
For complex parameters, the denominator $J$ equals one at the center. We first vary the scale alone and then bound the additional change due to the spatial perturbation. Fix a small absolute
$\varepsilon>0$ and take $|w|\le\varepsilon \ell_\sigma(d,L)$,
$\norm v\le\varepsilon \ell_x(d,L)$.

\noindent\textbf{Scale perturbation.}\enspace
For $|w|\le1/4$ the error in replacing $(1-e^{-2w})/2$ by $w$ is at most
$C|w|^2$. Hence
\begin{align}
 |A|&\le |w|(\sqrt{dT}+T)+C|w|^2(d+T)
 \le C\varepsilon(1+T/L).\label{eq:A}
\end{align}
For $C\varepsilon\le a_0/2$, use $1+t\lesssim e^{a_0t/2}$ for $t\ge0$ and~\eqref{eq:T} to get $\E_{\sigma,x}|e^A-1|\le \E_{\sigma,x}[|A|e^{|A|}]\lesssim\varepsilon$.

\noindent\textbf{Spatial perturbation.}\enspace
Since $\E_{\sigma,x}|v^\top V|^2=v^\ast\Sigma_\sigma(x)v$, the second moment of $B$ retains the gain in~\eqref{eq:covgood}. In particular,
\begin{equation}\label{eq:B2}
 (\E_{\sigma,x}|B|^2)^{1/2}\lesssim \varepsilon H e^{-(H-1)/4}.
\end{equation}
For the exponential moment use $\norm V\lesssim\sqrt D+\sqrt T$.
We have $H\sqrt{L/D}\lesssim1$: if $H>1$, then
$L<\tfrac12\log d$ and $H\le1+\tfrac12\log d$, so the product is bounded
by $C(1+\log d)^{3/2}/\sqrt d$. It follows that
\[
 |B|\lesssim\varepsilon H(1+\sqrt{T/D})
 \lesssim\varepsilon(H+\sqrt{T/L}).
\]
Together with~\eqref{eq:A} and~\eqref{eq:T}, this gives
\begin{equation}\label{eq:exp}
 \E_{\sigma,x}\sup_{w,v}\exp(2|A|+2|B|)\le C e^{C\varepsilon H}
\end{equation}
on the specified domain for all sufficiently small $\varepsilon$.

\noindent\textbf{The denominator and the numerator.}\enspace
Splitting $e^{A+B}-1=(e^A-1)+e^A(e^B-1)$ isolates the spatial term. We use the small second moment of $B$ to offset the growth of the exponential weight. By $|e^B-1|\le |B|e^{|B|}$, Cauchy--Schwarz and~\eqref{eq:B2}--\eqref{eq:exp},
\[
 |J-1|\le \E_{\sigma,x}|e^A-1|+\E_{\sigma,x}[|B|e^{|A|+|B|}]
 \le C\varepsilon\left(1+H e^{-(H-1)/4+C\varepsilon H}\right).
\]
First take $C\varepsilon\le1/8$ in the exponent, then reduce $\varepsilon$
so that the right side is at most $1/2$ for every $H\ge1$. For any complex
unit vector $u$,
\[
 \left|u^\ast\E_{\sigma,x}[V e^{A+B}]\right|
 \le \norm{\Sigma_\sigma(x)}_{\op}^{1/2}
       (\E_{\sigma,x} e^{2|A|+2|B|})^{1/2}
 \lesssim \sqrt D\,e^{-(H-1)/4+C\varepsilon H}\lesssim\sqrt D .
\]
Taking the supremum over $u$ and using $\norm m\le(\E_{\sigma,x} S)^{1/2}$ in
\eqref{eq:quotient} gives the claimed norm bound. The supremum inside
\eqref{eq:exp} and $\E_{\sigma,x}\norm V^2<\infty$ give integrable majorants
for both integrands in~\eqref{eq:quotient}. Fubini's theorem applied to
the Cauchy integrals on smaller polydiscs gives joint holomorphy.
Finally $|\log(\zeta/\sigma)|\le2|\zeta-\sigma|/\sigma$ on
$|\zeta-\sigma|\le\sigma/2$ for the branch at one.
Taking $c$ small enough that the closed box~\eqref{eq:dimBox} lies strictly inside this domain proves the extension in Theorem~\ref{thm:dim}.

\subsection{Integrated Hessian Bounds for Reverse Diffusion}\label{sec:ouHessian}
The noise variance appears twice in the argument, first as a weight in the transformed covariance integral and then as a bound on the step size up to the grid parameter. We apply~\eqref{eq:covScaleIntegral} to the Ornstein--Uhlenbeck process of \citet[Lemmas~5--7]{benton2024nearly} with initial law $P$. At each time $\tau>0$, its observation $X_\tau^{\rm OU}$ has the law of $e^{-\tau}X_\sigma$ with $\sigma^2=e^{2\tau}-1$. Write $p_\tau^{\rm OU}$ for its density and $v_\tau=1-e^{-2\tau}$ for the noise variance. Then
\[
 \frac{\dd\sigma}{\sigma}=\frac{\dd\tau}{v_\tau},\qquad
 v_\tau\nabla^2\log p_\tau^{\rm OU}(e^{-\tau}x)
 =\sigma^2\nabla^2\log q_\sigma(x)=\Sigma_\sigma(x)-I_d.
\]
Set $\tau_\pm=\tfrac12\log(1+\sigma_\pm^2)$ and $h(\tau)=\E_P\norm{\nabla^2\log p_\tau^{\rm OU}(X_\tau^{\rm OU})}_F^2$. By~\eqref{eq:covScaleIntegral}, integrating the mean squared Frobenius norm of the normalized Jacobian of the score function against $\dd\tau/v_\tau$ gives
\begin{align*}
 \int_{\tau_-}^{\tau_+} v_\tau h(\tau)\dd\tau
 &=\int_{\sigma_-}^{\sigma_+}\bigl(d-2V_{P,1}(\sigma)+V_{P,2}(\sigma)\bigr)\frac{\dd\sigma}{\sigma}\\
 &=d\ell_{\mathcal I}-\int_{\sigma_-}^{\sigma_+}V_{P,1}(\sigma)\frac{\dd\sigma}{\sigma}
   +\frac{V_{P,1}(\sigma_+)-V_{P,1}(\sigma_-)}2\\
 &\le d\left(\ell_{\mathcal I}+\frac12\right).
\end{align*}
To see why the weighted integral suffices, consider a single step. Set $T=\tau_+$ and $\tau_k=T-t_k$ on the reverse time grid $0=t_0<\cdots<t_N=T-\tau_-$. At reverse time $s$, the exact reverse process has density $p_{T-s}^{\rm OU}$. Hence the Hessian term in the bound of \citet[Eqs.~(11) and~(14)]{benton2024nearly} for the error from discretizing the score function equals $2h(T-s)$. With $u=T-t$ and $\tau=T-s$, its contribution over one step is
\[
 2\int_{t_k}^{t_{k+1}}\int_{t_k}^t h(T-s)\dd s\dd t
 =2\int_{\tau_{k+1}}^{\tau_k}\int_u^{\tau_k} h(\tau)\dd\tau\dd u
 =2\int_{\tau_{k+1}}^{\tau_k}(\tau-\tau_{k+1})h(\tau)\dd\tau.
\]
Since $v_\tau\asymp\min\{1,\tau\}$, their grid condition \citep[Theorem~1]{benton2024nearly} with parameter $\kappa>0$ gives
\[
 \tau-\tau_{k+1}\le\tau_k-\tau_{k+1}\le\kappa\min\{1,\tau_{k+1}\}\lesssim\kappa v_\tau,
 \qquad \tau\in[\tau_{k+1},\tau_k].
\]
Summing over the grid bounds the Hessian contribution by $C\kappa\int_{\tau_-}^{\tau_+}v_\tau h(\tau)\dd\tau\le C\kappa d(\ell_{\mathcal I}+1/2)$ for an absolute constant $C$.

\section{Matching Constructions for Analyticity, Covariance and Acceleration}\label{sec:dimLower}
By rescaling, we take $\sigma=1$. To prove each upper bound in~\eqref{eq:dimQuantiles}, it suffices to exhibit an input for which the radius is at most a constant times the stated order on a set of probability strictly greater than $\delta=e^{-L}$. The examples can depend on $d$ and $\delta$. We first treat $L\ge d$ by varying the odds of a binary input. For $L\le d$, competition between two components with different Gaussian variances gives the scale bound. For space we use many candidate atoms so that the direction of the perturbation can depend on the observation. We use this mixture again to prove the covariance lower bounds in Proposition~\ref{cor:dimCov} and the acceleration lower bound in Theorem~\ref{thm:acceleration}.

\subsection{Binary Inputs}\label{sec:binaryInputs}
For every $d$ and sufficiently large $L$, a binary input gives an event of probability greater than $e^{-L}$ on which
\[
 \rho_{1,\mathrm{sc}}(x)\lesssim L^{-1},\qquad \rho_{1,2}(x)\lesssim L^{-1/2},\qquad \rho_{1,\infty}(x)\lesssim(dL)^{-1/2}.
\]
Choose a diagonal direction so that a single pole gives both spatial bounds. Unequal prior weights make the posterior odds sensitive to the scale as well. Take $u=d^{-1/2}(1,\ldots,1)^\top$ and prior masses proportional to
$1,e^{L/2}$ at $0,\sqrt L\,u$, respectively. Restrict only the projection
$v=\sqrt L\,u^\top x$ by $|v|\le1$. Under the first atom $v\sim N(0,L)$, so its contribution to the event probability is at least
$c e^{-L/2}/\sqrt L>e^{-L}$ for large $L$, independently of $d$.
The complex posterior odds and the conditional mean are
\[
 \omega=\exp\!\left(\frac L2+\frac{\sqrt L\,u^\top z-L/2}{\zeta^2}\right),
 \qquad
 \mc(\zeta,z)=\frac1\zeta\left(z-\sqrt L\,u\frac{\omega}{1+\omega}\right).
\]
At $\omega=-1$ the singularity is genuine. At $\zeta=1$, take
$z=x+(\ii\pi-v)u/\sqrt L$. At $z=x$, take
$\zeta=\sqrt{(1-2v/L)/(1-2\ii\pi/L)}$ on the branch near one.
The displacements have the three stated sizes since $|\zeta-1|=O(1/L)$ for the scale perturbation and $\norm u_\infty=d^{-1/2}$ for the spatial perturbation. These bounds have the required orders whenever $L\ge d$ and $L$ is sufficiently large.

Any remaining bounded range of $d,L$ can be covered
by the equal prior on $\{-u,u\}$. The event $0<|u^\top x|\le3$ has
probability greater than $e^{-1}$. A spatial pole occurs at $u^\top z=\ii\pi/2$.
A scale pole satisfies $\zeta^2=2u^\top x/(\ii\pi)$, by the formula for
$\tanh(u^\top x/\zeta^2)$. Both distances are bounded by absolute constants
on this event. All three proposed radii are bounded below by a positive
constant on any fixed bounded range of $d,L$.

\subsection{A Pole in the Scale Variable}\label{sec:dimScale}
Consider $1\le L\le d$ for large $d$.
Fix a small absolute $\epsilon>0$, set $\tau=\epsilon\sqrt{L/d}$ and take
\[
 P=p_0\delta_0+(1-p_0)N(0,\tau I_d),\qquad
 \ell=\log\frac{1-p_0}{p_0}=
 \frac d2\left(\log(1+\tau)-\frac \tau{1+\tau}\right).
\]
These weights balance the two posterior probabilities when $\zeta=1$ and $\norm x^2=d$. The choice of $\tau$ trades off the prior mass of the atom against the sensitivity of the posterior odds to scale. The log prior odds are of order $d\tau^2=\epsilon^2 L$, whereas the derivative of the log posterior odds at balance has magnitude of order $d\tau=\epsilon\sqrt{dL}$.
Write $s=\norm x^2$ and take the branch of the logarithm real at $\zeta=1$.
The log odds of the Gaussian component against the atom are
\begin{equation}\label{eq:F}
 F(\zeta)=\ell-\frac d2\log(1+\tau/\zeta^2)
       +\frac{s\tau}{2\zeta^2(\zeta^2+\tau)} .
\end{equation}
We first locate a pole for each observation in the shell $|s-d|\le1/\tau$ and then show that $X_1$ lies in this shell with probability greater than $\delta$. For such $s$,
\[
 |F(1)|=\frac{\tau|s-d|}{2(1+\tau)}\le\frac12,\qquad
 F'(1)=-\frac{d\tau}{(1+\tau)^2}
       -\frac{(s-d)\tau(2+\tau)}{(1+\tau)^2}.
\]
Thus $|F'(1)|\asymp d\tau$ for large $d$, uniformly in $L$.
Since $s\le2d$ there, twice differentiating~\eqref{eq:F} gives
$\sup_{|\zeta-1|\le1/4}|F''(\zeta)|\le Cd\tau$.
The denominators stay bounded away from zero and the derivatives of
$\log(1+\tau/\zeta^2)$ are $O(\tau)$ on this disc.

Let $\zeta_0=1+(\ii\pi-F(1))/F'(1)$. On the circle
$|\zeta-\zeta_0|=1/(d\tau)$ the affine approximation to $F-\ii\pi$ has
modulus $|F'(1)|/(d\tau)\gtrsim1$ and the remainder is $O((d\tau)^{-1})$.
Since $d\tau\ge\epsilon\sqrt d$, Rouch\'e's theorem gives a solution
$F(\zeta_*)=\ii\pi$ within $O(1/(d\tau))$ of one. Direct conditioning yields
\[
 \mc(\zeta,x)=\frac{x}{\zeta}
 \frac{1+\bigl(\zeta^2/(\zeta^2+\tau)\bigr)e^{F(\zeta)}}
 {1+e^{F(\zeta)}}.
\]
This identity for real $\zeta$ gives a meromorphic extension on $|\zeta-1|<1/4$. At $\zeta_*$ the scalar numerator equals $\tau/(\zeta_*^2+\tau)\ne0$.
The shell excludes $x=0$ for large $d$, so the pole cannot cancel.

It remains to check the probability budget. The bound
$\ell\le d\tau^2/4$ follows by integrating $t/(1+t)^2\le t$ from zero to $\tau$.
The atom therefore has mass at least $\tfrac12 e^{-\epsilon^2L/4}$.
Conditional on this atom, $s\sim\chi_d^2$. The density of $\chi_d^2$ is
bounded below by $c/\sqrt d$ on $[d-\sqrt d,d+\sqrt d]$ for large $d$
by Stirling's formula. Restricting to the intersection with the shell yields
\[
 \Prob\{|\norm{X_1}^2-d|\le1/\tau\}
 \ge c\,e^{-\epsilon^2L/4}\min\{1,1/(\epsilon\sqrt L)\}.
\]
First restrict $\epsilon\le1/4$. The bound exceeds $e^{-L}$ for all
$L\ge L_0$ for an absolute $L_0$, uniformly in such $\epsilon$.
For $1\le L<L_0$, Chebyshev's inequality gives the lower bound
$\tfrac12 e^{-\epsilon^2 L_0/4}(1-2\epsilon^2L_0)$.
Choose $\epsilon$ so that this lower bound exceeds $e^{-1}$.
With $\epsilon$ fixed, take $d$ sufficiently large for the pole argument.

Consequently the scale quantile is at most $C/\sqrt{dL}$ in this range. Together with the binary inputs this gives the scale upper bound for every $d,L$.

\subsection{Spatial Poles for a Gaussian Component and Random Atoms}\label{sec:dimSpace}
For each sufficiently large $d$ and each $1\le L\le d$, we construct an input law with
\begin{equation}\label{eq:dimSpaceEvent}
 \rho_{1,2}(x)\le C H/\sqrt d,\qquad \rho_{1,\infty}(x)\le C H/d
\end{equation}
on the same set of probability greater than $\delta$. We seek an atom with posterior weight of order $(1+\delta\sqrt d)^{-1}$ at distance of order $\sqrt d$ from the posterior mean of the Gaussian component. The direction of the displacement can depend on which atom competes with the Gaussian component. To obtain a single input law, we choose the atoms at random and fix one realization only after averaging over observations.

Draw $N=\lceil 2^{d/2}\rceil$ independent vectors $Y_i\sim N(0,I_d)$,
and for a realization $\mathcal Y=(Y_1,\ldots,Y_N)$ put
\[
 P_{\mathcal Y}=\frac9{10}N(0,I_d)+\frac1{10N}\sum_{i=1}^N\delta_{Y_i}.
\]
Here $\varphi_v$ is the density of $N(0,vI_d)$. For fixed $x$, define
\[
 W(y;x)=\frac{\varphi_1(x-y)}{\varphi_2(x)}
 =2^{d/2}\exp\bigl(-\norm{x-y}^2/2+\norm x^2/4\bigr),
 \qquad W_i=W(Y_i;x).
\]
The noisy marginal density is
\begin{equation}\label{eq:mix}
 q_1^{\mathcal Y}(x)=\frac{\varphi_2(x)}{10}
 \left(9+\frac1N\sum_i W_i\right).
\end{equation}
Fix $x\in\mathcal X=\{x:|\norm x^2-2d|\le10\sqrt d\}$.
By Chebyshev's inequality, $\mathcal X$ has probability at least $0.92$ under $N(0,2I_d)$.
With $x$ fixed, we take probabilities over the random atoms. In Step~4 we integrate over $x$ to select a deterministic input law.
Let $\epsilon\in(0,1/4)$ be a new constant to be fixed below and put
\[
 \alpha=\frac{\epsilon}{1+\delta\sqrt d},\qquad
 p_*=\delta+d^{-1/2},\qquad
 A_i=\{N\alpha\le W_i\le 2N\alpha,\ 
            \norm{Y_i-x/2}_1\ge c_1d\}.
\]
By~\eqref{eq:mix}, the posterior odds of atom $i$ against the Gaussian component are $W_i/(9N)$. The $\ell_1$ constraint will give a direction with equal coordinate magnitudes along which these odds vary rapidly. The next two steps separate the likelihood of finding such an atom from the effect of the other atoms in that direction.

\noindent\textbf{1. Probability of a candidate atom.}\enspace
We claim that for some absolute $c_1,c_2,C_2>0$,
\begin{equation}\label{eq:candidate}
 c_2 p_*/\epsilon\le N\Prob(A_i)\le C_2 p_*/\epsilon
\end{equation}
uniformly over $x\in\mathcal X$ and $0<\delta\le e^{-1}$, for $d$ large
enough depending on $\epsilon$. The constants $c_2,C_2$ are independent of $\epsilon$.

Under the original law the event $A_i$ requires a very large likelihood ratio. To estimate its probability, we use this ratio to change measure. We have $\E W_i=1$, and the tilted law with density $W_i$ relative to
the original Gaussian law is $N(x/2,I_d/2)$. Under this law write
$Y_i=x/2+G/\sqrt2$ with $G\sim N(0,I_d)$. Then
\[
 \log W_i=\tfrac d2\log2+\tfrac18\norm x^2
             +\frac{x^\top G}{2\sqrt2}-\tfrac14\norm G^2 .
\]
For $x\in\mathcal X$, the mean of $\log W_i$ under this law is $(d/2)\log2+O(\sqrt d)$ and its standard deviation is of order $\sqrt d$. Choosing $N=\lceil 2^{d/2}\rceil$ therefore places $\log N$ within this range of fluctuations.
Let $g$ be the projection of $G$ onto $x/\norm x$, and
$V_\perp=\norm G^2-g^2$. These variables are independent and
$V_\perp\sim\chi^2_{d-1}$. Conditional on $g$, the likelihood restriction
is an interval for $V_\perp$ of length $4\log2$ whose right endpoint is
\[
 2d\log2-4\log N+\tfrac12\norm x^2
 +\sqrt2\,\norm x\,g-g^2-4\log\alpha.
\]
For $|g|\le1$ this entire interval lies within $C\sqrt d$ of $d-1$.
Indeed $|\log\alpha|\le|\log\epsilon|+\log(1+\sqrt d)$, which is at most
$\sqrt d$ once $d$ is large enough for the fixed $\epsilon$.
The constant $C$ is independent of $\epsilon$ since $\log N-(d/2)\log 2=O(1)$.

The $\chi_k^2$ density is
$f_k(v)=v^{k/2-1}e^{-v/2}/(2^{k/2}\Gamma(k/2))$ on $v>0$.
Stirling's formula gives $f_k(k)\asymp k^{-1/2}$.
On $|v-k|\le C'\sqrt k$,
\[
 \log\frac{f_k(v)}{f_k(k)}
 = (k/2-1)\log(1+(v-k)/k)-(v-k)/2=O_{C'}(1).
\]
The mode is at $k-2$ for $k>2$, giving the global upper bound
$C/\sqrt k$ for large $k$. Thus the tilted probability of the
likelihood restriction is between constant multiples of $d^{-1/2}$,
using $|g|\le1$ for the lower bound only.
In the original coordinate system, $\norm{Y_i-x/2}_1=\norm{G}_1/\sqrt2$.
For sufficiently small $c_1$ the lower tail at $c_1d$ is $O(e^{-cd})$
by a Chernoff bound on the independent absolute Gaussian coordinates.
Under the tilted law, the additional $\ell_1$ constraint thus reduces the probability by at most $O(e^{-cd})$, so $A_i$ still has probability of order $d^{-1/2}$.
Finally, on $A_i$ the reverse tilt $1/W_i$ lies between
$1/(2N\alpha)$ and $1/(N\alpha)$. Thus $N\Prob(A_i)\asymp1/(\alpha\sqrt d)=p_*/\epsilon$, proving~\eqref{eq:candidate}.

\noindent\textbf{2. Variation of the background.}\enspace
Let
\[
 u_i=d^{-1/2}\operatorname{sgn}(Y_i-x/2),\quad
 \lambda_i=u_i^\top(Y_i-x/2),\quad a_i=W_i/N .
\]
We have $\norm{u_i}=1$ and $\norm{u_i}_\infty=1/\sqrt d$. On $A_i$,
$a_i\in[\alpha,2\alpha]$ and $\lambda_i=\norm{Y_i-x/2}_1/\sqrt d\ge c_1\sqrt d$.
Since $W_i\ge N\alpha$ and $N\ge 2^{d/2}$, we have
$\norm{x-Y_i}^2\le \tfrac12\norm x^2-2\log\alpha\lesssim d$.
The triangle inequality and $\norm x\lesssim\sqrt d$ then give
$\lambda_i\le\norm{Y_i-x/2}\lesssim\sqrt d$.
Along $x+t u_i$ the likelihood ratio $W_j$ is multiplied by
$\exp(tu_i^\top(Y_j-x/2)-t^2/4)$. After removal of the nonvanishing
factor $\varphi_2(x+t u_i)e^{-t^2/4}/10$, the density in~\eqref{eq:mix}
becomes the entire function
\begin{equation}\label{eq:randomF}
 F_i(t)=B_i(t)+a_i e^{\lambda_i t},\qquad
 B_i(t)=9e^{t^2/4}+\frac1N\sum_{j\ne i} W_j e^{t u_i^\top(Y_j-x/2)}.
\end{equation}

The distinguished atom contributes a single exponential to~\eqref{eq:randomF}. To locate a zero by replacing $B_i(t)$ with $B_i(0)$, we need control of the background over a disc large enough to compensate for the candidate's small weight. For constants $M>10$ and $K_0>0$ let $\rho=K_0(1+\log d)/\sqrt d$ and
\[
 G_i=\left\{B_i(0)\le M,\quad
 \sup_{|t|\le\rho}|B_i(t)-B_i(0)|\le1\right\}.
\]
For each fixed index $i$, condition on $Y_i$. The other atoms retain their
original independent laws. For $j\ne i$ the tilt by $W_j$ gives
$u_i^\top(Y_j-x/2)\sim N(0,1/2)$ under the tilted law. Thus, for $\rho\le1$,
\[
 \E\left[W_j\sup_{|t|\le\rho}
 |e^{t u_i^\top(Y_j-x/2)}-1|\ \middle|\ Y_i\right]
 \le \rho\,\E[|G_0|e^{|G_0|}]\lesssim\rho,\qquad G_0\sim N(0,1/2).
\]
Summing with weights $1/N$ and adding the $O(\rho^2)$ change of the deterministic term bounds the conditional expected supremum of $|B_i(t)-B_i(0)|$ by $C\rho$. Since $\E[B_i(0)\mid Y_i]\le10$, Markov's inequality now gives
\begin{equation}\label{eq:failbackground}
 \Prob(G_i^c\mid Y_i)\le 10/M+C\rho .
\end{equation}

\noindent\textbf{3. Locating a pole.}\enspace
On $A_i\cap G_i$, the function $B_i(0)+a_i e^{\lambda_i t}$ has a zero at
\[
 t_0=\frac{\log(B_i(0)/a_i)+\ii\pi}{\lambda_i},
 \qquad
 |t_0|+\frac1{2\lambda_i}\le C_{M,\epsilon}\frac{H}{\sqrt d},
\]
where the bound follows from $9\le B_i(0)\le M$, $a_i\in[\alpha,2\alpha]$,
$\lambda_i\ge c_1\sqrt d$ and $\log(1+\delta\sqrt d)\le\log 2+H-1$.
For given $M$ and $\epsilon$, a sufficiently large $K_0$ ensures that the closed disc of radius $1/(2\lambda_i)$ about $t_0$ lies in $|t|\le\rho$. On its boundary, writing
$z=\lambda_i(t-t_0)$, we have $|z|=1/2$ and
\[
 |B_i(0)+a_i e^{\lambda_i t}|
 = B_i(0)|1-e^z|
 \ge 9\left(\tfrac12-\sum_{k\ge2}\frac{(1/2)^k}{k!}\right)>1 .
\]
On $G_i$ the change $|B_i(t)-B_i(0)|$ is at most one on the circle. Rouch\'e's theorem therefore gives a zero $t_*$ of $F_i$ inside.
The scalar projection $u_i^\top\mc(1,x+t u_i)$ of the noise predictor onto $u_i$ is the negative
logarithmic derivative of $q_1^{\mathcal Y}(x+t u_i)$, so $t_*$ is a pole.
Its distances in the two spatial norms are $|t_*|$ and $|t_*|/\sqrt d$.
These are the asserted upper bounds on the same event.

\noindent\textbf{4. Selection of a deterministic input distribution.}\enspace
We first choose the constants so that the background estimate holds on the disc used in Step~3.

Fix $\epsilon$ with $c_2/\epsilon\ge10$ in~\eqref{eq:candidate}.
Choose $\epsilon_1>0$ so that $C_2\epsilon_1/\epsilon\le1/10$.
Next choose $M\ge20/\epsilon_1$, then $K_0$ as in Step~3, and finally
$d$ large enough for Step~1, $C\rho\le\epsilon_1/2$ in
\eqref{eq:failbackground}, and $p_*\le0.4$. The threshold for $d$ is uniform in $x\in\mathcal X$ and $\delta\in(0,e^{-1}]$.

For fixed $x$ the $A_i$ are independent. The $G_i$ need not be.
Applying~\eqref{eq:failbackground} separately at each fixed index gives
\begin{align*}
 \Prob_{\mathcal Y}\left(\bigcup_i(A_i\cap G_i)\right)
 &\ge 1-(1-\Prob(A_1))^N
          -\sum_i\E\left[\mathbf1_{A_i}\Prob(G_i^c\mid Y_i)\right]\\
 &\ge 1-e^{-10p_*}-p_*/10>2p_*\ge 2\delta.
\end{align*}
The function $1-e^{-10p_*}-2.1p_*$ is concave, vanishes at zero and is positive at $0.4$.
Here $\Prob(G_i^c\mid Y_i)\le\epsilon_1$ and $A_i$ is measurable with respect to $Y_i$, so the sum is at most $\epsilon_1 N\Prob(A_1)\le p_*/10$.

To obtain a single deterministic input law from the probability bound at each fixed $x$, we use the Gaussian component of the noisy marginal density as a common lower bound. All events are jointly measurable in $(x,\mathcal Y)$, since the supremum
in $G_i$ can be taken over a countable dense subset of the disc.
If $E_{\mathcal Y}$ is the set of $x\in\mathcal X$ satisfying at least
one $A_i\cap G_i$, Tonelli's theorem and~\eqref{eq:mix} imply
\[
 \E_{\mathcal Y}\left[\int_{E_{\mathcal Y}} q_1^{\mathcal Y}(x)\dd x\right]
 \ge \frac9{10}\int_{\mathcal X}
       \Prob_{\mathcal Y}(x\in E_{\mathcal Y})\,\varphi_2(x)\dd x
 > \frac9{10}\cdot0.92\cdot2\delta>\delta.
\]
Hence there is a deterministic realization $\mathcal Y$ for which
$\int_{E_{\mathcal Y}}q_1^{\mathcal Y}(x)\dd x>\delta$.
Both bounds in~\eqref{eq:dimSpaceEvent} hold throughout $E_{\mathcal Y}$.
Since $d\le D\le2d$ here, this completes the proof of Theorem~\ref{thm:dim}.

\subsection{Matching Lower Bounds for Posterior Covariance}\label{sec:covLower}
For the covariance lower bound the posterior weights of the selected atom and the Gaussian component need to be comparable at the real observation, before any complex displacement. This occurs when $\delta\sqrt d=1$.

Choose an absolute $d_0\ge e^2$ so that the construction in Appendix~\ref{sec:dimSpace} applies for all $d\ge d_0$ and $1\le L\le d$. In this range take $\delta=d^{-1/2}$, so $\alpha=\epsilon/2$.
For Corollary~\ref{cor:scoreLip} we also need a bound on the second moment
of the selected input. Let $A(\mathcal Y)=\int_{E_{\mathcal Y}}q_1^{\mathcal Y}(x)\dd x$
and $B(\mathcal Y)=N^{-1}\sum_{i=1}^N\norm{Y_i}^2$.
The last estimate in Appendix~\ref{sec:dimSpace} gives
$\E_{\mathcal Y}A(\mathcal Y)>\tfrac32\delta$.
Since $NB(\mathcal Y)\sim\chi^2_{Nd}$, Chebyshev's inequality gives
$\Prob_{\mathcal Y}\{B(\mathcal Y)>2d\}\le 2/(Nd)$.
As $A(\mathcal Y)\le1$,
\[
 \E_{\mathcal Y}\bigl[A(\mathcal Y)\ind_{\{B(\mathcal Y)\le2d\}}\bigr]
 >\frac32\delta-\frac{2}{Nd}>\delta
\]
after increasing $d_0$ if necessary. Fix a realization with
$A(\mathcal Y)>\delta$ and $B(\mathcal Y)\le2d$. Its input law satisfies
$\E_{P_{\mathcal Y}}\norm Y^2=0.9d+0.1B(\mathcal Y)\le1.1d$.

For each $x\in E_{\mathcal Y}$ choose an index $i$ for which $A_i\cap G_i$ holds. By~\eqref{eq:mix} and~\eqref{eq:randomF}, the posterior probabilities of the Gaussian component and atom $i$ are
\[
 p_{\mathrm G}=\frac9{B_i(0)+a_i},\qquad p_i=\frac{a_i}{B_i(0)+a_i}.
\]
Since $B_i(0)\le M$ and $a_i\in[\epsilon/2,\epsilon]$, we have
$p_{\mathrm G}p_i\ge 9\epsilon/[2(M+\epsilon)^2]$.
The conditional mean of $Y$ within the Gaussian component is $x/2$. The variance of the conditional component means in direction $u_i$ is a sum over unordered pairs, with each squared difference weighted by the product of the two probabilities. Keeping just this pair and using the law of total variance gives
\[
 u_i^\top\Sigma_1(x)u_i
 =\operatorname{Var}(u_i^\top Y\mid X_1=x)
 \ge p_{\mathrm G}p_i\bigl(u_i^\top(Y_i-x/2)\bigr)^2
 \ge \frac{9\epsilon c_1^2}{2(M+\epsilon)^2}\,d .
\]
For $d<d_0$, taking $Y\sim N(0,I_d)$ gives $\Sigma_1(x)=I_d/2$ everywhere. Thus with the absolute constant
\[
 c_0=\min\left\{\frac{9\epsilon c_1^2}{2(M+\epsilon)^2},\frac1{2d_0}\right\},
\]
the event $\{\norm{\Sigma_1(X_1)}_{\op}\ge c_0d\}$ has probability at least $d^{-1/2}$ in every dimension. On this event $\norm{\Sigma_1(X_1)}_F^2\ge c_0^2d^2$, so the expectation is at least $c_0^2d^{3/2}$. Rescaling the input by $\sigma$ leaves the posterior covariance of the noise unchanged at the corresponding observations. This proves Proposition~\ref{cor:dimCov}.

\subsection{A Matching Lower Bound for the PF-ODE Acceleration}\label{sec:accLower}

The covariance construction in Appendix~\ref{sec:covLower} places an atom far from the posterior mean of the Gaussian component. For acceleration we also need the posterior mean of the noise to have a large projection along this separation.

Take $\sigma=1$ and use the random input $P_{\mathcal Y}$, likelihood ratios $W_i$ and shell $\mathcal X$ of Appendix~\ref{sec:dimSpace}. Write $m(x)=\mc(1,x)$ and $\Sigma(x)=\Sigma_1(x)$ for this input. We prove that for all sufficiently large $d$ there is a deterministic realization with $\E_{P_{\mathcal Y}}\norm Y^2\le1.1d$ for which
\begin{equation}\label{eq:accEvent}
 \Prob_{P_{\mathcal Y}}\bigl\{m(X_1)^\top\Sigma(X_1)m(X_1)\ge cd^2,\
                   \norm{m(X_1)}\le2\sqrt d\bigr\}\ge c/\sqrt d .
\end{equation}
All constants below are absolute. Until the last step, fix $x\in\mathcal X$ and take probabilities over the random atoms.

\noindent\textbf{1. Selecting a direction.}\enspace
Within the Gaussian component, the posterior mean of $Y$ given $X_1=x$ is $x/2$. Set $a_i=W_i/N$, $D_i=Y_i-x/2$ and $e_i=D_i/\norm{D_i}$, taking a fixed unit vector when $D_i=0$. Use the candidate event
\[
 A_i^{\rm acc}=\{1\le a_i\le2,\ \norm{D_i}\ge\sqrt d/2,\
                       \abs{x^\top D_i}\le2\sqrt d\}.
\]
The last two conditions give $e_i^\top D_i\ge\sqrt d/2$ and $\abs{e_i^\top x/2}\le2$. The likelihood condition and the bound on the other atoms' total weight in step~2 keep the posterior mass of atom $i$ bounded away from zero. Thus, for large $d$, the projection of $x/2$ cannot cancel the atom's weighted displacement along $e_i$.

We claim that $\Prob_{\mathcal Y}(A_i^{\rm acc})\asymp 1/(N\sqrt d)$ uniformly on the shell. Under the tilt by $W_i$, write $D_i=G/\sqrt2$ with $G\sim N(0,I_d)$, and let $g=x^\top G/\norm x$. As in step~1 of Appendix~\ref{sec:dimSpace}, conditional on $g$, the likelihood restriction puts $\norm G^2-g^2\sim\chi^2_{d-1}$ in an interval of length $4\log2$ with right endpoint
\[
 2d\log2-4\log N+\tfrac12\norm x^2+\sqrt2\,\norm x\,g-g^2.
\]
For $\abs g\le1$, the interval lies within $C\sqrt d$ of $d-1$, uniformly over $x\in\mathcal X$. Throughout this interval,
\[
 \norm{D_i}^2=\tfrac12\norm G^2=d/2+O(\sqrt d),
 \qquad
 \abs{x^\top D_i}=\norm x\abs g/\sqrt2\le\sqrt{d+5\sqrt d}.
\]
Thus both displacement constraints hold for large $d$. The $\chi^2_{d-1}$ density is comparable to $d^{-1/2}$ on the interval, and the event $\{\abs g\le1\}$ has constant probability under the tilt. This gives a tilted probability of at least $c/\sqrt d$ for $A_i^{\rm acc}$. The global density maximum gives the matching upper bound for all $g$. Since $1/(2N)\le1/W_i\le1/N$ on $A_i^{\rm acc}$, reversing the tilt proves the claim.

\noindent\textbf{2. Controlling the other atoms.}\enspace
We bound both their total weight and their contribution to the projected mean by
\[
 H_i=\sum_{j\ne i}a_j(1+\abs{e_i^\top D_j}).
\]
Conditional on $Y_i$, the direction $e_i$ is fixed and each remaining atom retains its original law. Tilting the $j$th atom by $W_j$ makes $e_i^\top D_j$ a centered Gaussian of variance $1/2$. Hence
\[
 \E_{\mathcal Y}[H_i\mid Y_i]=\frac{N-1}{N}(1+1/\sqrt\pi)<2.
\]
Given $Y_i$, Markov's inequality bounds the probability of $H_i>8$ by $1/4$. Independence of the atoms bounds the conditional probability of another candidate by $(N-1)\Prob_{\mathcal Y}(A_1^{\rm acc})\le C/\sqrt d$. Define
\[
 \mathcal G_i=A_i^{\rm acc}\cap\{H_i\le8\}\cap\bigcap_{j\ne i}(A_j^{\rm acc})^c.
\]
Since $A_i^{\rm acc}$ is determined by $Y_i$, a conditional union bound gives
\[
 \Prob_{\mathcal Y}(\mathcal G_i\mid Y_i)
 \ge \ind_{A_i^{\rm acc}}\left(1-\frac14-\frac C{\sqrt d}\right).
\]
For large $d$, the factor in parentheses is at least $1/2$. Taking expectations and using disjointness, we obtain
\[
 \Prob_{\mathcal Y}\Bigl(\bigcup_i\mathcal G_i\Bigr)
 =\sum_i\Prob_{\mathcal Y}(\mathcal G_i)
 \ge \tfrac12 N\Prob_{\mathcal Y}(A_1^{\rm acc})\gtrsim d^{-1/2}.
\]

\noindent\textbf{3. Projecting the posterior mean.}\enspace
On $\mathcal G_i$, the normalizing factor $B_i(0)+a_i=9+\sum_j a_j$ from~\eqref{eq:randomF} lies in $[10,19]$. The posterior masses are $p_{\rm G}=9/(B_i(0)+a_i)$ for the Gaussian component and $p_j=a_j/(B_i(0)+a_i)$ for atom $j$. Since $Z=X_1-Y$, we have
\[
 m(x)=x-\E[Y\mid X_1=x]=x/2-\sum_j p_jD_j.
\]
Consequently
\[
 \abs{e_i^\top m(x)}
 \ge p_i\norm{D_i}-\frac{\abs{x^\top D_i}}{2\norm{D_i}}-\frac{H_i}{B_i(0)+a_i}
 \ge\frac{\sqrt d}{38}-2-\frac8{10}\gtrsim\sqrt d
\]
for sufficiently large $d$. Since $\Sigma(x)=\Cov(Y\mid X_1=x)$, we can apply the pairwise variance formula of Appendix~\ref{sec:covLower} to $m(x)^\top Y$. Keeping the Gaussian component and atom $i$ gives
\[
 m(x)^\top\Sigma(x)m(x)
 \ge p_{\rm G}p_i\norm{D_i}^2\abs{e_i^\top m(x)}^2\gtrsim d^2 .
\]

\noindent\textbf{4. Fixing the input law.}\enspace
Let $E_{\mathcal Y}^{\rm acc}$ consist of $x\in\mathcal X$ for which some $\mathcal G_i$ holds. The defining inequalities are jointly Borel in the observation and the atoms. By Tonelli's theorem and the common density lower bound in~\eqref{eq:mix},
\[
 \E_{\mathcal Y}\int_{E_{\mathcal Y}^{\rm acc}} q_1^{\mathcal Y}(x)\dd x
 \ge 0.9\int_{\mathcal X}\Prob_{\mathcal Y}(x\in E_{\mathcal Y}^{\rm acc})\varphi_2(x)\dd x
 \gtrsim d^{-1/2}.
\]
As in Appendix~\ref{sec:covLower}, excluding realizations with $N^{-1}\sum_i\norm{Y_i}^2>2d$ costs at most $2/(Nd)$. We can therefore fix one input law with second moment at most $1.1d$ and $\Prob_{P_{\mathcal Y}}(X_1\in E_{\mathcal Y}^{\rm acc})\gtrsim d^{-1/2}$. For this law conditional Jensen gives
$\E_{P_{\mathcal Y}}\exp(\norm{m(X_1)}^2/4)\le 2^{d/2}$.
Removing observations with $\norm{m(X_1)}>2\sqrt d$ costs at most $2^{d/2}e^{-d}=o(d^{-1/2})$, proving~\eqref{eq:accEvent}.

\section{Posterior Competition Along Reverse Trajectories}\label{sec:pathCode}

We first locate the transition from a diffuse posterior to a dominant codeword. We then estimate the probability of posterior competition at each scale near the transition and use continuity to locate a common center for the large Jacobian and the two small spatial radii.

\subsection{A Symmetric Codebook and Its Decoding Threshold}\label{sec:decodingThreshold}

By symmetry we can fix the transmitted codeword to study the decoding threshold. The resulting Gaussian law also lets us apply Gaussian isoperimetry in Appendix~\ref{sec:transitionWidth}.

For sufficiently large $d$, let $k=\lfloor d/(32\log 2)\rfloor$. There is a set $\mathcal W_d\subset\{-1,1\}^d$ of $M=2^k$ vectors, closed under coordinatewise multiplication, with
\begin{equation}\label{eq:codeDistance}
 \norm{w-w'}^2\ge d\qquad\text{for all distinct } w,w'\in\mathcal W_d .
\end{equation}
Indeed, take a $d\times k$ matrix over the binary field with independent uniform entries. For each nonzero message, the image has independent uniform bits, so its Hamming weight is below $d/4$ with probability at most $e^{-d/8}$ by Hoeffding's inequality. Since $2^k e^{-d/8}=o(1)$, we can fix a matrix for which all nonzero messages have weight at least $d/4$ after encoding. The map is injective. Applying $b\mapsto(-1)^b$ to each bit gives the group and the separation in~\eqref{eq:codeDistance} by linearity.

Let $W$ be uniform on this fixed codebook and let $Z\sim N(0,I_d)$ be independent of $W$. At signal amplitude $\tau>0$ write $V_\tau=\tau W+Z$. All codewords have norm $\sqrt d$, so the posterior weights and their maximum are
\[
 \pi_\tau(w\mid v)=
 \frac{\exp(\tau w^\top v)}{\sum_{w'\in\mathcal W_d}\exp(\tau {w'}^\top v)},
 \qquad
 A_\tau(v)=\max_{w\in\mathcal W_d}\pi_\tau(w\mid v).
\]
For each $w\in\mathcal W_d$, the orthogonal map $D_w=\operatorname{diag}(w)$ permutes the codebook and sends $w$ to $w_0=(1,\ldots,1)^\top$. Since $\pi_\tau(u\mid D_wv)=\pi_\tau(D_wu\mid v)$, we have $A_\tau(D_wv)=A_\tau(v)$. Conditional on $W=w$, the transformed observation $D_wV_\tau$ has law $N(\tau w_0,I_d)$. Thus the conditional law of $A_\tau(V_\tau)$ is the same for every transmitted codeword and equals its unconditional law.

The maximum a posteriori decoder has success probability $\E A_\tau(V_\tau)$, which by symmetry equals its success probability conditional on $W=w_0$. In this case, up to ties of probability zero, decoding succeeds exactly when the log odds $\tau Z^\top(w-w_0)-\tau^2\norm{w-w_0}^2/2$ are nonpositive for every $w\ne w_0$. Hence
\begin{equation}\label{eq:mapThreshold}
 \E A_\tau(V_\tau)=\Prob\{B_d(Z)\le\tau\},\qquad
 B_d(z)=\max_{w\in\mathcal W_d\setminus\{w_0\}}\frac{2z^\top(w-w_0)}{\norm{w-w_0}^2}.
\end{equation}
Concentration of the decoding threshold $B_d(Z)$ localizes the transition near its mean. By~\eqref{eq:codeDistance}, each linear function in the maximum is $2/\sqrt d$-Lipschitz, and hence so is $B_d$. Gaussian concentration about $b_d=\E B_d(Z)$ gives, for $h>0$,
\begin{equation}\label{eq:mapConcentration}
 \Prob\{\abs{B_d(Z)-b_d}\ge h\}\le2e^{-dh^2/8}.
\end{equation}

We next bound $b_d$ away from zero and infinity. At $\tau_0=1/512$, on $\{\norm Z\le2\sqrt d\}$ the log odds between any two codewords are at most $2\tau_0(\tau_0+2)d$ in absolute value. Hence
\[
 A_{\tau_0}(V_{\tau_0})\le M^{-1}e^{2\tau_0(\tau_0+2)d}=o(1),
\]
since $2\tau_0(\tau_0+2)<1/32$. The event has probability tending to one, so $\E A_{\tau_0}(V_{\tau_0})\to0$. At $\tau=2$, the Gaussian tail bound and~\eqref{eq:codeDistance} give
$\Prob\{B_d(Z)>2\}\le M e^{-d/2}=o(1)$.
By~\eqref{eq:mapThreshold}, $\Prob\{\tau_0<B_d(Z)\le2\}\to1$. If $b_d$ were outside $[\tau_0/2,3]$, this event would require $\abs{B_d(Z)-b_d}\ge\tau_0/2$, whose probability tends to zero by~\eqref{eq:mapConcentration}. Thus $\tau_0/2\le b_d\le3$ for all sufficiently large $d$.

\subsection{Placing the Transition Inside the Noise Interval}

To place the mean decoding threshold at the geometric midpoint $\sigma_c=\sqrt{\sigma_-\sigma_+}$, set $\alpha_d=b_d\sigma_c$. Let $P_d$ be the law of $Y=\alpha_d W$. At noise level $\sigma$ the normalized observation $X_\sigma/\sigma$ has the law of $V_\tau$ with $\tau=\alpha_d/\sigma$. Thus $\pi_\tau(w\mid x/\sigma)$ is the posterior mass of $\alpha_dw$ at $x$. In particular,
\begin{equation}\label{eq:codeCov}
 \Sigma_\sigma(x)=\tau^2\Cov(W\mid V_\tau=x/\sigma).
\end{equation}
To keep the amplitude between positive absolute constants even on a long interval, put
\[
 \beta=\min\{2,\sqrt{\sigma_+/\sigma_-}\},\qquad
 \tau_1=b_d/\beta,\qquad \tau_2=b_d\beta .
\]
Then $[\tau_1,\tau_2]\subset[\alpha_d/\sigma_+,\alpha_d/\sigma_-]$ and $\tau_0/4\le\tau_1<\tau_2\le6$.

Both amplitudes are separated from $b_d$ by at least $\kappa_{\mathcal I}=(\tau_0/2)(1-1/\beta)>0$, independently of $d$ for fixed $\mathcal I$. By~\eqref{eq:mapThreshold} and~\eqref{eq:mapConcentration},
\[
 \E A_{\tau_1}(V_{\tau_1})+\E[1-A_{\tau_2}(V_{\tau_2})]
 =\Prob\{B_d(Z)\notin(\tau_1,\tau_2]\}
 \le 2e^{-d\kappa_{\mathcal I}^2/8}.
\]
For any coupling $(v_\tau)$ with the same one-time marginals as $(V_\tau)$, Markov's inequality and a union bound give
\begin{equation}\label{eq:posteriorCross}
 \Prob\{A_{\tau_1}(v_{\tau_1})<1/4,\ A_{\tau_2}(v_{\tau_2})>3/4\}
 \ge 1-8e^{-d\kappa_{\mathcal I}^2/8}.
\end{equation}

At any center $v=x/\sigma$ with $p=A_\tau(v)\in[1/4,3/4]$, let $w_*$ attain this maximum and put $u=w_*/\sqrt d$. For every other codeword,
\[
 u^\top(w_*-w)=\frac{\norm{w_*-w}^2}{2\sqrt d}\ge\frac{\sqrt d}{2}.
\]
Splitting the posterior according to whether $W=w_*$ gives
\begin{equation}\label{eq:codeVariance}
 \operatorname{Var}(u^\top W\mid V_\tau=v)\ge p(1-p)d/4\ge 3d/64 .
\end{equation}
For such a center with $\tau\in[\tau_1,\tau_2]$, equation~\eqref{eq:codeCov} gives
$\norm{J_\sigma(x)}_{\op}\ge (3/64)(\tau_0/4)^2d-1\ge c_*d$
for an absolute $c_*>0$ and all sufficiently large $d$.

\subsection{Transition Width and Expected Occupation Time}\label{sec:transitionWidth}

We now derive a uniform lower bound on $\Prob\{A_\tau(V_\tau)\in[1/4,3/4]\}$ for amplitudes $\tau$ near $b_d$.

\noindent\textbf{Two regions of positive probability.}
In the coordinates $G_\tau=\tau V_\tau$, the posterior weights are $\pi_w(g)=\exp(w^\top g)/\sum_{u\in\mathcal W_d}\exp(u^\top g)$. Put $A(g)=\max_w\pi_w(g)$, so $A(G_\tau)=A_\tau(V_\tau)$.

By Appendix~\ref{sec:decodingThreshold}, conditioning on $W=w_0$ preserves the law of $A(G_\tau)$. Thus we evaluate $A$, defined using the uniform prior, under the conditional Gaussian law $\mu_\tau=N(\tau^2w_0,\tau^2I_d)$ of $G_\tau$. Define the fixed regions
\[
 E_-=\{A<1/4\},\qquad \mathcal C=\{1/4\le A\le3/4\},\qquad E_+=\{A>3/4\}
\]
and write $p_-(\tau)=\mu_\tau(E_-)$.

Take $K=8$, $\tau_d^\pm=b_d\pm K/\sqrt d$ and $\mathcal J_d=[\tau_d^-,\tau_d^+]$. Since $b_d\le3$, for $K/\sqrt d\le\min\{\kappa_{\mathcal I},1\}$ we have $\mathcal J_d\subset[\tau_1,\tau_2]\cap[m,4]$ with $m=\tau_0/4$. By~\eqref{eq:mapThreshold} and~\eqref{eq:mapConcentration},
\[
 \E A(G_{\tau_d^-})+\E[1-A(G_{\tau_d^+})]\le 2e^{-K^2/8}.
\]
Markov's inequality gives $\min\{\mu_{\tau_d^-}(E_-),\mu_{\tau_d^+}(E_+)\}\ge p_0:=1-8e^{-K^2/8}>3/4$.

To transfer these bounds across $\mathcal J_d$, take $s,t\in\mathcal J_d$. Since $\norm{w_0}^2=d$,
\begin{equation}\label{eq:codeKL}
 D_{\rm KL}(\mu_s\Vert\mu_t)
 =\frac d2\left[\frac{s^2}{t^2}-1-\log\frac{s^2}{t^2}
                    +\frac{(s^2-t^2)^2}{t^2}\right]
 \le C_m d(s-t)^2\le 4C_mK^2.
\end{equation}
The function $u^2-1-2\log u$ vanishes to second order at $1$ and has bounded second derivative on $[m/4,4/m]$. Across the window, $(s-t)^2\le 4K^2/d$ offsets the factor $d$ in the KL divergence.

For $\mu_s(E)>0$, data processing for $\ind_E$ and the binary entropy bound give
\[
 \mu_s(E)\log\frac1{\mu_t(E)}\le D_{\rm KL}(\mu_s\Vert\mu_t)+\log 2.
\]
Fix any $t\in\mathcal J_d$. Apply this inequality to $E_-$ with $s=\tau_d^-$ and to $E_+$ with $s=\tau_d^+$. In both cases $\mu_s(E)\ge p_0$, so~\eqref{eq:codeKL} gives $\mu_t(E)\ge c_0:=\exp(-(4C_mK^2+\log 2)/p_0)$. Since $E_-$ and $E_+$ are disjoint, $p_-(t)\in[c_0,1-c_0]$ throughout the window.

\noindent\textbf{Gaussian mass between the two regions.}
For every codeword $w$,
\[
 \norm{\nabla\pi_w(g)}
 =\pi_w(g)\left\|\sum_{u\ne w}\pi_u(g)(w-u)\right\|
 \le 2\sqrt d\,\pi_w(g)(1-\pi_w(g))\le\frac{\sqrt d}{2}.
\]
The maximum $A$ inherits this Lipschitz bound, so $\dist(E_-,E_+)\ge1/\sqrt d$. For $t\in\mathcal J_d$, enlarge $E_-$ to $E_-^\varepsilon=\{g:\dist(g,E_-)<\varepsilon\}$ with $\varepsilon=t/(4\sqrt d)$. Since $t\le4$, the open enlargement cannot reach $E_+$. All the additional mass therefore lies in $\mathcal C$.

Since both regions have Gaussian probability at least $c_0$, Gaussian isoperimetry converts their separation into a lower bound on the probability of posterior competition. Standardizing $g$ to $(g-t^2w_0)/t$ gives the same radius $\varepsilon/t=1/(4\sqrt d)$ at every $t$. Writing $\Phi$ and $\varphi$ for the standard normal distribution function and density, we obtain from \citet[Theorem~3.1]{borell1975brunn}
\begin{equation}\label{eq:transitionMass}
 \begin{aligned}
 \mu_t(\mathcal C)
 &\ge\mu_t(E_-^\varepsilon)-p_-(t)\\
 &\ge\Phi\bigl(\Phi^{-1}(p_-(t))+\varepsilon/t\bigr)-p_-(t)
 =\int_0^{1/(4\sqrt d)}\varphi\bigl(\Phi^{-1}(p_-(t))+v\bigr)\dd v .
 \end{aligned}
\end{equation}
Thus for every $t\in\mathcal J_d$ the Jacobian estimate following~\eqref{eq:codeVariance} yields
\[
 p_{P_d,c_*}(\alpha_d/t)\ge\mu_t(\mathcal C)\ge\eta_*/\sqrt d,
 \qquad \eta_*=\tfrac14\varphi\bigl(\abs{\Phi^{-1}(c_0)}+1/4\bigr)>0 .
\]
The constants are absolute. Only the dimension threshold depends on $\mathcal I$. The map $t\mapsto\log(\alpha_d/t)$ sends $b_d$ to $\log\sigma_c$ and its derivative has magnitude $1/t\ge1/4$. Hence the image of $\mathcal J_d$ contains the interval of half-width $a_*/\sqrt d$ about $\log\sigma_c$ for $a_*=K/4$. For $0<c\le c_*$ and $0<\eta\le\eta_*$, this interval lies in $S_{P_d,c,\eta}$, giving $|S_{P_d,c,\eta}|\ge2a_*/\sqrt d$.

\noindent\textbf{An explicit occupation time bound.}
Integrating over the window gives a lower bound of order $d^{-1}$ with a constant depending on $c_0$. To avoid this dependence, we use Pinsker's inequality to locate a subinterval on which $E_-$ and its complement each have probability at least $1/4$. For $s<t$ in $\mathcal J_d$, put $h=\log(t/s)$. By~\eqref{eq:codeKL},
\[
 D_{\rm KL}(\mu_s\Vert\mu_t)
 =\frac d2\bigl[e^{-2h}-1+2h+t^2(1-e^{-2h})^2\bigr]\le33dh^2,
\]
since $e^{-2h}-1+2h\le2h^2$, $1-e^{-2h}\le2h$ and $t\le4$. Pinsker's inequality gives
\[
 \abs{p_-(s)-p_-(t)}\le\sqrt{33d/2}\,\abs{\log s-\log t}.
\]
On $\log\mathcal J_d$, $p_-(e^u)$ starts above $3/4$ and ends below $1/4$. Let $u_2$ be its first crossing of $1/4$ and $u_1$ its last crossing of $3/4$ before $u_2$. By continuity it stays in $[1/4,3/4]$ on $\mathcal B_d=[u_1,u_2]$. Hence $\sqrt{33d/2}\,|\mathcal B_d|\ge1/2$, or $|\mathcal B_d|\ge 1/\sqrt{66d}$.

For $u\in\mathcal B_d$, $\abs{\Phi^{-1}(p_-(e^u))}\le\Phi^{-1}(3/4)<3/4$. The integrand in~\eqref{eq:transitionMass} is then at least $\varphi(1)>1/5$, so $\mu_{e^u}(\mathcal C)\ge1/(20\sqrt d)$. In the occupation-time identity~\eqref{eq:occupationUpper}, set $u=\log(\alpha_d/\sigma)$ and reverse the limits of integration. Restricting the integral to $\mathcal B_d$ gives the following lower bound for either exact process and $0<c\le c_*$.
\[
 \E_{P_d}T_{c,d}
 \ge\int_{\mathcal B_d}p_{P_d,c}(\alpha_de^{-u})\dd u
 \ge\frac{|\mathcal B_d|}{20\sqrt d}
 \ge\frac1{20\sqrt{66}\,d}.
\]
The bounds for $|S_{P_d,c,\eta}|$ and $\E_{P_d}T_{c,d}$ match the orders in Section~\ref{sec:covAcross}.

\subsection{A Common Center for the Jacobian and Both Spatial Radii}\label{sec:commonCenter}

We first relate the variance of a bounded scalar variable to the nearest complex zero of its moment generating function.

\begin{lemma}\label{lem:varianceZero}
If $\abs T\le B$ almost surely and $\operatorname{Var}(T)=v>0$, then $F(z)=\E e^{zT}$ has a zero with $\abs z\le 4B/v$.
\end{lemma}
\begin{proof}
Suppose $F$ has no zeros on $\abs z<R$. It admits a holomorphic logarithm $G$ there with $G(0)=0$. Since $\operatorname{Re}G(z)\le B\abs z$, the function $h(w)=1-G(Rw)/(BR)$ has positive real part on the unit disc and $h(0)=1$. The Carath\'eodory coefficient estimate bounds the absolute value of its quadratic coefficient by $2$. Indeed, on $\abs w=r<1$ the second Fourier coefficient of $\operatorname{Re}h$ is $r^2/2$ times the quadratic coefficient of $h$, and its modulus is at most the mean of $\operatorname{Re}h$, which is one. Letting $r\uparrow1$ proves the estimate. Thus
\[
 \frac{R}{2B}\abs{G''(0)}\le2,\qquad
 G''(0)=F''(0)-F'(0)^2=v .
\]
Every such $R$ is at most $4B/v$. Since $F$ is entire and $F(0)=1$, its nearest zero exists and obeys the claimed bound.
\end{proof}

\noindent\textbf{Completion of the proof of Proposition~\ref{prop:pathHit}.}
For either exact trajectory, take~$v_\tau=X_{\alpha_d/\tau}/(\alpha_d/\tau)$. The function $\tau\mapsto A_\tau(v_\tau)$ is continuous, being the maximum of finitely many continuous functions along a continuous path. On the event in~\eqref{eq:posteriorCross} it therefore takes the value $1/2$. Fix any such point and write $\sigma=\alpha_d/\tau$, $x=X_\sigma$. We evaluate the posterior kernel of Section~\ref{sec:model} at this center. All the estimates below are pointwise in $(\sigma,x)$.

With $w_*$ and $u$ as in~\eqref{eq:codeVariance}, the posterior variable $T=u^\top W/\sqrt d$ equals one with probability $1/2$ and is at most $1/2$ otherwise. Thus $\abs T\le1$ and $\operatorname{Var}_{\sigma,x}(T)\ge1/16$. By Lemma~\ref{lem:varianceZero}, $\E_{\sigma,x}e^{zT}$ vanishes for some $\abs z\le64$. Since $Y=\alpha_d W$, equation~\eqref{eq:partition} gives
\[
 \frac{\Zs\bigl(x+\sigma^2zu/(\alpha_d\sqrt d)\bigr)}{\Zs(x)}
 =\E_{\sigma,x}e^{zT}.
\]
By Lemma~\ref{lem:radius} even a multiple zero obstructs extension. Since $\norm u=1$ and $\norm u_\infty=d^{-1/2}$, the same zero gives
\[
 \frac{\rho_{\sigma,2}(x)}{\sigma}\le\frac{64}{\tau\sqrt d},
 \qquad
 \frac{\rho_{\sigma,\infty}(x)}{\sigma}\le\frac{64}{\tau d}.
\]
At this center $\tau\ge\tau_0/4$, and~\eqref{eq:codeCov} and~\eqref{eq:codeVariance} give the Jacobian bound. This proves~\eqref{eq:simultaneousHit}. \hfill$\square$

\subsection{Occupation and Hitting Bounds for Wang and Zhang's Construction}\label{sec:wzCrossing}
Let $W\sim P$ be uniform on the codebook of sign vectors in the proof of \citet[Proposition~A.1]{wang2026query} and set $\sigma=1/t$. For this codebook, let $A_t(v)$ denote the largest posterior mass at observation $v$. Given $tW+Z$, write $Q_t$ for the posterior mass of the transmitted codeword and abbreviate $A_t(tW+Z)$ to $A_t$.

\noindent\textbf{Expected occupation time.}
Wang and Zhang vary $t$ while keeping $W$ and $Z$ fixed. With probability tending to one, their Lipschitz estimate gives a random subinterval of $[1/512,2]$ of length at least $1/(24d)$ on which $1/4\le Q_t\le3/4$. The codewords have equal norms, and each competitor $w$ satisfies
\[
 (W/\sqrt d)^\top(W-w)=\frac{\norm{W-w}^2}{2\sqrt d}\ge\frac{\sqrt d}{2}.
\]
Splitting the posterior into its mass at $W$ and the remaining mass gives a variance of at least $Q_t(1-Q_t)d/4$ in the direction $W/\sqrt d$. At $x=W+Z/t$, the Jacobian $D_xM_{1/t}(x)$ of the posterior mean is $t^2\Cov(W\mid tW+Z)$ and $J_{1/t}(x)$ is this matrix minus $I_d$. Since $t\ge1/512$, we have $\norm{J_{1/t}(x)}_{\op}\ge c_1d$ throughout the subinterval for some absolute $c_1>0$ and all large $d$.

At each $\sigma=1/t$, the observation $W+Z/t$ has the same law as $X_\sigma$ under either exact process. Thus Tonelli's theorem and $\dd\log\sigma=-\dd t/t$ give, on $\mathcal I=[1/2,512]$,
\[
 \E_P T_{c_1,d}
 =\E\int_{1/512}^{2}\ind_{\{\norm{J_{1/t}(W+Z/t)}_{\op}\ge c_1d\}}\frac{\dd t}{t}
 \gtrsim d^{-1}.
\]

\noindent\textbf{Hitting probability.}
To transfer the crossing to either exact process, we use the endpoint marginals. With probability tending to one, $Q_{1/512}<1/4$ and $Q_2>3/4$. Given \mbox{$tW+Z$}, the transmitted codeword has probability at least $A_t$ of being a posterior maximizer. Hence
$\Prob(A_t\ge1/2)\le2\Prob(Q_t\ge1/2)$, while $A_t\ge Q_t$ pointwise. The endpoint marginals therefore place the largest posterior mass below $1/2$ at $\sigma=512$ and above $1/2$ at $\sigma=1/2$, simultaneously with probability tending to one by the union bound. Along either exact process, $t\mapsto A_t(tX_{1/t})$ is continuous. At a crossing of $1/2$, the same projection estimate applied to a maximizing codeword gives $\norm{J_\sigma(X_\sigma)}_{\op}\ge c_1d$. At the same crossing, the argument of Appendix~\ref{sec:commonCenter} with $\alpha_d=1$ and $\tau=t\ge1/512$ gives both spatial radius bounds in~\eqref{eq:simultaneousHit}.

\bibliography{references}
\end{document}